\pdfoutput=1
\documentclass{article}
\PassOptionsToPackage{table}{xcolor}
\usepackage{microtype}
\usepackage{graphicx}
\usepackage{booktabs}
\usepackage[hidelinks]{hyperref}
\let\origaddcontentsline\addcontentsline
\usepackage[preprint]{preprint}
\renewcommand{\algorithmicrequire}{\textbf{Input:}}
\usepackage{amsmath,amssymb,mathtools,amsthm,pifont,array}
\newtheorem{theorem}{Theorem}\newtheorem{lemma}{Lemma}\newtheorem{proposition}{Proposition}
\theoremstyle{definition}\newtheorem{definition}{Definition}\newtheorem{assumption}{Assumption}
\theoremstyle{remark}\newtheorem{remark}{Remark}\theoremstyle{plain}
\usepackage[T1]{fontenc}
\usepackage{titletoc}
\titlecontents{asection}[0em]{\addvspace{7pt}\bfseries}{Appendix~\thecontentslabel:\enspace}{}{\hfill\contentspage}[\addvspace{1pt}]
\titlecontents{asubsection}[4.6em]{\addvspace{1pt}}{\contentslabel{2.4em}}{}{\titlerule*[0.6pc]{.}\contentspage}
\definecolor{oursrow}{HTML}{DFEBF9}
\definecolor{oursabl}{HTML}{F5F9FE}
\newcolumntype{P}[1]{>{\raggedright\arraybackslash}p{#1}}
\newcommand{\cmark}{\ding{51}}\newcommand{\xmark}{\ding{55}}\newcommand{\pmark}{$\sim$}\newcommand{\nmark}{--}

\newcommand{\mname}[1]{\texorpdfstring{\texttt{\upshape #1}}{#1}}
\newcommand{\method}{\mname{KnowCap}}
\newcommand{\noprobe}{\mname{KnowCap-NP}}
\newcommand{\pretrained}{\mname{KnowCap-PT}}
\newcommand{\fixed}{\mname{Fixed}}
\newcommand{\mfn}{\mname{MF-N}}
\newcommand{\mft}{\mname{MF-T}}
\newcommand{\mfb}{\mname{MF-B}}
\newcommand{\mfa}{\mname{MF-A}}
\newcommand{\mfm}{\mname{MF-M}}
\newcommand{\lft}{\mname{LF-T}}
\newcommand{\lfa}{\mname{LF-A}}
\newcommand{\lfm}{\mname{LF-M}}
\newcommand{\bft}{\mname{BF-T}}
\newcommand{\bfa}{\mname{BF-A}}
\newcommand{\llmt}{\mname{LLMRouter-T}}
\newcommand{\ragrouter}{\mname{RAGRouter}}
\newcommand{\hmrouter}{\mname{HM-Router}}
\newcommand{\central}[1]{\par\smallskip\noindent\colorbox{oursrow}{\parbox{\dimexpr\columnwidth-2\fboxsep\relax}{\centering\itshape #1}}\par\smallskip}

\papertitlerunning{A Capability-Context View of Joint LLM Selection and Retrieval}

\begin{document}

\twocolumn[
  \papertitle{A Capability-Context View of Joint LLM Selection and Retrieval}

  \papersetsymbol{intern}{*}

  \begin{paperauthorlist}
    \paperauthor{Evan Chen}{purdue,intern}
    \paperauthor{Kelly Wan}{nokia}
    \paperauthor{Christopher G. Brinton}{purdue}
    \paperauthor{Liang Wu}{nokia}
  \end{paperauthorlist}

  \paperaffiliation{purdue}{Purdue University, West Lafayette, IN, US}
  \paperaffiliation{nokia}{Nokia, Sunnyvale, CA, US}

  \papercorrespondingauthor{Evan Chen}{chen4388@purdue.edu}

  \paperkeywords{LLM routing, retrieval-augmented generation, inference efficiency}

  \vskip 0.3in
]

\printAffiliationsAndNotice{\textsuperscript{*}This work was conducted during Evan Chen's internship at Nokia. }

\begin{abstract}
Large language models (LLMs) increasingly power agentic workflows that adapt to specialized tasks on the fly by retrieving reusable skills, repository guides, and domain procedures. Because calling a frontier model at every step makes sustained execution prohibitively expensive, modern deployments route requests across cheaper and frontier LLMs while loading context. Most existing systems decouple these decisions by selecting the LLM from the request alone before loading top-ranked context. Yet capability and context interact non-monotonically: the same skill or formula that unlocks a cheap LLM can mislead a stronger one, reversing which model is cost-optimal. Meanwhile, training a joint policy breaks down on evolving libraries where new skills arrive with zero execution history. To bridge this gap, we propose \method{}, a joint decision framework coupling LLM selection and retrieval around any unmodified router and retriever with documents intact. By capturing model-specific sensitivity and characterizing unseen documents, \method{} converges toward the cost-optimal pair without per-document retraining. Across single-step tasks and unseen multi-step agent workflows, \method{} preserves 98\% of frontier quality in most pools at 1.2 to 4.2 times lower cost. At matched cost, it gains up to 17.5 points over a router library's top query-only router and outperforms document-aware routing across budgets on most procedure tasks.
\end{abstract}

\begin{figure*}[tb]\centering
\includegraphics[width=\textwidth]{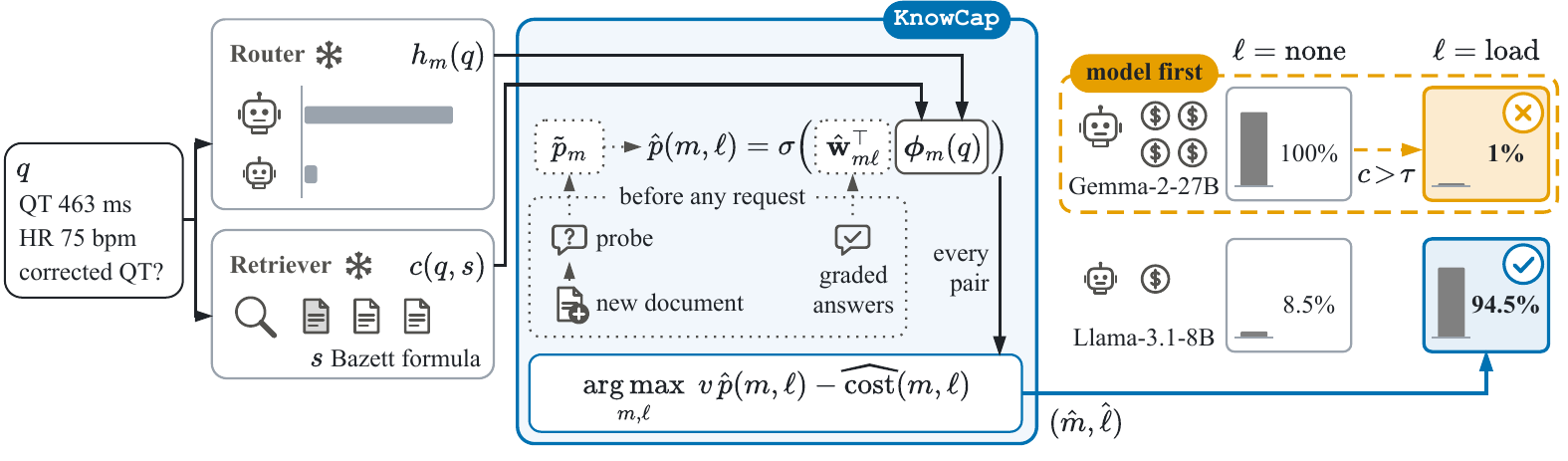}
\caption{\textbf{The same document can fix one model and break another.} The router and retriever stay unchanged
(snowflake). \method{} estimates each pair's acceptance probability $\hat p(m,\ell)$ from $h_m(q)$ and $c(q,s)$, blending in probe rates
$\tilde p_m$ for a new document. It picks the pair $(\hat m,\hat\ell)$ of highest value.
Right: accept rates on 200 synthetic Bazett QTc requests (coins: cost per answer). At these probabilities with an accepted answer
worth $v$ (Appendix~\ref{app:examples}), \method{} (blue) takes the small model with $s$. Model first (orange, dashed)
keeps the router's model: with $s$ ($c>\tau$) it falls to 1\%, and without $s$ it costs 4.1 times as much.}\label{fig:overview}
\end{figure*}

\section{Introduction}\label{sec:intro}

Modern multi-LLM serving deployments increasingly combine model routing~\citep{frugalgpt,routellm} with retrieval over domain documents, repository guides, and agent skill files~\citep{replug,gloaguen2026agentsmd}, ranked by a retrieval score~\citep{skillrouter}. Yet intrinsic model capability and retrieved context do not add independently: retrieved passages can corrupt otherwise correct answers~\citep{mallen2023,wu2024irrelevant}, and the same document or skill can lift one LLM while degrading another~\citep{masa2026,skilltransfer2026}. As Figure~\ref{fig:overview} illustrates on a clinical calculation task, providing the same standard formula rescues a low-cost open LLM while collapsing a larger, costlier LLM. Across domains, bad factual passages tend to mislead several models together in ways the retrieval score flags, whereas procedural rules and formulas frequently split models in ways document-only scores cannot foresee. Consequently, LLM selection depends on retrieval in multi-model serving. Therefore, we represent each serving action as a (model, load) pair naming the answering model and whether it reads the document, calling an answer accepted when it passes checking and the highest-value pair after token cost the \emph{cost-optimal pair}.

Although the cost-optimal pair shifts with retrieved context, prevailing pipelines select the LLM from the query alone~\citep{routellm,graphrouter,llmrouter} before deciding whether to load context~\citep{adaptiverag,selfrag}, a decoupled pattern we term \emph{model first}. \textbf{\textit{First, choosing model and context separately fails whenever retrieval reorders models, degrading both reliability and cost.}} A score threshold in model first can inject context that breaks the router's chosen model, while no downstream load rule can switch to a cheaper model that the retrieved context unlocks. \textbf{\textit{Second, existing joint alternatives impose high construction or serving costs (Table~\ref{tab:capabilities}).}} Treating each document as a separate router arm requires collecting per-document \emph{graded answers} verified by tests or judges~\citep{hmrouter}, model-specific skill adaptation requires rewriting documents per LLM~\citep{rsirouter,masa2026,skilltransfer2026}, and always-on retrieval bills context tokens even when loading harms the chosen model~\citep{ragrouter}. Thus, our central question is:

\central{Can inference systems decide the model and whether to load the retrieved document jointly in one pass, keep any existing router and retriever unchanged, and outperform decoupled pipelines wherever retrieval reorders models?}

\begin{table}[t]\centering\footnotesize
\setlength{\tabcolsep}{1.2pt}
\resizebox{\columnwidth}{!}{\begin{tabular}{@{}lccccc@{}}
\toprule
 & \multicolumn{2}{c}{\scriptsize\itshape Chooses per request} & \multicolumn{2}{c}{\scriptsize\itshape No graded answers on} & \scriptsize Keeps the \\
\cmidrule(lr){2-3}\cmidrule(lr){4-5}
 & \scriptsize the & \scriptsize loading, & \scriptsize a new & \scriptsize a new type & \scriptsize router and \\
Method & \scriptsize model & \scriptsize per model & \scriptsize document & \scriptsize of document & \scriptsize retriever \\
\midrule
Model routers~\citep{routellm} & \cmark & \xmark & \nmark & \nmark & \nmark \\
Adaptive retrieval~\citep{adaptiverag} & \xmark & \pmark & \cmark & \cmark & \nmark \\
\ragrouter{}~\citep{ragrouter} & \cmark & \xmark & \cmark & \cmark & \xmark \\
\hmrouter{}~\citep{hmrouter} & \cmark & \pmark & \pmark & \pmark & \xmark \\
\mname{RSI-Router}~\citep{rsirouter} & \cmark & \xmark & \xmark & \xmark & \xmark \\
\midrule
\rowcolor{oursrow} \method{} & \cmark & \cmark & \cmark & \pmark & \cmark \\
\bottomrule
\end{tabular}}
\caption{\textbf{Existing methods choose separately or jointly at high cost, whereas \method{} chooses jointly at low construction cost.} \cmark: yes;
\xmark: no; \pmark: partly; \nmark: does not apply. Loading, per model: two models can get different loads
for one request. A new document: similar documents have graded answers. A new type: none has, where \method{} gains zero-shot on most calculation families and after 10 graded requests across all six families in Table~\ref{tab:transfer}.
\hmrouter{} chooses among closed setups by description until grades arrive.}\label{tab:capabilities}
\end{table}

\noindent\textbf{Key challenges.} Answering this question at low construction cost requires estimating each model's \emph{acceptance probability} with and without retrieved context, which poses two fundamental challenges. \textit{First, frozen request signals are underdetermined under opposing capability reversals.} Two procedural documents with similar retrieval scores can invert LLM rankings in opposite directions, one rescuing a small model while breaking a stronger model on unit or format conventions and the other doing the reverse; topical relevance alone cannot identify which direction a specific document pushes each LLM. \textit{Second, evolving libraries create a cold-to-warm evidence gap across unseen types of documents.} When a new type of document such as a library's first tax rule or clinical formula arrives, historical grades on older documents provide no per-document signal, waiting for live feedback exposes early traffic to breaks, and uncalibrated zero-shot tests risk adding noise where context does not reorder models.

\noindent\textbf{Our approach.} We introduce \method{} (Figure~\ref{fig:overview}), a capability-context decision layer around any unmodified router and retriever over an intact library. \method{} scores every (model, load) pair in one pass and picks the highest-value pair, subsuming \emph{model first} and \emph{load first} as restricted cases. Without per-document retraining, \method{} combines shared cross-library weights over router and retrieval signals, a gated zero-shot document \emph{probe} for unseen types, and prior-shrunk per-document residuals as grades accumulate. Our contributions are as follows:

\begin{itemize}\setlength{\itemsep}{1pt}\setlength{\parskip}{0pt}
\item \textbf{Capability-context coupling and regret gap.} We formalize joint (model, load) selection, proving vanishing plug-in regret for the direct estimate under a well-specified model where two-step rules retain a structural \emph{shortfall} (Section~\ref{sec:guarantee}), and show across twelve settings that retrieval shifts fixed cost-optimal LLMs via accuracy reorders or cost compression in up to all budgets while driving LLM switches on 46.1\%--49.5\% of requests in high-gain domains (8.4\%--56.4\% overall; Sections~\ref{sec:decision},~\ref{sec:results}).
\item \textbf{Cold-to-warm capability-context estimator.} We unify shared router-retriever weights, gated zero-shot document probes, and shrunk per-document residuals without modifying routers, retrievers, or documents (Section~\ref{sec:estimate}), transferring zero-shot as one shared eight-weight head (\pretrained{}) across nine LLMs and two claim classifiers within 0.61 points of that head trained in place (Section~\ref{sec:results}).
\item \textbf{Experimental validation.} Around a public router library's strongest query-only router at matched cost, \method{} gains up to 17.5 percentage points (points, from here on) in accept rate and leads document-aware \ragrouter{} on four of five procedure benchmarks
by 4.0--10.8 points under its score margin in size-64 batches and 4.0--7.5 under our calibrated value hybrid (tying coding skills; leading Table~\ref{tab:headline}'s mean despite rule-and-API losses), cuts breaks vs.\ always loading in ten of twelve settings, and gains 9.5 points zero-shot on 27 held-out calculators' case reports. For high-target serving, \method{} matches the largest augmented open LLM in eight settings at 1.9--22.6$\times$ lower GPU cost outside an encoder-heavy pool, and preserves 98\% of commercial frontier quality in most single-step pools and both unseen multi-agent workflows at 1.2--4.2$\times$ lower cost, where model-first pipelines miss in three, tie on Exercism, or pay up to 3.2$\times$ more at cached prices (Section~\ref{sec:results}).
\end{itemize}

\section{Problem formulation}\label{sec:decision}

\subsection{Help and harm from the same document}\label{sec:motivation}

Returning to the clinical calculation in Figure~\ref{fig:overview}, supplying MedCalc-Bench's standard Bazett explanation on 200 synthetic notes lifts Llama-3.1-8B from 8.5\% to 94.5\% accepted answers while collapsing Gemma-2-27B from 100\% to 1\%, because Gemma-2-27B converts the inter-beat interval into milliseconds where the formula expects seconds. Throughout, we define an answer that succeeds without the document and fails with it as a \emph{break}.

To test how broadly such reversals occur, we evaluate five LLMs across six procedure benchmarks and 27 held-out calculators, examining 100 distinct documents with at least 20 graded requests each. Defining help or harm as \emph{substantial} when accept rate shifts by $\ge$10 points (95\% CI excluding zero), 31 texts substantially harm at least one model (16 of 80 outside FinChain) and 24 substantially help one LLM while harming another (including 12 of FinChain's 20 formula sheets). These split texts span formulas, unit conversions, decision rules, and coding guides (absent only in checklists) and repeat across disjoint request halves (Spearman $\rho=0.79$, or $0.76$ outside FinChain).

Failure patterns diverge sharply between factual lookup and procedural execution. In four of five fact settings (all except SciFact), missing-answer passages break models together: peer co-break ratios reach 13.7--21.9$\times$, flagged by retrieval score. In six of seven procedure and API settings, co-break ratios drop to 1.0--3.0$\times$ and retrieval score ranks breaks near random in four settings; instead, models misapply unit conventions, drop intermediate working, or copy example formats rejected by output parsers. Split-text harm is content-specific: on split texts the retrieved document breaks 47\% of the harmed models' right answers against 18\% for an equal-length unrelated passage, whereas pooled across all documents and models the passage breaks at least as many in three of five settings (Appendix~\ref{app:failure}).

Consequently, reusing a library tuned on one LLM drops accept rate by 3.1--6.4 points on another LLM across six of seven inputs (Appendix~\ref{app:failure}), motivating a joint objective to select the cost-optimal pair.

\subsection{The joint decision and two-step designs}\label{sec:setup}\label{sec:restricted}

A request $q$ arrives at a system with a set $\mathcal{M}$ of LLMs, which we call models from here on, and a library
of documents. A frozen retriever (with its reranker, if it has one) ranks the library and returns its top document $s$
with a retrieval score $c(q,s)\in(0,1)$. For each request, we choose a model $m\in\mathcal{M}$ and a load
$\ell\in\{\text{none},\text{load}\}$, that is, whether to put $s$ into the prompt of $m$. We call $(m,\ell)$ a pair.
The joint decision takes the pair with the highest expected value,
\begin{equation}
U(m,\ell)\;=\;v\,P(A\mid q,m,\ell)\;-\;\text{cost}(m,\ell).\label{eq:value}
\end{equation}
Here $A$ is acceptance, $v$ is the dollar value of an accepted answer, and $\widehat{\text{cost}}(m,\ell)$ estimates pair cost from training answers (metered token price or open-LLM GPU time; Appendix~\ref{app:recipe}). We select $v$ on inner folds so mean training cost and estimated serving cost stay within budget (Appendix~\ref{app:recipe}).

Two-step designs constrain either step: \emph{model first} (\mname{MF}) picks $m^{\text{mf}}=\arg\max_m U(m,\text{none})$ and then loads via threshold $\tau$ (\mft{}) or best load for $m^{\text{mf}}$ (\mfb{}); \emph{load first} (\mname{LF}) shares one load across models via $\tau$ (\lft{}) or always loading (\lfa{}):
\begin{align}
\begin{aligned}
m^{\text{mf}}&=\arg\max_{m}U(m,\text{none}),\\
\ell^{\text{mf}}&=\begin{cases}\text{load if }c(q,s)>\tau & \text{(\mft{})},\\
\arg\max_{\ell}U(m^{\text{mf}},\ell) & \text{(\mfb{})},\end{cases}
\end{aligned}\label{eq:modelfirst}\\
\begin{aligned}
\ell^{\text{lf}}&=\begin{cases}\text{load if }c(q,s)>\tau & \text{(\lft{})},\\
\text{load} & \text{(\lfa{})},\end{cases}\\
m^{\text{lf}}&=\arg\max_{m}U(m,\ell^{\text{lf}}).
\end{aligned}\label{eq:loadfirst}
\end{align}
All four draw from Eq.~\eqref{eq:value} yet restrict optimization away from $\max_{m,\ell}U(m,\ell)$. Our formulation applies to any per-request options reading conditional context; here options are LLMs.

\subsection{When a two-step design falls short}\label{sec:shortfall}

Holding acceptance probabilities exact, write $b_m=U(m,\text{none})$ and net document gain $\Delta_m=v\bigl[P(A\mid q,m,\text{load})-P(A\mid q,m,\text{none})\bigr]-[\text{cost}(m,\text{load})-\text{cost}(m,\text{none})]$, so the joint decision ranks models by $b_m+\max(0,\Delta_m)$.

\begin{definition}[Shortfall]\label{def:shortfall}
Let acceptance probabilities be exact. For a two-step design $D$ and request $q$, let $\Pi_D(q)$ be the set of pairs $D$ can return under tie-breaking (or $\Pi_{D,\tau}(q)$ at threshold $\tau$). Its shortfall is
\begin{equation}
S_D(q)=\max_{m,\ell}U(m,\ell)-\max_{(m,\ell)\in\Pi_D(q)}U(m,\ell)\;\ge 0,\label{eq:shortfall}
\end{equation}
with traffic expectation $\Gamma_D=\mathbb{E}_q[S_D(q)]$ (or $\inf_\tau\mathbb{E}_q[S_{D,\tau}(q)]$).
\end{definition}

A two-step design has zero shortfall iff $\Pi_D(q)$ contains a cost-optimal pair: \mfb{} fails when retrieval changes the top model, \mft{} can also misload it, and \mname{LF} fails when a single shared load excludes every cost-optimal pair (e.g., on Bazett in Figure~\ref{fig:overview}, where \mft{} loads on Gemma-2-27B and \mfb{} misses Llama-3.1-8B + document; Appendix~\ref{app:examples}).

\section{\method{}}\label{sec:estimate}

\subsection{Hierarchical cold-to-warm shrinkage estimator}\label{sec:direct}\label{sec:probes}

Estimating every pair's acceptance probability across arriving documents faces a bias-variance trade-off between shared request weights and sparse per-document fits. \method{} resolves both regimes via a unified hierarchical shrinkage estimator in log-odds space feeding one joint decision (Section~\ref{sec:serving}).

\noindent\textbf{Level 1: Shared request-level prior (the direct estimate).} Given top retrieved document $s$ with score $c(q,s)$ and no-document signal $\mathbf{g}_m(q)$ (router log-odds $h_m(q)=\mathrm{logit}\,p$ when present, else request features $\mathbf{x}(q)$), we form
\begin{equation}
\boldsymbol{\phi}_m(q)=\bigl[1,\ \mathrm{logit}\,c(q,s),\ \mathbf{g}_m(q)\bigr],\label{eq:features}
\end{equation}
and fit one ridge-regularized logistic classifier $\hat{\mathbf{w}}_{m\ell}$ per pair $(m,\ell)$ across pooled graded training answers:
\begin{equation}
\hat p(m,\ell)=\sigma\bigl(\hat{\mathbf{w}}_{m\ell}^{\top}\boldsymbol{\phi}_m(q)\bigr).\label{eq:direct}
\end{equation}
Pooling across documents avoids requiring every $(m,s)$ pair on every query; when $s$ has probes we denote Eq.~\eqref{eq:direct} by $\hat p^{\,\text{req}}(m,\ell)$ (structured help-harm variant in Appendix~\ref{app:structured}).

\noindent\textbf{Level 2: Zero-shot document probe.} When a new type of document differs from prior training documents, request features alone can mislead $\hat p^{\,\text{req}}(m,\text{load})$ (Section~\ref{sec:results_transfer}). When $s$ enters the library, a large model reads only $s$ and writes short probe questions with reference answers, keeping questions confirmed by a second reading of $s$ (Appendix~\ref{app:transfer}). Each model $m$ then answers the kept probe questions with and without $s$, yielding smoothed probe accept rates $\tilde p_m(s,\text{load})$ and $\tilde p_m(s,\text{none})$ (Laplace-smoothed by one success and failure) and log-odds gain $\gamma_m(s)=\mathrm{logit}\,\tilde p_m(s,\text{load})-\mathrm{logit}\,\tilde p_m(s,\text{none})$ before live traffic arrives.

For request $q$ with max cosine similarity $\rho(q,s)$ to any kept probe question of $s$, we fit one shared logistic classifier $\hat{\mathbf{w}}^{\,\text{probe}}_m$ across probed documents:
\begin{equation}
\hat p^{\,\text{probe}}(m,\text{load})=\sigma\bigl(\hat{\mathbf{w}}^{\,\text{probe}\top}_m\tilde{\boldsymbol{\phi}}_m(q,s)\bigr),\label{eq:testlevel}
\end{equation}
where $\tilde{\boldsymbol{\phi}}_m(q,s)=\bigl[1,$ $\mathrm{logit}\,\hat p(m,\text{none}),$ $\mathrm{logit}\,c(q,s),$ $\mathrm{logit}\,\tilde p_m(s,\text{load}),$ $\mathrm{logit}\,\tilde p_m(s,\text{none}),$ $\rho(q,s),$ $\rho(q,s)\gamma_m(s)\bigr]$. Sharing $\hat{\mathbf{w}}^{\,\text{probe}}_m$ transfers to unseen documents and upweights $\gamma_m(s)$ by query similarity; a cross-validated \emph{probe check} keeps the probe on each fold unless omitting it lowers held-out with-document log-loss by more than 0.005 (Appendices~\ref{app:transfer},~\ref{app:docterm}).

\noindent\textbf{Level 3: Sample-weighted blend and per-document residual.} Across $n_{ms}$ graded training requests retrieving $s$ for $m$ (setting $\tilde n_s=0$ if too few probe questions pass verification), we blend probe and request log-odds:
\begin{equation}
\begin{aligned}
\mathrm{logit}\,\hat p(m,\text{load})={}&\omega_{ms}\,\mathrm{logit}\,\hat p^{\,\text{req}}(m,\text{load})\\
&+(1-\omega_{ms})\,\mathrm{logit}\,\hat p^{\,\text{probe}}(m,\text{load}),
\end{aligned}\label{eq:blend}
\end{equation}
with $\omega_{ms}=n_{ms}/(n_{ms}+\tilde n_s)$ ($\omega_{ms}=0$ if $n_{ms}=\tilde n_s=0$; $\hat p=\hat p^{\,\text{req}}$ when unprobed). Finally, a Beta-prior shrinkage \emph{per-document residual} corrects systematic document-specific effects:
\begin{equation}
\delta_{ms\ell}=\mathrm{logit}\,\frac{n^{+}_{ms\ell}+\kappa\,\mu_{ms\ell}}{n_{ms}+\kappa}-\mathrm{logit}\,\mu_{ms\ell},\label{eq:docterm}
\end{equation}
where $n^{+}_{ms\ell}$ counts accepted answers over $n_{ms}$ training rows, $\mu_{ms\ell}$ is the mean prior from Eqs.~\eqref{eq:direct}--\eqref{eq:blend}, and $\kappa=10$ shrinks noisy low-count estimates while vanishing at $n_{ms}=0$.

\subsection{The decision at serving time}\label{sec:serving}\label{sec:benefits}

For a new request, we compute $\hat p(m,\ell)=\sigma\bigl(\mathrm{logit}\,\hat p(m,\ell)+\delta_{ms\ell}\bigr)$ via Eqs.~\eqref{eq:features}--\eqref{eq:docterm} for each $(m,\ell)$ and pick $\arg\max_{m,\ell}\bigl[v\,\hat p(m,\ell)-\widehat{\text{cost}}(m,\ell)\bigr]$ in one pass (Algorithm~\ref{alg:serve} in Appendix~\ref{app:recipe}; Bazett walkthrough in Appendix~\ref{app:examples}). Because estimates decompose by model, adding a router-covered LLM requires fitting only its weights, rerunning its probe check, and updating $v$ without refitting other models.

\subsection{Regret of the joint and two-step decisions}\label{sec:guarantee}

Let $\hat\psi_n$ and $\hat\psi^D_n$ denote Algorithm~\ref{alg:serve} and two-step design $D$ using the unpenalized maximum-likelihood direct estimate ($\tilde n_s=0$, $\delta_{ms\ell}=0$, without our ridge or box; Remark~\ref{rem:impl} in Appendix~\ref{app:theory}) on $n$ graded answers per pair. The \emph{regret} of $\psi$ is its expected value loss against the exact joint rule,
\begin{equation}
R(\psi)=\mathbb{E}_q\Bigl[\max_{m,\ell}U(m,\ell)-U\bigl(\psi(q)\bigr)\Bigr].\label{eq:regret}
\end{equation}
We assume: 1) i.i.d.\ requests and pair grades; 2) well-specified direct log-odds linear in $\boldsymbol{\phi}_m(q)$; 3) bounded, full-rank features; and 4) bounded expected prices that depend only on the pair (formal statements and violations in Appendix~\ref{app:theory}).

\begin{theorem}\label{thm:consistency}
Under assumptions 1)--4), for every value $v$ and every two-step design $D$ of Eqs.~\eqref{eq:modelfirst} and~\eqref{eq:loadfirst}, whose
threshold may be tuned on the training data in any way, as $n\to\infty$,
\begin{equation*}
\text{(i)}\ \ \mathbb{E}\bigl[R(\hat\psi_n)\bigr]\to0,\qquad
\text{(ii)}\ \ \liminf_{n\to\infty}\mathbb{E}\bigl[R(\hat\psi^D_n)\bigr]\ge\Gamma_D,
\end{equation*}
where the expectation is over the graded answers. Hence, when $\Gamma_D>0$, the joint decision has the lower regret for all $n$ large enough.
\end{theorem}

Thus the regret of this estimate vanishes as $n$ grows while two-step designs keep their shortfall $\Gamma_D$. Computed on training folds, $\Gamma_D$ ranks top-budget test gains across 48 design-setting pairs ($\rho=0.86$, $0.65$ on window means; Section~\ref{sec:results_where}). Part~(i) extends to the blend and the residual when every retrieved document has graded answers in training (Remarks~\ref{rem:blend} and~\ref{rem:residual}). For a document with no graded answer, Proposition~\ref{prop:test} bounds the probe-level error with high probability by its transfer error plus terms that shrink with the number of probe questions. Appendix~\ref{app:theory} gives the proofs, the $O(\sqrt{\log n/n})$ rate (Theorem~\ref{thm:rates}) and how our fit differs from the analysed one (Remark~\ref{rem:impl}).

\section{Experiments}\label{sec:settings}

\noindent\textbf{Settings, models, and unseen types.} We evaluate twelve primary settings across six domains: procedures in coding skills (five commercial models, 1,750 requests, 343 skills), MedCalc-Bench~\citep{medcalcbench} (2,357 notes), medical templates (2,200 notes, 11 calculators), FinChain~\citep{finchain}, and Exercism~\citep{exercism}; factual lookup across TriviaQA~\citep{triviaqa}, NQ~\citep{naturalquestions}, open-domain QA, PopQA~\citep{mallen2023} (300-question 8B/70B pilot), and SciFact~\citep{scifact} (two encoders, three Qwen3 LLMs); and rules or APIs in LegalBench~\citep{legalbench} and NovelAPIBench~\citep{novelapibench}, using open 7B--70B models elsewhere plus five commercial GPT-5.6-Sol pools and 220 multi-agent workflow rollouts (Appendices~\ref{app:settings},~\ref{app:costlargest},~\ref{app:multiagent}). For RQ3, we hold out unseen types with zero training grades across five splits plus three confirmation suites: 27 unused MedCalc-Bench calculators (1,592 case reports), 79 Exercism exercises, and 32 FinChain topics (plus CodeUpdateArena~\citep{codeupdatearena}).

\noindent\textbf{Baselines and protocol.} Among \emph{published methods}, \llmt{} applies a threshold after the strongest router of LLMRouter~\citep{llmrouter}; \ragrouter{}~\citep{ragrouter} picks one loaded model scored under its \emph{score margin} (cheapest by training loaded cost within margin $\theta$ of the request's top score, tuned per fold/budget), and our hybrids apply Section~\ref{sec:settings}'s batch-calibrated rule (training Platt maps per model before Eq.~\eqref{eq:value}) to its scores with loading on (\emph{value}) or with its query head $x_0$ (\emph{joint value}); and \hmrouter{}~\citep{hmrouter} learns each skill from graded answers. \emph{Restricted designs} (Table~\ref{tab:headline}, Appendix Table~\ref{tab:headline_facts}) share \method{}'s estimator (\fixed{}, \mfn{}, \mft{}, \mfb{}, \lft{}, \lfa{}, \mfm{}, \lfm{}, and shrunk \mname{Per-Doc} $\kappa=10$; \noprobe{} omits probes). All fits use five grouped folds selecting $v$ per training fold under Section~\ref{sec:estimate}'s single estimator, reporting window-averaged metrics with 95\% paired bootstrap CIs (13-row Holm $p\le 0.05$ in Table~\ref{tab:published}; Appendices~\ref{app:recipe},~\ref{app:numbers}).

\begin{table}[tb]\centering
{\footnotesize\setlength{\tabcolsep}{4pt}
\begin{tabular}{@{}lrr@{}}
\toprule
Setting & \multicolumn{1}{c}{\begin{tabular}[b]{@{}c@{}}Published\\method\end{tabular}} & \multicolumn{1}{c}{\method{}} \\
\midrule
\multicolumn{3}{@{}l}{\itshape \llmt{} (strongest of LLMRouter~\citep{llmrouter})} \\
\quad Coding skills (KNN router) & 49.2 & \cellcolor{oursrow}\textbf{50.0} \\
\quad Medical templates (KNN router) & 58.8 & \cellcolor{oursrow}\textbf{76.4}$^\dagger$ \\
\quad LegalBench (MLP router) & 78.8 & \cellcolor{oursrow}\textbf{79.5} \\
\quad NovelAPIBench (SVM router) & \textbf{45.5} & \cellcolor{oursrow}45.0 \\
\midrule
\multicolumn{3}{@{}l}{\itshape \ragrouter{}~\citep{ragrouter}, own cost} \\
\quad TriviaQA & 70.2 & \cellcolor{oursrow}\textbf{72.5}$^\dagger$ \\
\quad NQ & \textbf{47.2} & \cellcolor{oursrow}46.6 \\
\quad Open-domain QA, two draws & 52.0 & \cellcolor{oursrow}\textbf{53.4}$^\dagger$ \\
\quad Medical templates & 85.3 & \cellcolor{oursrow}\textbf{88.0}$^\dagger$ \\
\quad MedCalc-Bench & 67.1 & \cellcolor{oursrow}\textbf{68.6} \\
\quad FinChain & 88.8 & \cellcolor{oursrow}\textbf{89.1} \\
\quad Exercism & 39.4 & \cellcolor{oursrow}\textbf{39.6} \\
\midrule
\multicolumn{3}{@{}l}{\itshape \hmrouter{}~\citep{hmrouter}, new-skill library} \\
\quad Three commercial models & 38.5 & \cellcolor{oursrow}\textbf{39.1} \\
\quad Four open models & 10.3 & \cellcolor{oursrow}\textbf{13.2}$^\dagger$ \\
\bottomrule
\end{tabular}}

\caption{\textbf{\method{} leads published methods in six of thirteen comparisons (five after Holm correction), tying elsewhere.} Accept rate (\%). \llmt{}: \mft{} on LLMRouter's strongest router (open-domain QA averages two 3,000-question draws). \ragrouter{}: own operating point (size-64 test batches) vs.\ \method{} at or below its cost. \hmrouter{}: best no-price choice over 0--3 graded answers per new skill vs.\ Section~\ref{sec:estimate}'s \method{} (Appendix~\ref{app:protocol}). Bold: higher; $^\dagger$: 13-row Holm-significant gain.}\label{tab:published}
\end{table}

\begin{table*}[tb]\centering
{\scriptsize\setlength{\tabcolsep}{1.4pt}
\resizebox{\textwidth}{!}{%
\begin{tabular}{@{}lrrrrrrrrrrrr@{}}
\toprule
 & &  & \multicolumn{4}{c}{\itshape Baselines (model first \& \ragrouter{})} & \multicolumn{5}{c}{\itshape KnowCap ablations (our estimator \& \mname{Per-Doc})} &  \\
\cmidrule(lr){4-7}\cmidrule(lr){8-12}
Setting & \multicolumn{1}{c}{\scriptsize\color{darkgray}Oracle} & \multicolumn{1}{c}{\begin{tabular}[b]{@{}c@{}}\fixed{}\\{\scriptsize one choice}\end{tabular}} & \multicolumn{1}{c}{\begin{tabular}[b]{@{}c@{}}\mfn{}\\{\scriptsize never loads}\end{tabular}} & \multicolumn{1}{c}{\begin{tabular}[b]{@{}c@{}}\mft{}\\{\scriptsize one threshold}\end{tabular}} & \multicolumn{1}{c}{\begin{tabular}[b]{@{}c@{}}\mfb{}\\{\scriptsize best load}\end{tabular}} & \multicolumn{1}{c}{\begin{tabular}[b]{@{}c@{}}\ragrouter{}\\{\scriptsize hybrid value}\end{tabular}} & \multicolumn{1}{c}{\begin{tabular}[b]{@{}c@{}}\mfm{}\\{\scriptsize mean over loads}\end{tabular}} & \multicolumn{1}{c}{\begin{tabular}[b]{@{}c@{}}\lfm{}\\{\scriptsize mean over models}\end{tabular}} & \multicolumn{1}{c}{\begin{tabular}[b]{@{}c@{}}\lft{}\\{\scriptsize one threshold}\end{tabular}} & \multicolumn{1}{c}{\begin{tabular}[b]{@{}c@{}}\lfa{}\\{\scriptsize always loads}\end{tabular}} & \multicolumn{1}{c}{\begin{tabular}[b]{@{}c@{}}\mname{Per-Doc}\\{\scriptsize table}\end{tabular}} & \multicolumn{1}{c}{\begin{tabular}[b]{@{}c@{}}\method{}\end{tabular}} \\
\midrule
\multicolumn{13}{@{}l}{\scriptsize\itshape Procedure tasks} \\
\quad Medical templates & {\color{darkgray}\emph{89.2}} & 55.4{\tiny$\pm$2.9} & 43.1{\tiny$\pm$3.1} & 57.8{\tiny$\pm$2.3} & 63.4{\tiny$\pm$2.5} & 72.2{\tiny$\pm$2.4} & \cellcolor{oursabl}75.2{\tiny$\pm$2.5} & \cellcolor{oursabl}75.0{\tiny$\pm$2.1} & \cellcolor{oursabl}75.4{\tiny$\pm$2.5} & \cellcolor{oursabl}75.5{\tiny$\pm$2.2} & \cellcolor{oursabl}75.9{\tiny$\pm$2.3} & \cellcolor{oursrow}\textbf{77.5}{\tiny$\pm$2.1} \\
\quad MedCalc-Bench & {\color{darkgray}\emph{81.5}} & 42.1{\tiny$\pm$1.7} & 37.0{\tiny$\pm$2.4} & 45.0{\tiny$\pm$1.3} & 51.3{\tiny$\pm$2.5} & 54.0{\tiny$\pm$2.7} & \cellcolor{oursabl}55.6{\tiny$\pm$1.8} & \cellcolor{oursabl}57.2{\tiny$\pm$2.0} & \cellcolor{oursabl}55.4{\tiny$\pm$1.4} & \cellcolor{oursabl}56.5{\tiny$\pm$1.9} & \cellcolor{oursabl}\textbf{58.4}{\tiny$\pm$2.0} & \cellcolor{oursrow}58.0{\tiny$\pm$2.3} \\
\quad FinChain & {\color{darkgray}\emph{96.3}} & 80.8{\tiny$\pm$1.5} & 86.2{\tiny$\pm$0.7} & 86.9{\tiny$\pm$1.0} & 88.5{\tiny$\pm$0.9} & 84.9{\tiny$\pm$1.1} & \cellcolor{oursabl}88.5{\tiny$\pm$1.4} & \cellcolor{oursabl}88.3{\tiny$\pm$1.2} & \cellcolor{oursabl}87.7{\tiny$\pm$1.1} & \cellcolor{oursabl}84.4{\tiny$\pm$1.7} & \cellcolor{oursabl}88.7{\tiny$\pm$1.2} & \cellcolor{oursrow}\textbf{88.9}{\tiny$\pm$1.2} \\
\quad Exercism & {\color{darkgray}\emph{46.6}} & 18.1{\tiny$\pm$2.0} & 22.8{\tiny$\pm$2.6} & 25.0{\tiny$\pm$2.3} & 27.8{\tiny$\pm$2.0} & 20.9{\tiny$\pm$5.1} & \cellcolor{oursabl}27.4{\tiny$\pm$2.0} & \cellcolor{oursabl}\textbf{29.3}{\tiny$\pm$2.3} & \cellcolor{oursabl}26.4{\tiny$\pm$2.6} & \cellcolor{oursabl}23.9{\tiny$\pm$3.3} & \cellcolor{oursabl}28.3{\tiny$\pm$2.7} & \cellcolor{oursrow}28.5{\tiny$\pm$1.7} \\
\quad Coding skills & {\color{darkgray}\emph{74.2}} & 48.2{\tiny$\pm$1.3} & 31.8{\tiny$\pm$1.5} & 47.8{\tiny$\pm$2.7} & 48.2{\tiny$\pm$2.9} & 49.2{\tiny$\pm$2.5} & \cellcolor{oursabl}49.0{\tiny$\pm$2.5} & \cellcolor{oursabl}49.8{\tiny$\pm$2.5} & \cellcolor{oursabl}49.3{\tiny$\pm$2.2} & \cellcolor{oursabl}\textbf{50.2}{\tiny$\pm$1.8} & \cellcolor{oursabl}49.0{\tiny$\pm$1.9} & \cellcolor{oursrow}50.1{\tiny$\pm$2.2} \\
\midrule
\multicolumn{13}{@{}l}{\scriptsize\itshape Rule and API tasks} \\
\quad LegalBench & {\color{darkgray}\emph{99.3}} & 75.0{\tiny$\pm$2.7} & 76.0{\tiny$\pm$1.4} & 76.0{\tiny$\pm$1.5} & 77.2{\tiny$\pm$1.5} & \textbf{82.5}{\tiny$\pm$4.0} & \cellcolor{oursabl}76.8{\tiny$\pm$1.6} & \cellcolor{oursabl}76.8{\tiny$\pm$1.3} & \cellcolor{oursabl}75.9{\tiny$\pm$1.4} & \cellcolor{oursabl}71.5{\tiny$\pm$1.4} & \cellcolor{oursabl}77.3{\tiny$\pm$2.3} & \cellcolor{oursrow}77.4{\tiny$\pm$1.0} \\
\quad NovelAPIBench & {\color{darkgray}\emph{56.4}} & 44.5{\tiny$\pm$5.4} & 2.5{\tiny$\pm$2.4} & 44.7{\tiny$\pm$6.2} & 43.2{\tiny$\pm$6.6} & \textbf{45.2}{\tiny$\pm$5.5} & \cellcolor{oursabl}44.1{\tiny$\pm$5.7} & \cellcolor{oursabl}44.4{\tiny$\pm$5.6} & \cellcolor{oursabl}44.7{\tiny$\pm$5.4} & \cellcolor{oursabl}44.4{\tiny$\pm$6.0} & \cellcolor{oursabl}44.8{\tiny$\pm$5.8} & \cellcolor{oursrow}44.3{\tiny$\pm$6.0} \\
\midrule
Mean & {\color{darkgray}\emph{77.6}} & 52.0 & 42.8 & 54.7 & 57.1 & 58.4 & \cellcolor{oursabl}59.5 & \cellcolor{oursabl}60.1 & \cellcolor{oursabl}59.3 & \cellcolor{oursabl}58.0 & \cellcolor{oursabl}60.4 & \cellcolor{oursrow}\textbf{60.7} \\
\bottomrule
\end{tabular}}}

\caption{\textbf{\mft{} loses up to 20 points where retrieval reorders models; hybrid \ragrouter{} and two-step ablations trail \method{} on the mean.} Seven procedure, rule, and API settings (five fact settings in Appendix Table~\ref{tab:headline_facts}). Hybrid \ragrouter{}: our extension applying Section~\ref{sec:settings}'s batch-calibrated value rule to its trained scores in size-64 test batches. Dark/light shading: \method{} / ablations (\mname{Per-Doc}). Mean accept (\%) $\pm$ s.d.\ over five folds. Bold: best. Oracle: full-grade bound.}\label{tab:headline}
\end{table*}

\subsection{Results}\label{sec:results}

\noindent\textbf{Comparison with published methods (RQ1).}\label{sec:results_published} \method{} leads published methods in six of thirteen Table~\ref{tab:published} rows (five Holm-significant) with zero losses: +17.5 points over \llmt{} on templates, beats \ragrouter{} at or below its own cost on TriviaQA (+2.3), open-domain QA (+1.3 pooled), templates (+2.7, Holm), and MedCalc-Bench (+1.5), and gains over \hmrouter{} with two-thirds new skills (+2.9 open, Holm; +0.7 commercial tie).
On the five procedure benchmarks with size-64 batches, \method{} leads \ragrouter{}'s score margin and our calibrated value and joint-value hybrids by +2.2 to +10.8 points in 12 of 15 comparisons while tying within 1.0 point in three (Tables~\ref{tab:headline},~\ref{tab:headline_gains}). However, it trails all three by 4.7 to 7.5 points on LegalBench and two by 1.1 to 1.3 on NovelAPIBench. On LegalBench, \ragrouter{}'s trained encoder beats frozen request features when always loading (\lfa{} $-$11.0 vs.\ value hybrid), yet joint loading lifts \method{} +5.9 points over \lfa{} and \ragrouter{} +2.3 in the joint-value hybrid. Under single-request inference, \method{} beats \ragrouter{} at its own cost on four procedure benchmarks (+1.8 to +3.2) while trailing on both rule and API tasks (Appendix~\ref{app:published}).

\noindent\textbf{Joint decision against two-step designs (RQ2a).}\label{sec:results_standard}\label{sec:results_ties}\label{sec:ablate}
Coupling model selection and loading outperforms decoupled orderings where retrieval reorders models (Table~\ref{tab:headline}). Across the procedure settings, \method{} significantly beats \mft{} by +19.6 on templates (+14.0 over \mfb{}), +13.0 on MedCalc-Bench, +3.5 on Exercism, +2.3 in coding skills, and +2.0 on FinChain, gains +1.9 to +14.0 over \mfb{} in three procedure settings,
and beats \mname{Per-Doc} on templates (+1.5) and coding skills (+1.1), both Holm-significant, while tying warm pools elsewhere (Table~\ref{tab:headline_gains}). Against \lfa{}, \method{} cuts broken answers significantly in ten of twelve settings (3.2\% vs.\ 12.7\% LegalBench) while missing fewer fixes than \mfb{} in ten (Appendix Table~\ref{tab:failure-designs}). Neither alternative two-step ordering dominates: \lft{} trails by 0.5--2.6 points in seven settings and falls behind \mfb{} in three, while \mfm{} and \lfm{} lose up to 2.5 points in medicine (\lfm{} +0.8 on Exercism).

\begin{figure*}[tb]\centering
\includegraphics[width=\textwidth]{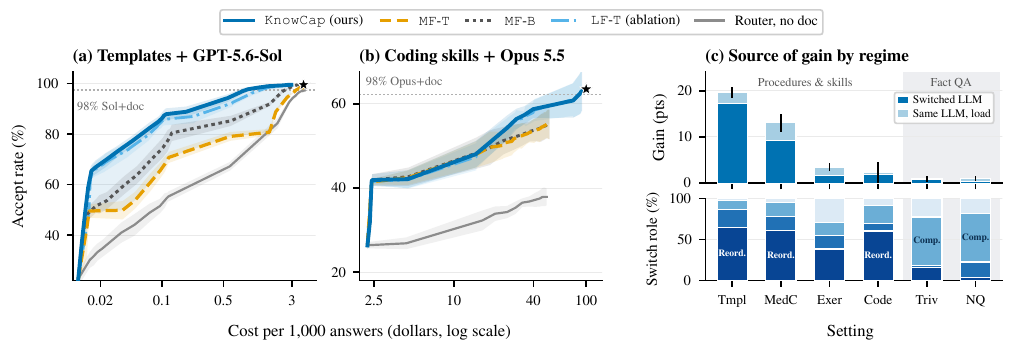}
\caption{\textbf{\method{} recovers frontier quality at lower cost by switching LLMs.} \textbf{(a, b)}~Accept rate (\%) vs.\ cost per 1,000 answers on medical templates (GPT-5.6-Sol) and coding skills (Claude Opus 5.5) ($\pm$1~s.d.; stars: frontier+doc; dotted: 98\%). \textbf{(c)}~Gain over \mft{} split into switched-LLM vs.\ load-only changes and roles (Reord.\ accuracy reorder, Comp.\ cost compression).}\label{fig:frontier}
\end{figure*}

To verify that \emph{LLM selection depends on retrieval}, fixed loaded pairs shift the cost-optimal LLM on 25\%--100\% of window budgets in eight of twelve settings (+3.3 to +18.3 points), and 15 of 100 distinct procedure texts substantially reorder the top LLM (the top model chosen with the document on four of five parts beats the no-document choice by $\ge$10 points on the fifth, 95\% CI above zero; Appendix~\ref{app:failure}). Under routing, \method{} switches LLMs relative to \mft{} on 8.4\%--56.4\% of requests across all twelve settings (49.5\% templates, 49.1\% MedCalc-Bench, 46.1\% coding; Appendix~\ref{app:numbers}). Accuracy reorders drive most switched cells in five of seven procedure settings (55.9\%--64.5\%, vs.\ 38.5\%--40.2\% on Exercism and NovelAPIBench), whereas cost compression dominates on TriviaQA and NQ (58.8\%--59.2\%, Figure~\ref{fig:frontier}c).

\noindent\textbf{Frontier quality recovery (RQ2b).}\label{sec:results_largest} In open-pool ceiling comparisons (Figure~\ref{fig:frontier}b), \method{} matches 100\% of the largest augmented open LLM in eight settings at 1.9--22.6$\times$ lower GPU cost (771$\times$ on SciFact encoders; missing four by 0.1--4.2 points vs.\ five for \mft{}). It also reaches a 98\% training-fold target in 11 of 12 base settings with 96.2\%--99.5\% test recovery at 1.28$\times$--28.2$\times$ savings outside SciFact, including 1.28$\times$ on coding skills with Claude Opus 5.5 where \mft{} misses by 7.1 points (Appendix~\ref{app:costlargest}).

Against commercial frontier GPT-5.6-Sol (Figure~\ref{fig:frontier}a), \method{} reaches 98\% of Sol+doc at lower cached cost on four of five pools. On templates, it matches standalone Sol (4.40$\times$ cached / 4.88$\times$ uncached) and hits 98\% of Sol+doc (99.5\%) at 4.19$\times$ cached while \mft{} pays 3.21$\times$ more and cascades pay 3.75$\times$--4.04$\times$ more uncached; on FinChain, it hits Sol (6.39$\times$) and 98\% (2.55$\times$, \lft{} 2.65$\times$) where \mft{}, \mfb{}, \fixed{} ($S=2.06$), and the cascade ($S=1.60$) miss or pay more. On MedCalc-Bench, \method{} and \lft{} reach 100\% and 99\% where \mft{} misses (\method{} 1.42$\times$/1.48$\times$ cached), and at 98\% \method{} saves 1.54$\times$ cached ($S=1.16$ over \mft{}, significant), whereas uncached re-read pricing (1.38$\times$) leaves \mft{} cheaper ($S=0.84$). Finally, on Exercism \method{} matches Sol (2.46$\times$ cached) and 98\% (1.21$\times$, cascades 1.31$\times$ more uncached) while tying \mft{} ($S=0.95$), and on LegalBench it hits 95\% (3.22$\times$) while missing one fold at 98\% where \mft{} hits 1.90$\times$ (full uncached and OpenRouter tariffs in Appendix~\ref{app:costlargest}).

\begin{table}[tb]\centering
\resizebox{\columnwidth}{!}{{\footnotesize\setlength{\tabcolsep}{3pt}
\begin{tabular}{@{}lrrrr}
\toprule
Setting, held-out types & \multicolumn{1}{c}{\scriptsize\begin{tabular}[b]{@{}c@{}}Graded\\requests\\each\end{tabular}} & \multicolumn{1}{c}{\begin{tabular}[b]{@{}c@{}}\mft{}\\{\scriptsize one threshold}\end{tabular}} & \multicolumn{1}{c}{\begin{tabular}[b]{@{}c@{}}\noprobe{}\\{\scriptsize no probe}\end{tabular}} & \multicolumn{1}{c}{\begin{tabular}[b]{@{}c@{}}\method{}\\{\scriptsize \phantom{x}}\end{tabular}} \\
\midrule
\multicolumn{5}{@{}l}{\itshape Development families (partitioning primary benchmarks)} \\
Medical templates & 0 & 58.8 & \cellcolor{oursabl}46.6 & \cellcolor{oursrow}\textbf{65.4} \\
{\scriptsize\quad 11 calculators} & 10 & 57.8 & \cellcolor{oursabl}72.4 & \cellcolor{oursrow}\textbf{73.3}$^\dagger$ \\
MedCalc-Bench & 0 & 44.3 & \cellcolor{oursabl}43.5 & \cellcolor{oursrow}\textbf{46.9} \\
{\scriptsize\quad 28 calculators} & 10 & 46.6 & \cellcolor{oursabl}53.8 & \cellcolor{oursrow}\textbf{54.3}$^\dagger$ \\
FinChain & 0 & 79.6 & \cellcolor{oursabl}79.7 & \cellcolor{oursrow}\textbf{82.0} \\
{\scriptsize\quad 20 topics} & 10 & 82.3 & \cellcolor{oursabl}83.1 & \cellcolor{oursrow}\textbf{84.3}$^\dagger$ \\
\midrule
\multicolumn{5}{@{}l}{\itshape Held-back confirmation families} \\
MedCalc-Bench & 0 & 47.8 & \cellcolor{oursabl}55.1 & \cellcolor{oursrow}\textbf{57.4}$^\dagger$ \\
{\scriptsize\quad 27 new calculators} & 10 & 50.5 & \cellcolor{oursabl}59.7 & \cellcolor{oursrow}\textbf{61.1}$^\dagger$ \\
Exercism & 0 & \textbf{18.5} & \cellcolor{oursabl}17.4 & \cellcolor{oursrow}17.4 \\
{\scriptsize\quad 79 new exercises} & 10 & 23.2 & \cellcolor{oursabl}26.1 & \cellcolor{oursrow}\textbf{26.2}$^\dagger$ \\
FinChain & 0 & 79.7 & \cellcolor{oursabl}\textbf{80.9} & \cellcolor{oursrow}80.2 \\
{\scriptsize\quad 32 new topics} & 10 & 81.2 & \cellcolor{oursabl}\textbf{85.0} & \cellcolor{oursrow}84.9$^\dagger$ \\
\bottomrule
\end{tabular}}
}
\caption{\textbf{With no graded answer, \method{} leads \mft{} in three of four development families (LegalBench ties, Table~\ref{tab:transfer_appendix}) and two of three held-back families; with 10 graded requests per type, its gain is significant in all six shown.} Accept rate (\%), mean over the evaluated budgets and five folds. $^\dagger$: statistically significant gain over \mft{} across types. Light shading: \noprobe{}. Bold: best.}\label{tab:transfer}
\end{table}

\begin{figure}[tb]\centering
\includegraphics[width=\columnwidth]{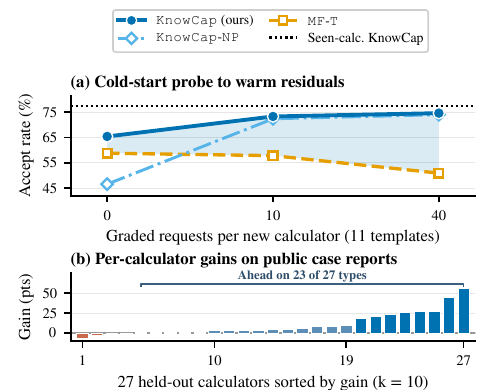}
\caption{\textbf{Zero-shot probes rescue cold start before per-document residuals lift held-out types.} \textbf{(a)}~Accept rate (\%) on 11 held-out template calculators as graded requests grow (excluding moved requests) vs.\ seen-calculator \method{} reference. \textbf{(b)}~Per-calculator gain over \mft{} at 10 grades across 27 new calculators (ahead on 23/27).}\label{fig:transfer_curve}
\end{figure}

\noindent\textbf{New types of documents (RQ3).}\label{sec:results_transfer}\label{sec:joint-routers} \method{} beats \mft{} zero-shot across three of four development families (+6.6 templates vs.\ \noprobe{} $-$12.2, LegalBench ties; Table~\ref{tab:transfer}), gains +9.5 on 27 unseen calculators' case reports (up to 14\% over budget on longer notes, +9.2 cost-matched; +3.6 on synthetic notes), and gains +0.6 on FinChain's 32 new topics, whereas across the two families held back last (Exercism, FinChain) the pooled zero-shot probe share is $-$0.3 points while LegalBench and CodeUpdateArena tie \mft{} within 0.4 points (Appendices~\ref{app:heldlast}--\ref{app:probenohelp}). At 10 grades per type, \method{} significantly beats \mft{} across Table~\ref{tab:transfer}'s six families (+2.0 to +15.4; +2.0 vs.\ \lft{} pooled; Appendix~\ref{app:transfer}), leading on 23 of 27 calculators (Figure~\ref{fig:transfer_curve}).

\noindent\textbf{Multi-step agent workflows (RQ4).}\label{sec:results_multiagent}
Per-step capability-context routing composes across multi-agent topologies without $O((2M)^K)$ trajectory retraining. We evaluate 220 three-agent workflows across 100 sequential coding pipelines and 120 parallel clinical consult graphs with authored synthesis protocols under training-fold budget selection, falling back to the top grid budget when a fold's discrete grid falls short (Appendix~\ref{app:multiagent}). In sequential coding, capability-context tradeoffs shift across planner, coder, and reviewer roles ($\Gamma_{\text{MF-T}}=3.5$, $\Gamma_{\text{LF-T}}=2.9$). On unseen exercises, \method{} reaches 67.4\% acceptance: it significantly beats locking one step-0 pair across the pipeline (+6.3 points), leads \mft{} (+3.2) and \mfb{} (+0.4) numerically while tying \lft{} (67.6\%), and is the only design to reach 98\% of All-Sol+Doc (73.0\% vs.\ 72.5\% target) at $1.26\times^\dagger$ lower cost (one fold at top budget; 28\% of exercise resamples).

In parallel clinical graphs, unseen synthesis protocols cannot be solved from weights alone (25.0\%--25.8\% without documents vs.\ 87.5\% for All-Sol+Doc). Gated zero-shot probes lift \method{} to 85.5\%, significantly outperforming \noprobe{} (+7.6 points) and \pretrained{} (+3.6) while tying \mft{} and \lft{} on the window mean; \method{} reaches 98\% of All-Sol+Doc at 2.79$\times$ lower cost (47\% of panel resamples, zero workflows to spare) alongside \mft{} (2.10$\times$) and \lft{} (2.86$\times$) and stands alone at 95\% (10.07$\times$). On warm sibling splits, \method{} beats single-decision coding (+5.3 points, significant) and matches decoupled clinical window accuracy (83.6\% vs.\ 83.4\% for \mft{}). Under training-fold clinical budgets \method{} reaches 84.2\% against the 85.75\% threshold for 98\% of All-Sol+Doc, whereas \mft{} clears 85.8\% at $1.50\times^\dagger$ lower cost via three top-budget fallback folds.

\noindent\textbf{Where the gain appears (RQ5).}\label{sec:results_where} Training-fold shortfall (Definition~\ref{def:shortfall}) predicts top-budget test gains across 48 design-setting pairs ($\rho=0.86$; $0.90$ across 24 \mname{MF} pairs; $0.65$ on window means; Appendix Figure~\ref{fig:shortfall}). Where retrieval does not reorder models, joint selection ties decoupled baselines without loss: in five fact settings \mft{} shortfall is $\le 3.4$ points with zero reliable losses (Appendix Table~\ref{tab:ties_gains}), and on MedCalc-Bench case reports retrieval lowers only 1 of 40 calculator-model pairs ($\ge$10 notes) vs.\ 26 of 130 on synthetic and template notes.

\noindent\textbf{Deployment generality and cross-setting pretraining (RQ6).}\label{sec:results_pretrained}\label{sec:results_routers} Swapping the open pool to Qwen3 (1.7B--32B) yields +11.6 points over \mft{} on MedCalc-Bench (\lfa{} +0.5; +2.5 non-significant on 506 case reports), wrapping 24 router-setting pairs incurs zero significant loss (+17.5 to +19.4 templates; Appendix~\ref{app:wrapper}), and scaling to 10,000 skills stays within 0.8 points (Appendix~\ref{app:libscale}). Moreover, fitting one shared eight-weight head across eight open pools (\pretrained{}) stays within 0.51 points of that head trained in place (3.2 below full \method{}), gains +2.2 over \mft{} (+15.2 templates, +5.8 MedCalc-Bench), and transfers zero-shot within 0.61 points across nine unseen LLMs and two claim classifiers (Appendix~\ref{app:pretrained}).

\section{Related work}\label{sec:related}

\noindent\textbf{Decoupled routing and adaptive retrieval.} Query-only routers select an LLM from the request alone across cascades and pairwise routers~\citep{frugalgpt,routellm,hybridllm}, multi-model routers~\citep{graphrouter,llmrouter}, and multi-turn policies~\citep{mtrouter,dialrouter,agenticrouting}. Conversely, adaptive retrieval gates decide whether or how deeply to retrieve for one fixed LLM~\citep{mallen2023,selfrag,adaptiverag,targ,carag,radeg}. Because neither choice conditions on the other, decoupled pipelines miss model reorders when a retrieved procedure unlocks one LLM while misleading another.

\noindent\textbf{Joint model-context routing and skill alignment.} Recent systems couple model and context choices under structural restrictions: \ragrouter{}~\citep{ragrouter} routes across retrieval-augmented LLMs with loading fixed on, leaving the joint load decision open~\citep{ragrouterbench}; \hmrouter{}~\citep{hmrouter} learns each harness or skill as a separate arm from graded answers; and RSI-Router~\citep{rsirouter} co-evolves skills for a fixed model pair. Meanwhile, skill selectors pick which skill to run for a fixed LLM~\citep{skillrouter,skillreason,gavel}, whereas MASA~\citep{masa2026} and Skill Transfer~\citep{skilltransfer2026} align or rewrite skills per target LLM. \method{} instead selects the joint $(m,\ell)$ pair around unmodified routers, retrievers, and intact documents without per-document retraining.

\noindent\textbf{Document probing and cold-start profiling.} Synthetic exams score retrieval setups~\citep{guinet2024exam}, corpus utility~\citep{karch2025potential}, or skills offline~\citep{shaposhnikov2026skills}, while UniRoute~\citep{uniroute} profiles unseen LLMs. \method{} instead turns each model's probe rates with and without the document into a zero-shot $(m,\ell)$ prior that blends into shrunk per-document residuals as graded answers arrive (Appendix~\ref{app:related}).

\section{Conclusion}\label{sec:conclusion}

Because the same document can rescue one model while misleading another, model selection depends on retrieval in multi-model serving. \method{} turns any frozen router and retriever into a joint pair decision through a cold-to-warm estimator moving from shared features and zero-shot probes to shrunk residuals, with vanishing direct-estimate regret under a well-specified model where two-step designs keep their shortfall. Across single-step tasks and multi-step agent workflows, \method{} approaches frontier accuracy at lower cost in most pools where retrieval reorders models, and extends to any conditional context selection setting.

\section*{Limitations}

Ingesting unseen document types requires offline probe generation once per entry, though \noprobe{} bypasses probes after grades accumulate. Offline fitting assumes automated checks or judges, which are noisier on open-ended tasks, and in pure fact lookup without model reorders joint selection matches decoupled pipelines. Furthermore, our medical-template notes are synthetic while MedCalc-Bench is exploratory due to a post-run grader update (Appendix~\ref{app:numbers}). Finally, our workflows chain one call per agent and do not test multi-turn tool use (Appendix~\ref{app:multiagent}).

\clearpage
\section*{AI Disclosure Statement}

Beyond the routed LLMs and synthetic probes evaluated as part of our methodology (Sections~\ref{sec:estimate} and~\ref{sec:settings}), generative AI tools were used under the authors' direction to assist with software engineering, analysis scripting, related-work search, and manuscript editing and prose refinement. All problem formulations, experimental designs, analytical claims, and reported numbers were specified and verified by the authors against primary outputs, and the authors take full responsibility for the work.

\section*{Impact Statement}

By routing routine requests with verified context to smaller models rather than defaulting uniformly to expensive frontier endpoints, \method{} reduces inference compute, energy consumption, and serving cost without altering existing routers, retrievers, or documents. However, because retrieved context can still induce model-specific failures on individual requests, deployments in high-stakes clinical, legal, or financial settings should pair budget calibration with automated domain verification and appropriate human oversight.

\clearpage
\appendix
\clearpage
\onecolumn
\begin{center}{\Large\bfseries Appendix}\end{center}

\noindent The appendix follows the main text. Appendix~\ref{app:settings} gives the configuration of every experiment.
Appendix~\ref{app:failure} measures how the same document can help one model and harm another.
Appendices~\ref{app:rq1} to~\ref{app:pretrained} give the evidence behind RQ1 to RQ6. Appendix~\ref{app:ablations}
compares the historical structured variant of the estimate, and Appendix~\ref{app:docs} describes what a document does to each model.
Appendices~\ref{app:examples} to~\ref{app:ledger} give worked examples, theoretical proofs, detailed related work, and
the pre-registration ledger. Each appendix opens with what it holds and the main-text claim it supports.

\medskip
\noindent{\small All headline and appendix evaluations use the batch price of Section~\ref{sec:setup} and the unified Section~\ref{sec:estimate} estimator with the per-document residual and probe check (Appendix~\ref{app:docterm}), except where a sentence or a caption names another reading. Appendix~\ref{app:ablations} and the transfer test of Appendix~\ref{app:natural} use the first version of the estimate, with no residual and no probe check. Appendix~\ref{app:ledger} gives each registered test in the reading that its protocol registered, and some of its limits use the first version.\par}

\let\addcontentsline\origaddcontentsline
\startcontents[appendix]
\printcontents[appendix]{a}{1}{\setcounter{tocdepth}{2}}

\clearpage
\twocolumn

\section{Experimental configuration}\label{app:settings}\label{app:config}

This appendix gives the configuration behind every experiment of Section~\ref{sec:settings}. First, we define the terms
and compared methods. Then, we describe the settings, models, and grading, and state how we compute
costs, budgets, and intervals. Next, we describe how Section~3's estimator fits and updates per document. Finally, we give the screening counts behind the coding-skills matrix.

\paragraph{Terms and method names.} An \emph{accepted} answer passes the task's check, and a \emph{graded} answer is one that a
check or a judge has marked. A \emph{pair} is a model with a load, either none or the retrieved document, and its \emph{acceptance probability} is estimated by \method{}. The \emph{cost-optimal pair} maximizes value after cost at a given $v$. \emph{Model
first} (\mname{MF}) picks the model and then the load, whereas for each request \emph{load first} (\mname{LF}) picks one load for every model and then the model. The last letter of a design's name gives its load rule. N never loads, T
uses one threshold on the retrieval score, B takes the best load for the chosen model, and A always loads. Thus,
\mft{} is model first with one threshold. For the reasoning budget, \emph{budget first} (\mname{BF}) fixes the budget
before the model, and the same letters apply to thinking (Appendix~\ref{app:thinking}). \fixed{} serves one choice picked on the training folds, i.e., a pair or a mixture of two. \noprobe{} is \method{} without the probe. \pretrained{} is a pretrained version of
\method{} with the same weights for every model and setting (Appendix~\ref{app:pretrained}). \llmt{} is \mft{} with the strongest
published router of LLMRouter. For a two-step design, the \emph{shortfall} is the value that its first step rules out
(Definition~\ref{def:shortfall}). The \emph{cost window} is the set of budgets that every design reaches. A gain is
\emph{statistically significant} when its 95\% paired bootstrap interval excludes zero, and document help or harm is \emph{substantial} when its magnitude is at least 10 points with its 95\% interval excluding zero. The \emph{batch price} chooses the value $v$ so
that the mean training cost and the estimated cost on the served requests both fit the budget (Section~\ref{sec:setup}).
In contrast, the earlier \emph{nested reading} checks only the mean training cost. A document's \emph{probe} is the set
of kept probe questions written from it, and its \emph{probe rates} are each model's accept rates on them. The
\emph{per-document residual} is a Beta-prior shrinkage adjustment moving each pair's prior estimate toward the document's own graded answers, and the
\emph{probe check} keeps the probe only when it predicts held-out graded answers at least as well
(Section~\ref{sec:probes}). A \emph{type} of
document is a calculator, a financial topic, an exercise, a group of legal rules or a function of a library, and a
\emph{family} is a set of types that we hold out together.

\subsection{Settings, models and grading}

We evaluate twelve settings with different documents and accept rules, and four more families of new types of documents. Table~\ref{tab:evals} lists their models, document choices, sizes and grading.

\begin{table*}[tbp]\centering\footnotesize
\setlength{\tabcolsep}{4pt}
\begin{tabular}{@{}P{1.1in}P{1.1in}P{1.3in}P{1.2in}P{0.75in}P{0.62in}@{}}
\toprule
Evaluation & Models & Document arms & Size & Accept rule & Pre-reg. \\
\midrule
Coding skills & 5 commercial, 4 open & none, top 1, top 5, exact & 1,777 requests, 343 skills & rubric judge & no \\
Open-domain QA & 5 open (7B to 70B) & none, retrieved, answer-bearing & 3,000 questions & exact match & yes \\
TriviaQA and NQ, new & same 5 & none, answer-bearing, look-alike & 4,000 questions & exact match & yes \\
PopQA pilot & Llama 8B and 70B & none, retrieved, right & 300 questions & exact match & pilot \\
SciFact & 2 encoders, 3 Qwen3 & none, cited, retrieved & 1,109 claims & label match & yes \\
MedCalc-Bench & 5 open (7B to 70B) & none, right, look-alike & 2,357 notes, 28 calculators & benchmark rule & exploratory \\
Medical templates & same 5 & none, right & 2,200 new notes, 11 calculators & benchmark rule & yes \\
LegalBench, new & same 5 & none, retrieved rule & 1,746 instances, 12 tasks & benchmark rule & yes \\
NovelAPIBench, new & same 5 & none, retrieved API document & 1,107 tasks, 9 libraries & unit tests & yes \\
FinChain, new & same 5 & none, formula sheet & 3,197 instances, 20 topics & final answer within 5\% & yes \\
Exercism, new & same 5 & none, exercise description & 1,139 cases, 59 exercises & exact JSON value & yes \\
\midrule
Exercism, all exercises & same 5 & none, exercise description & 1,496 cases, 79 exercises & exact JSON value & yes \\
FinChain, 32 held back & same 5 & none, formula sheet & 4,423 instances, 32 topics & final answer within 5\% & yes \\
MedCalc-Bench, 27 held back & same 5 & none, retrieved, right & 953 new notes, 27 calculators & benchmark rule & yes \\
MedCalc-Bench, 27 held back, case reports & same 5 & none, right, look-alike & 1,592 case reports, 27 calculators & benchmark rule & yes \\
CodeUpdateArena & same 5 & none, own update note & 663 tasks, 54 functions & unit tests, updated library & yes \\
\midrule
Commercial frontier (5 pools) & same 5 + GPT-5.6-Sol & none, top document & 5 procedure pools & each pool's rule & partly \\
Clinical workflow & 4 commercial & none, top of 91 guides and protocols & 120 workflows, 12 panels & every step passes & no \\
Coding workflow & 4 commercial & none, top of 466 specifications and skills & 100 workflows, 50 exercises & unit tests & no \\
\midrule
Open-domain QA, second draw & same 5 & none, retrieved, answer-bearing & 3,000 new questions & exact match & yes \\
MedCalc-Bench, Qwen3 & 5 Qwen3 (1.7B to 32B) & none, right, look-alike & 2,357 notes, 28 calculators & benchmark rule & yes \\
MedCalc-Bench, case reports & 5 open (7B to 70B) & none, right, look-alike & 506 case reports, 11 calculators & benchmark rule & yes \\
\bottomrule
\end{tabular}
\caption{\textbf{Evaluated settings, commercial frontier pools, multi-agent workflows, and families of new document types.} The first eleven rows hold the twelve single-step open-pool settings
(TriviaQA and NQ share a row) of Tables~\ref{tab:headline} and~\ref{tab:headline_facts}; the next five hold held-out families (Appendix~\ref{app:transfer}); the next three hold the GPT-5.6-Sol frontier pools (Appendix~\ref{app:costlargest}) and multi-agent workflows (Appendix~\ref{app:multiagent}); the final three hold cross-draw/backbone confirmations (Appendices~\ref{app:rq1},~\ref{app:transfer},~\ref{app:wrapper}). The five open models are Qwen2.5-7B,
Llama-3.1-8B, Mistral-7B, Gemma-2-27B and Llama-3.1-70B.}\label{tab:evals}
\end{table*}

\paragraph{Coding skills.}
In coding skills, we grade every model's answer to every request with and without its top document in a grid called the \emph{matrix} (Appendix~\ref{app:matrix}). The comparisons use the 1,750 requests for which every model's answers are all graded.

We use five commercial endpoints: Composer 2.5, Claude Haiku 5.5, GPT-5.6 Luna, Claude Sonnet 5.5 and Claude Opus 5.5. They answer through a coding product that meters each answer. Prices range from 0.2 cents for Haiku without a document to 10.0 cents for Opus with the top document.

To pick the top skill, we use a hybrid retriever that combines BM25 and the bge-base bi-encoder through reciprocal rank fusion. As the retrieval score, we take the score of SkillReason's public reranker. To grade each answer against the request's checklist, we use a judge.

For each skill, a generator wrote requests that name the procedure and requests that only describe the situation. In addition, the generator wrote one look-alike request that needs no skill. Another 248 requests are real developer prompts that no skill covers.

\paragraph{Other settings.}
In the other settings, open-weights models answer, in most of them the five models from 7B to 70B
(Table~\ref{tab:evals} gives the exceptions), and each benchmark's own rule grades. We use retrieved passages in TriviaQA, NQ, open-domain QA and PopQA, and paper abstracts in SciFact. We use rules in LegalBench, where the retriever puts the right rule first for only 25.7\% of the requests, API
documentation in NovelAPIBench, formula sheets in FinChain and the exercise's description in Exercism. In MedCalc-Bench and the medical templates, we use each calculator's rule as MedCalc-Bench's explanations state it:
the sentences that all its training explanations share, with no patient values.

We built the medical templates after MedCalc-Bench as a registered confirmation. They contain 2,200 fresh notes for eleven calculators, five of which are QTc formulas. The retriever puts the right rule first for every request.

We chose Exercism by a screen of two new benchmarks before its full run. In the screen, the five open models answered 357 Exercism questions and 800 FormulaReasoning questions, and the training folds predicted the shortfall of each candidate's strongest two-step design. The rule was fixed before the screen and sent the candidate with the larger shortfall to the full run if it was above 2 points. Exercism had a predicted shortfall of 4.9 points, against 1.1 for FormulaReasoning~\citep{formulareasoning}, physics problems with a sheet of the formulas they need. In Exercism, a question names an exercise and gives one probe question's input, and the answer is the case's expected value. The full run uses 1,139 cases of 59 exercises that the screen did not use.

In the two medical settings, FinChain, Exercism, LegalBench and NovelAPIBench, the request shows which calculator, topic, exercise, rule or library it needs. Thus, in these settings, we give the estimate 32 components of a request embedding in addition to the retrieval score that every estimate reads. Because we group folds by note in the medical settings, a test calculator also appears in training, and so does its per-document residual. In contrast, RQ3 tests new documents in coding skills, where we hold out whole skills.

\subsection{Costs, budgets and intervals}\label{app:recipe}

Every number of Table~\ref{tab:headline} comes from the graded answers of every (model, load) pair on every request,
with the cost of each answer, through the following steps.
\begin{enumerate}\setlength{\itemsep}{1pt}
\item \textbf{Cost of an answer.} For the commercial endpoints, the cost is the metered price of the answer in dollars:
its input, output and cache tokens at the endpoints' list prices. For an open model, the cost is an estimate of GPU
time from the operations of the answer, not a time that we measure for each model. An answer uses $2NT$ operations, with $N$ the model's parameters outside the embeddings and $T$ its prompt and generated
tokens. We convert operations to dollars at the rate that we measure for an 8B model (its H100 seconds over its
operations), at \$2.50 per H100 hour: Llama-3.1-8B in the same setting, Qwen3-8B on SciFact, and Llama-3.1-8B on
MedCalc-Bench for Exercism, the held-back calculators, CodeUpdateArena and the reasoning budget.
\item \textbf{Costs at decision time.} The decision uses the mean cost of each pair over the training folds. The
realized cost of a design on a test fold is the mean cost of the answers that it chose.
\item \textbf{Budgets.} Each setting has nine budgets, spaced evenly in log scale from the mean cost of its cheapest
pair to that of its most expensive pair. A design reaches a budget when every test fold has a value of $v$ whose cost on its training folds fits it
(step 4).
The cost window is the set of budgets that every compared design reaches. The top budget is the largest budget of the
window, where every pair is affordable.
\item \textbf{Choice of $v$ and of thresholds.} For test fold $k$ and a budget, we decide on the other four folds, each
held out in turn, for 40 or 60 values of $v$ spaced in log scale. We keep the value whose mean realized cost there fits
the budget, with the best accept rate, and ties go to the cheaper value. With the batch price, the estimated cost of
the pairs chosen for the requests of fold $k$ must also fit. A design with one threshold tunes it on the same folds for
value and for accept rate, and keeps the tuning with the better accept rate.
\item \textbf{Intervals.} A gain is ours minus a design, averaged over the cost window. Its 95\% paired bootstrap
interval resamples the setting's unit (skill groups in coding skills, APIs on NovelAPIBench, notes in the medical
settings, types of documents where stated, and requests elsewhere) 1,000 times. Every fit, every value of $v$ and every threshold stays fixed, so an
interval is conditional on the fitting and the choice of $v$.
\end{enumerate}

\begin{algorithm}[tb]
\caption{\method{}: the decision for one request. $\hat U$ is Eq.~\eqref{eq:value} with estimates in
place, and $(\hat m,\hat\ell)$ the chosen pair.}\label{alg:serve}
\begin{algorithmic}[1]
\REQUIRE request $q$; models $\mathcal{M}$; value $v$; costs $\widehat{\text{cost}}$; frozen retriever and router;
fitted estimates; per document $s$: probe rates $\tilde p_m(s,\cdot)$, probe-question embeddings, $\tilde n_s$, $n_{ms}$, $\delta_{ms\ell}$
\STATE Retrieve the top document $s$ and its retrieval score $c(q,s)$; compute $\rho(q,s)$ \COMMENT{Sec.~\ref{sec:direct}}
\FOR{each model $m\in\mathcal{M}$}
  \STATE $\mathbf{g}_m(q)\gets h_m(q)$, the router's log-odds, if there is a router; else $\mathbf{x}(q)$
  \STATE $\boldsymbol{\phi}_m(q)\gets$ Eq.~\eqref{eq:features}
  \STATE $\hat p(m,\text{none})\gets$ Eq.~\eqref{eq:direct}
  \STATE $\hat p(m,\text{load})\gets$ Eq.~\eqref{eq:blend}, from Eqs.~\eqref{eq:direct} and~\eqref{eq:testlevel}
  \FOR{$\ell\in\{\text{none},\text{load}\}$}
    \STATE $\hat p(m,\ell)\gets\sigma\bigl(\mathrm{logit}\,\hat p(m,\ell)+\delta_{ms\ell}\bigr)$ \COMMENT{Eq.~\eqref{eq:docterm}}
    \STATE $\hat U(m,\ell)\gets v\,\hat p(m,\ell)-\widehat{\text{cost}}(m,\ell)$ \COMMENT{Eq.~\eqref{eq:value}}
  \ENDFOR
\ENDFOR
\STATE $(\hat m,\hat\ell)\gets\arg\max_{m,\ell}\hat U(m,\ell)$
\STATE \textbf{return} $\hat m$, with $s$ in its prompt if $\hat\ell=\text{load}$
\end{algorithmic}
\end{algorithm}

\subsection{How we fit the Section~3 estimator}\label{app:mstep}

We fit the direct logistic estimator of Eq.~\eqref{eq:direct} with an L2 ridge penalty and keep each fitted weight within $\pm 12$ in log-odds: ridge 1 when request features $\mathbf{x}(q)$ are active, and 0.01 on the smaller score-only feature set. Model-specific probe blend parameters $(\gamma_{m,0},\gamma_{m,1},\eta_m)$ are fitted jointly across models via gradient optimization (with non-negative $\eta_m$ initialized near uniform), while fallback parameters are handled by the ridge-regularized per-model head. The alternative structured EM fit used only for legacy ablations is detailed in Appendix~\ref{app:structured}.

\subsection{The correction for each document and the probe check}\label{app:docterm}

This subsection gives the details of the last two paragraphs of Section~\ref{sec:probes}, which every reading of the
main text uses.

\begin{figure}[t]\centering
\includegraphics[width=\columnwidth]{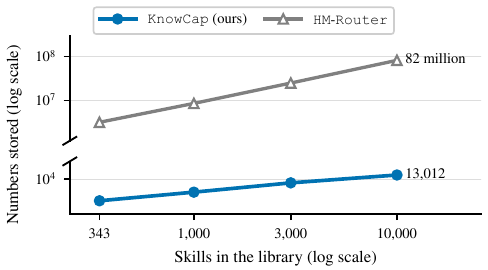}
\caption{\textbf{A router that learns each document as a separate option stores thousands of times more numbers than
\method{} as the library grows.} Coding skills, four open models. Both axes use log scales, and the y axis is broken.
Neither count includes the shared retriever and its index. \hmrouter{}: its parameters and the two vectors it keeps for
each document, with a route for every document. \method{}: the 16 coefficients of its direct estimate, fitted once on
343 skills, and two numbers for each model and document with graded answers.}\label{fig:libscale}
\end{figure}

\paragraph{The correction.} For each test fold, we compute $\delta_{ms\ell}$ of Eq.~\eqref{eq:docterm} from the
training folds only. Here $\mu_{ms\ell}$ is the mean chance that the estimate, fitted on the same training folds, gives
to these training requests. We clip every chance to $[0.005,0.995]$ before the log-odds. We add the term to the
request-level estimate after the blend of Eq.~\eqref{eq:blend}, for both loads, and on the training requests as well,
so that the inner folds that choose the value $v$ see the same estimate. The structured estimate of
Appendix~\ref{app:structured} has no correction, so its loading threshold is that of the first version. The comparisons with \hmrouter{} use the load decision of Section~\ref{sec:estimate}'s estimate with this correction (Appendix~\ref{app:protocol}). \mft{} and \mfn{} rank the models by the
corrected no-document chance, as Eq.~\eqref{eq:modelfirst} defines them, so every restricted design reads the same
estimate as \method{}. We fixed $\kappa=10$ before any test, so that a document with ten graded
requests moves the estimate halfway to its observed rate. A document with no graded answers has no stored term. The
stored terms are two numbers for each model and document with graded answers: from 110 on the templates to 790 on
Exercism, and 13,012 at the 10,000 skills of the library sweep (Figure~\ref{fig:libscale}).

\paragraph{The probe check.} In each outer test fold, we fit the estimate twice on the training folds, once with the
probe and once without it, both with the correction. Each fit gives held-out chances on its inner folds. On the inner
requests whose document has a probe, we compare the log-loss of the chance with the document. The fold keeps the probe
unless the fit without it is lower by more than 0.005. The decision then reads the kept fit's chances for that fold. In
the four main settings with probes, the check keeps the probe in every fold. With no graded answer on a new type, it
keeps the probe in every fold of MedCalc-Bench, FinChain, the 27 calculators and FinChain's new topics, in four or five
of five folds on the templates, and drops it in every fold on Exercism.

\paragraph{Why these two parts.} With 10 graded requests of each new type, the estimate without the correction trailed
a simple rule that uses each model's observed accept rate per type, with and without the document. Pooled over seven
families of new types, it was 1.9 points behind, below zero over types. The correction removes this gap: it adds 2.7
points with 10 graded requests, and nothing with none. A moment-matched empirical-Bayes variant setting pseudocounts
from out-of-fold variance matches fixed $\kappa=10$ within $-$0.27 to +0.22 points across all seven procedure and API
settings (every 95\% interval spans zero), whereas data-tuned strength on small new-type samples corrected too little. The probe check never lowers the pooled accept rate. Appendix~\ref{app:ledger}
records these tests.

\subsection{The coding-skills matrix}\label{app:screen}\label{app:matrix}

The screening counts describe the data. Table~\ref{tab:screen} summarizes the screening counts behind the matrix. We retain refusals to act in the utility analysis; removing them raises every design's accept rate without changing the ordering.

\begin{table*}[tbp]\centering\small
\resizebox{\textwidth}{!}{\begin{tabular}{@{}lrl@{}}
\toprule
Stage & count & note \\
\midrule
Skills in the stars catalog & 343 & most-starred public SKILL.md files \\
Skills with explicit requests after the leakage check & 318 & up to three per skill; 289 skills have three, 14 two, 15 one \\
Skills with an implicit request & 287 & one per skill \\
Skills with a look-alike request & 332 & one per skill \\
Real developer requests, uncovered & 248 & 148 general, 100 short, from DevGPT \\
(request, model) pairs, nine models & 15,993 & \\
Pairs with both cells of the load decision graded & 15,907 & 86 lost to errored calls \\
Commercial answers graded / answered & 34,179 / 34,300 & 121 ungraded (101 answer errors, 65 of them Sonnet's policy refusals) \\
Commercial rows in the utility analysis carrying a refusal to act & 3,998 of 10,394 & without them, each load rule of a separate check gains 5 to 6 points, in nearly the same order \\
\bottomrule
\end{tabular}}
\caption{\textbf{Removing refusals raises the accept rate of every load rule but barely changes their order.} Screening counts for the stars catalog.}\label{tab:screen}
\end{table*}

\subsection{Glossary of metrics and symbols}\label{app:glossary}

Table~\ref{tab:glossary} collects key evaluation terms and notation used across the main text and appendices.
\begin{table*}[tbp]\centering\small
\resizebox{\textwidth}{!}{%
\begin{tabular}{@{}ll@{}}
\toprule
Term / Symbol & Definition \\
\midrule
Pair $(m,\ell)$ & Model $m \in \mathcal{M}$ paired with document load $\ell \in \{\text{none}, \text{load}\}$ (no doc vs.\ retrieved top-1 doc). \\
$v,\; R,\; S$ & Quality value ($v$, USD per accept); cost multiplier $R = \text{cost}(\text{Ref})/\text{cost}(\method{})$; relative baseline cost $S = \text{cost}(\text{Base})/\text{cost}(\method{})$ at matched target. \\
$98\%$ target & $0.98 \times \text{accept rate}$ of the document-augmented reference LLM (e.g.\ All-Sol+Doc or strongest open LLM+Doc). \\
\mfn{}, \mft{}, \mfb{} & Model-first two-step routers: never load (\text{N}), threshold on retrieval score (\text{T}), or best per-model load (\text{B}). \\
\lfa{}, \lft{}, \mname{LF-B} & Load-first two-step routers: always load (\text{A}), threshold on retrieval score (\text{T}), or jointly load-first (\text{B}). \\
\fixed{}, \noprobe{} & Constant single-choice/mixture baseline fitted on training folds; \method{} without per-doc probe features. \\
\bottomrule
\end{tabular}}
\caption{\textbf{Glossary of evaluation terms and notation.} Batch-price evaluations enforce both training and test budget constraints unless labeled nested.}\label{tab:glossary}
\end{table*}

\section{Help and harm from one document}\label{app:failure}

This appendix gives the evidence behind Section~\ref{sec:motivation}. We measure how the same document helps one model and harms another. To distinguish how right answers are lost, we compare losses shared across models with losses confined to one. We then examine what goes wrong and measure the accept-rate loss from using a library checked on another model. Finally, we test the probe on new documents and count the broken answers and missed fixes that each design delivers. We report 95\% intervals in brackets.

\paragraph{Measures of help and harm.}
To measure these differences, we compare each model's answers with and without a document. We call an answer that is right without the document and wrong with it a \emph{break}, and the reverse a \emph{fix}. Here, a \emph{pair} is a document and a model. For each pair, we define the document's \emph{effect} as its accept rate with the document minus without, in points over the document's requests. We read only documents with at least 20 requests. For \emph{reliable harm}, we require an effect of at most $-10$ points and a 95\% interval below zero. For \emph{reliable help}, we require at least $+10$ points and an interval above zero. We form these intervals from 2,000 bootstrap draws of the document's requests. A \emph{split} document reliably helps one model and reliably harms another. If every effect were zero, reliable harm would appear by chance in at most 2.5\% of pairs and 12.5\% of documents across five models. We make no correction for the number of pairs. For other comparisons, a \emph{reliable} difference has a 95\% interval that excludes zero.

\paragraph{Help and harm across documents.}
With these definitions, we read 111 documents across seven procedure inputs in Table~\ref{tab:failure-inputs}. Across inputs, we find 100 distinct texts (Table~\ref{tab:failure-kinds}). Of these texts, 31 reliably harm at least one model, 24 are split, and 15 substantially reorder which model has the highest accept rate (where the top model chosen with the document on four of five request parts beats the no-document top model by at least 10 points on the fifth part, 95\% CI above zero, with the no-document choice at least as accurate without it; Table~\ref{tab:failure-inputs}). Outside coding skills (0 of 25 pairs) and FinChain (28.0\%), 4.0 to 6.4\% of pairs show reliable harm. Within FinChain, 12 of 20 formula sheets are split. Without FinChain, 16 of 80 texts reliably harm a model and 12 of 80 are split. From the text alone, two labellers sort each text by what it asks the model to do and agree on the kind for 84 of 100 texts. We find split texts among plain formulas, formulas with a unit conversion, decision rules and legal tests, and methods to write code, but none among scores and checklists. These kinds follow the settings closely: all 20 FinChain sheets are plain formulas, all 20 Exercism descriptions are methods to write code and all 8 LegalBench rules are decision rules. Thus, the kind of a document is hard to separate from its domain. Formulas with a unit conversion have 36\% split texts, below 43\% for plain formulas. To check whether the model differences repeat, we divide each document's requests into two halves by a fixed hash of their ids. After subtracting each document's mean effect from each pair's effect, we find rank correlation (Spearman) between halves of 0.79 [0.72, 0.85], or 0.76 [0.67, 0.83] without FinChain.

\begin{table*}[tbp]\centering
{\footnotesize\setlength{\tabcolsep}{4pt}
\resizebox{\ifdim\width>\linewidth\linewidth\else\width\fi}{!}{%
\begin{tabular}{@{}lrrrrrr@{}}
\toprule
Input & \multicolumn{1}{c}{\begin{tabular}[b]{@{}c@{}}Documents\\read (of all)\end{tabular}} & \multicolumn{1}{c}{\begin{tabular}[b]{@{}c@{}}Reorders\\models\end{tabular}} & \multicolumn{1}{c}{\begin{tabular}[b]{@{}c@{}}Pairs with reliable\\harm, \% (count)\end{tabular}} & \multicolumn{1}{c}{\begin{tabular}[b]{@{}c@{}}Split\\documents\end{tabular}} & \multicolumn{1}{c}{\begin{tabular}[b]{@{}c@{}}Repeat between\\halves\end{tabular}} & \multicolumn{1}{c}{\begin{tabular}[b]{@{}c@{}}Library checked on\\another model\end{tabular}} \\
\midrule
Coding skills & 5 of 333 & 1 of 5 & 0.0 (0 of 25) & 0 & 0.11\,{\scriptsize[$-$0.47, 0.55]} & $-$0.5\,{\scriptsize[$-$2.4, +1.6]} \\
MedCalc-Bench & 25 of 28 & 4 of 25 & 4.0 (5 of 125) & 3 & 0.86\,{\scriptsize[0.76, 0.92]} & $-$3.8\,{\scriptsize[$-$6.1, $-$1.9]} \\
Medical templates & 11 of 11 & 2 of 11 & 5.5 (3 of 55) & 2 & 0.97\,{\scriptsize[0.91, 0.99]} & $-$4.4\,{\scriptsize[$-$9.6, $-$0.7]} \\
LegalBench & 8 of 12 & 0 of 8 & 5.0 (2 of 40) & 2 & 0.68\,{\scriptsize[0.47, 0.83]} & $-$3.1\,{\scriptsize[$-$4.5, $-$2.3]} \\
FinChain & 20 of 20 & 4 of 20 & 28.0 (28 of 100) & 12 & 0.92\,{\scriptsize[0.86, 0.95]} & $-$6.4\,{\scriptsize[$-$8.2, $-$4.5]} \\
Exercism & 20 of 59 & 3 of 20 & 4.0 (4 of 100) & 3 & 0.59\,{\scriptsize[0.30, 0.83]} & $-$3.7\,{\scriptsize[$-$5.9, $-$1.9]} \\
27 held-out calculators & 22 of 25 & 2 of 22 & 6.4 (7 of 110) & 4 & 0.75\,{\scriptsize[0.62, 0.85]} & $-$4.7\,{\scriptsize[$-$6.5, $-$2.8]} \\
\midrule
Pooled & 111 & 15 of 100 texts &  &  & 0.79\,{\scriptsize[0.72, 0.85]} &  \\
Pooled without FinChain & 91 &  &  &  & 0.76\,{\scriptsize[0.67, 0.83]} &  \\
\bottomrule
\end{tabular}}
}
\caption{\textbf{How often a procedure document reliably harms a model, reorders models, and carries harm across models.} Read: documents with 20 or more requests. Reorders: texts where top-choice accept flips between models (pooled: 15 of 100 distinct texts reorder, 12 compress cost, 73 neither). Reliable harm: at most $-$10 points, its 95\% interval from 2,000 draws of the document's requests below zero; chance: 2.5\%. Split: reliably harms one model and helps another. Repeat: rank correlation of each pair's effect minus the document's mean between two halves of the requests. Library: accept with documents that helped another model minus with those that helped this one; 95\% intervals over 2,000 draws of documents.}\label{tab:failure-inputs}
\end{table*}

\begin{table}[tbp]\centering
{\footnotesize\setlength{\tabcolsep}{4pt}
\resizebox{\ifdim\width>\linewidth\linewidth\else\width\fi}{!}{%
\begin{tabular}{@{}lrrr@{}}
\toprule
Kind of document & \multicolumn{1}{c}{\begin{tabular}[b]{@{}c@{}}Distinct\\texts\end{tabular}} & \multicolumn{1}{c}{\begin{tabular}[b]{@{}c@{}}With reliable\\harm\end{tabular}} & \multicolumn{1}{c}{\begin{tabular}[b]{@{}c@{}}Split\\texts\end{tabular}} \\
\midrule
Plain formulas & 28 & 16 & 12 \\
Formulas with a unit conversion & 11 & 4 & 4 \\
Decision rules and legal tests & 8 & 2 & 2 \\
Methods to write code & 23 & 4 & 3 \\
Scores and checklists & 14 & 1 & 0 \\
\midrule
Disputed & 16 & 4 & 3 \\
\midrule
All & 100 & 31 & 24 \\
\bottomrule
\end{tabular}}
}
\caption{\textbf{The distinct document texts of the procedure inputs, by what each asks the model to do.} A text read in two inputs counts once (100 texts behind 111 documents). Two labellers sorted each text from the text alone; they agree on 84 of 100, and a disputed text is one where they differ. Unit conversion: a unit or scale conversion of the formula's inputs. Reliable harm and split as in Table~\ref{tab:failure-inputs}, in at least one input that reads the text.}\label{tab:failure-kinds}
\end{table}

\paragraph{Shared and single breaks.}
To distinguish breaks shared across models from those confined to one, we compare requests in Table~\ref{tab:failure-breaks}. Here, AUROC is the chance that a signal ranks a break above a kept right answer. In TriviaQA, NQ, open-domain QA and PopQA, among models right without the document, another model breaks 66 to 80\% of the time when one breaks, against 4 to 6\% when it does not. With a passage that holds the answer, 8 to 13\% of right answers break, against 54 to 84\% when it does not. Here, the retrieval score reaches AUROC 0.62 to 0.77. In six of seven procedure and API settings, a model breaks only 1.0 to 3.0 times as often when another breaks. In these six, exactly one model breaks on 62.0 to 72.1\% of requests with a break and at least three models right without the document. In coding skills, MedCalc-Bench, templates and LegalBench, the score is near chance (0.48 to 0.53). In contrast, our predicted loss fitted without the request reaches 0.62 to 0.75 in three of them. NovelAPIBench is the exception among these settings: one model breaks on only half of its 8 requests with a break and three or more right models, and the score reaches 0.76. SciFact is the exception among fact settings: exactly one model breaks on 49.6\% of its requests with a break, and the score is at 0.47. On SciFact, an abstract that only looks relevant and holds no evidence lowers Qwen3-1.7B's accept rate by 75 points, while Qwen3-8B gains 11 points.

\begin{table}[tbp]\centering
{\footnotesize\setlength{\tabcolsep}{3pt}
\resizebox{\ifdim\width>\linewidth\linewidth\else\width\fi}{!}{%
\begin{tabular}{@{}lrrrr@{}}
\toprule
 & & & \multicolumn{2}{c}{AUROC for a break} \\
\cmidrule(l){4-5}
Setting & \multicolumn{1}{c}{\begin{tabular}[b]{@{}c@{}}Co-break\\ratio\end{tabular}} & \multicolumn{1}{c}{\begin{tabular}[b]{@{}c@{}}Single\\breaks (\%)\end{tabular}} & \multicolumn{1}{c}{\begin{tabular}[b]{@{}c@{}}retrieval\\score\end{tabular}} & \multicolumn{1}{c}{\begin{tabular}[b]{@{}c@{}}our predicted\\loss\end{tabular}} \\
\midrule
\multicolumn{5}{@{}l}{\itshape Fact settings} \\
\quad TriviaQA & 21.88 & 34.2 & 0.73 & 0.72 \\
\quad NQ & 13.68 & 36.1 & 0.62 & 0.62 \\
\quad Open-domain QA & 19.95 & 31.2 & 0.66 & 0.66 \\
\quad SciFact & 4.14 & 49.6 & 0.47 & 0.47 \\
\quad PopQA (pilot) & 21.60 & $^{a}$ & 0.77 & 0.74 \\
\midrule
\multicolumn{5}{@{}l}{\itshape Procedure and API settings} \\
\quad Coding skills & 2.44 & 67.0 & 0.48 & 0.49 \\
\quad MedCalc-Bench & 3.02 & 66.3 & 0.53 & 0.65 \\
\quad Medical templates & 1.75 & 72.1 & 0.50 & 0.75 \\
\quad LegalBench & 1.34 & 66.8 & 0.50 & 0.62 \\
\quad NovelAPIBench & 5.57 & 50.0 & 0.76 & 0.75 \\
\quad FinChain & 2.39 & 62.0 & 0.65 & 0.72 \\
\quad Exercism & 1.05 & 63.6 & 0.37 & 0.70 \\
\bottomrule
\end{tabular}}
}
\caption{\textbf{How breaks are shared across models, and how well two signals rank them.} Break: right without the document, wrong with it. Co-break ratio: the chance that a model breaks when another breaks over the chance when it does not, both right without the document; mean over pairs. Single: of requests with a break and three or more right models, the share with one break. AUROC: the chance that the signal ranks a break above a kept right answer; mean over models. $^{a}$Not defined: the setting has 2 models.}\label{tab:failure-breaks}
\end{table}

\paragraph{Errors behind the breaks.}
For the ten largest reliable harms, we audit 147 items, taking one pair per distinct text and up to 15 breaks per pair (Table~\ref{tab:failure-audit}). With a labelling model that sees no number, we find 103 wrong answers, comprising 57 wrong applications of the document and 46 cases that discard correct working for a bare wrong answer. In addition, 39 fail only on answer form, and 5 were right without the document only by luck or on form. For example, with the Bazett formula, Gemma-2-27B converts the time between beats to milliseconds where the formula needs seconds, so the result comes out about 30 times too small. Of the 39 form failures, 38 copy the document's own examples: FinChain examples that end without the grader's \texttt{Final answer:} line, and an Exercism answer inside a JSON object. Two instances of the labelling model produce byte-identical files, so we treat the labels as one judgment. In a blind check of 30 items, one author agrees with the model on 14 of 16 items with a definite label. Under the registered rule, only five pairs reach 80\% wrong answers, below the required eight. After the read, we also count form failures because scripts in agent pipelines can reject them. Under this unregistered reading, 142 of 147 (96.6\%) are failures and all ten pairs reach 80\%.

\begin{table*}[tbp]\centering
{\footnotesize\setlength{\tabcolsep}{4pt}
\resizebox{\ifdim\width>\linewidth\linewidth\else\width\fi}{!}{%
\begin{tabular}{@{}lllrrrrr@{}}
\toprule
Setting & Document & Model & \multicolumn{1}{c}{\begin{tabular}[b]{@{}c@{}}Effect\\(points)\end{tabular}} & \multicolumn{1}{c}{\begin{tabular}[b]{@{}c@{}}Audited\\breaks\end{tabular}} & \multicolumn{1}{c}{\begin{tabular}[b]{@{}c@{}}Wrong\\answers\\{\scriptsize labels 1 to 4}\end{tabular}} & \multicolumn{1}{c}{\begin{tabular}[b]{@{}c@{}}Form\\failure\\{\scriptsize label 5}\end{tabular}} & \multicolumn{1}{c}{\begin{tabular}[b]{@{}c@{}}Right by luck\\without document\\{\scriptsize label 6}\end{tabular}} \\
\midrule
Medical templates & \texttt{calc11} & Gemma-2-27B & $-$99.0 & 15 & 15 & 0 & 0 \\
FinChain & \texttt{topic1} & Qwen2.5-7B & $-$67.5 & 15 & 14 & 0 & 1 \\
FinChain & \texttt{topic2} & Qwen2.5-7B & $-$52.5 & 15 & 15 & 0 & 0 \\
FinChain & \texttt{topic10} & Llama-3.1-8B & $-$50.0 & 15 & 5 & 10 & 0 \\
FinChain & \texttt{topic12} & Mistral-7B & $-$49.4 & 15 & 15 & 0 & 0 \\
FinChain & \texttt{topic14} & Mistral-7B & $-$47.5 & 15 & 9 & 6 & 0 \\
FinChain & \texttt{topic13} & Llama-3.1-8B & $-$46.2 & 15 & 4 & 10 & 1 \\
Exercism & \texttt{doc42} & Llama-3.1-70B & $-$44.4 & 12 & 0 & 12 & 0 \\
27 held-out calculators & \texttt{calc60} & Gemma-2-27B & $-$42.5 & 15 & 15 & 0 & 0 \\
27 held-out calculators & \texttt{calc30} & Llama-3.1-8B & $-$37.5 & 15 & 11 & 1 & 3 \\
\midrule
All ten pairs &  &  &  & 147 & 103 & 39 & 5 \\
\bottomrule
\end{tabular}}
}
\caption{\textbf{An audit of the breaks behind the ten largest reliable harms.} One pair per distinct text; up to 15 breaks each. Effect: accept points with the document minus without. Wrong answer: a true error with the document. Form failure: looks right, fails the grader's form rule. The labels are one labelling model's judgment; two instances gave byte-identical files. An author's blind check of 30 items agrees on 14 of the 16 items with a definite label; both differences are answers that fail only on the missing answer line.}\label{tab:failure-audit}
\end{table*}

\paragraph{Libraries checked on another model.}
Because the effects differ by model, we test whether a document checked for one model helps another. We call a document \emph{checked for} model A when A's accept rate rises with it on the choosing half of its requests. We score on the other half, then swap halves. Among documents checked for A, model B's effect is negative in 20.4\% of the (document, A, B) cases (518 of 2,544) and at most $-10$ points in 9.9\%. When B uses the library checked for A in place of the library checked for B, we measure losses of 3.1 to 6.4 points in six of seven inputs (Table~\ref{tab:failure-inputs}). For these losses, the 95\% intervals from 2,000 draws of documents lie below zero. On coding skills, the change is $-0.5$ [$-2.4$, $+1.6$], with 5 skills read. Within the templates, Gemma-2-27B loses 17.4 points with the library checked for Qwen2.5-7B against the library checked for Gemma-2-27B. For this change, the interval is [$-37.0$, $-2.8$].

\paragraph{New documents.}
Before grading task answers for new documents, we instead use their \emph{probes}, sets of questions written from each document (Appendix~\ref{app:settings}). We define \emph{probe rates} as each model's accept rates on those questions, with and without the document. Using the probe's \emph{effect}, its rate with the document minus without, we find a Spearman rank correlation of 0.54 [0.45, 0.62] with the measured effect over 560 pairs of 112 documents in seven families, groups of document types held out together. Here, we count FinChain twice, for its 20 development topics and 32 new topics. For pairs not helped, the probe effect reaches AUROC 0.73, and for harmed pairs, 0.78. On the 27 held-out calculators, we obtain Spearman 0.44, AUROC 0.60 for harmed pairs and 0.65 for pairs not helped. However, the rule \emph{do not load when the probe shows no gain} stops 79.5\% of harmed pairs (66 of 83) and 19.4\% of reliably helped pairs (38 of 196), above the registered 10\% limit. Thus, \method{} uses the probe as one input of its estimate, not as a rule on its own.

\paragraph{Delivered breaks and missed fixes.}
In Table~\ref{tab:failure-designs}, we compare delivered answers for the resulting decisions. We count a \emph{broken answer delivered} when a design loads and its model breaks, and a \emph{missed fix} when it does not load and its model would be fixed. Over the \emph{cost window}, the budgets every design reaches, we average both in points of all requests. Against \lfa{}, \method{} delivers reliably fewer broken answers in 10 of 12 settings. Against \mft{}, we find changes of $-6.2$ [$-7.2$, $-5.3$] on MedCalc-Bench and $-1.8$ [$-2.4$, $-1.3$] on the templates. We also find reliably negative changes in open-domain QA, NQ and Exercism. However, we find $+3.2$ points in LegalBench as \mft{} loads rarely and misses fixes. In FinChain, \mft{} also loads rarely, with a change of $+1.0$. On SciFact and NovelAPIBench, the change is $+0.5$.

Against \mfb{}, \method{} delivers more broken answers in TriviaQA, LegalBench, NQ and FinChain, fewer on the templates, and no reliable difference in the other seven. Yet it misses reliably fewer fixes in ten settings. The accept-rate gain over \mfb{} is 14.0 points on the templates, 6.7 on MedCalc-Bench and 0.2 to 1.9 elsewhere, except $-0.4$ on PopQA. Thus, we find that comparing the chosen model's two loads delivers about as few broken answers as the joint decision, and fewer in four settings, while the joint decision misses fewer fixes.

\begin{table*}[tbp]\centering
{\footnotesize\setlength{\tabcolsep}{3.6pt}
\begin{tabular}{@{}lrrrrrrrr@{}}
\toprule
 & \multicolumn{4}{c}{Broken answers delivered} & \multicolumn{4}{c}{Fixes missed} \\
\cmidrule(lr){2-5}\cmidrule(l){6-9}
Setting & \multicolumn{1}{c}{\begin{tabular}[b]{@{}c@{}}\lfa{}\\{\scriptsize always loads}\end{tabular}} & \multicolumn{1}{c}{\begin{tabular}[b]{@{}c@{}}\mft{}\\{\scriptsize one threshold}\end{tabular}} & \multicolumn{1}{c}{\begin{tabular}[b]{@{}c@{}}\mfb{}\\{\scriptsize best load}\end{tabular}} & \multicolumn{1}{c}{\begin{tabular}[b]{@{}c@{}}\method{}\\{\scriptsize \phantom{x}}\end{tabular}} & \multicolumn{1}{c}{\begin{tabular}[b]{@{}c@{}}\lfa{}\\{\scriptsize always loads}\end{tabular}} & \multicolumn{1}{c}{\begin{tabular}[b]{@{}c@{}}\mft{}\\{\scriptsize one threshold}\end{tabular}} & \multicolumn{1}{c}{\begin{tabular}[b]{@{}c@{}}\mfb{}\\{\scriptsize best load}\end{tabular}} & \multicolumn{1}{c}{\begin{tabular}[b]{@{}c@{}}\method{}\\{\scriptsize \phantom{x}}\end{tabular}} \\
\midrule
\multicolumn{9}{@{}l}{\itshape Fact settings} \\
\quad TriviaQA & \cellcolor{oursabl}7.7 & 2.2 & \textbf{1.0} & \cellcolor{oursrow}2.0 & \cellcolor{oursabl}0.0 & 5.2 & 6.5 & \cellcolor{oursrow}\textbf{4.5} \\
\quad NQ & \cellcolor{oursabl}6.3 & 6.0 & \textbf{4.7} & \cellcolor{oursrow}5.4 & \cellcolor{oursabl}0.0 & \textbf{0.8} & 3.5 & \cellcolor{oursrow}\textbf{0.8} \\
\quad Open-domain QA & \cellcolor{oursabl}6.5 & 5.8 & \textbf{4.3} & \cellcolor{oursrow}4.5 & \cellcolor{oursabl}0.0 & \textbf{0.6} & 4.0 & \cellcolor{oursrow}1.8 \\
\quad SciFact & \cellcolor{oursabl}9.3 & \textbf{6.9} & 7.5 & \cellcolor{oursrow}7.4 & \cellcolor{oursabl}0.0 & 3.4 & 2.5 & \cellcolor{oursrow}\textbf{2.3} \\
\quad PopQA (pilot) & \cellcolor{oursabl}5.7 & 5.3 & \textbf{4.4} & \cellcolor{oursrow}5.3 & \cellcolor{oursabl}0.0 & 1.2 & \textbf{1.1} & \cellcolor{oursrow}1.3 \\
\midrule
\multicolumn{9}{@{}l}{\itshape Procedure and API settings} \\
\quad Coding skills & \cellcolor{oursabl}4.7 & \textbf{3.0} & 3.4 & \cellcolor{oursrow}\textbf{3.0} & \cellcolor{oursabl}0.0 & 2.5 & \textbf{1.7} & \cellcolor{oursrow}\textbf{1.7} \\
\quad MedCalc-Bench & \cellcolor{oursabl}5.9 & 9.7 & \textbf{3.5} & \cellcolor{oursrow}\textbf{3.5} & \cellcolor{oursabl}0.0 & 3.2 & 4.1 & \cellcolor{oursrow}\textbf{2.0} \\
\quad Medical templates & \cellcolor{oursabl}4.0 & 3.4 & 2.0 & \cellcolor{oursrow}\textbf{1.6} & \cellcolor{oursabl}0.0 & 6.9 & 2.5 & \cellcolor{oursrow}\textbf{1.6} \\
\quad LegalBench & \cellcolor{oursabl}12.7 & \textbf{0.0} & 2.1 & \cellcolor{oursrow}3.2 & \cellcolor{oursabl}0.0 & 11.1 & 7.6 & \cellcolor{oursrow}\textbf{6.5} \\
\quad NovelAPIBench & \cellcolor{oursabl}1.1 & \textbf{0.5} & 0.7 & \cellcolor{oursrow}1.0 & \cellcolor{oursabl}0.0 & \textbf{0.0} & 0.8 & \cellcolor{oursrow}0.5 \\
\quad FinChain & \cellcolor{oursabl}6.0 & \textbf{0.3} & 0.7 & \cellcolor{oursrow}1.3 & \cellcolor{oursabl}0.0 & 4.6 & 2.6 & \cellcolor{oursrow}\textbf{2.0} \\
\quad Exercism & \cellcolor{oursabl}4.8 & 3.2 & \textbf{1.9} & \cellcolor{oursrow}2.0 & \cellcolor{oursabl}0.0 & 7.1 & 4.8 & \cellcolor{oursrow}\textbf{4.3} \\
\quad 27 held-out calculators & \cellcolor{oursabl}8.1 & 7.4 & \textbf{5.5} & \cellcolor{oursrow}5.8 & \cellcolor{oursabl}0.0 & \textbf{1.3} & 3.8 & \cellcolor{oursrow}3.2 \\
\bottomrule
\end{tabular}
}
\caption{\textbf{How often each design delivers a broken answer or misses a fix.} Points of all requests, mean over the cost window. Broken answer: the design loads, and its model is right without the document and wrong with it. Missed fix: it does not load, and its model is wrong without the document and right with it. \lfa{} always loads; \mft{} picks the model, then loads by one retrieval-score threshold; \mfb{} picks the model, then its better load. Held-out calculators: choices from their own run, without the batch price. Bold: the lowest.}\label{tab:failure-designs}
\end{table*}

\paragraph{Document or added text.}
A longer prompt could break answers by itself, so we replace the top document with an unrelated Wikipedia passage of the same length on 500 requests in each of five procedure and rule settings, and generate all three answers again in one job (Table~\ref{tab:failure-control}). The regenerated answers keep their stored grade in 95.1 to 99.7\% of cases. On the split documents, for the models they harm, the document breaks 47.3\% of right answers against 18.0\% for the passage, a difference of +29.3 [25.0, 33.4] points that lies above zero in four of five settings (Exercism holds only 19 such answers). This harm thus comes from what the document says. Over all sampled requests, however, the passage breaks at least as many right answers as the document in MedCalc-Bench, the templates and Exercism, and at most half as many only in LegalBench, where we had predicted four of five settings. Hence we report breaks per document, never as a share of requests that the document causes.

\begin{table}[tbp]\centering
{\footnotesize\setlength{\tabcolsep}{3pt}
\resizebox{\ifdim\width>\linewidth\linewidth\else\width\fi}{!}{%
\begin{tabular}{@{}lrrrrrr@{}}
\toprule
 & & \multicolumn{2}{c}{All sampled requests} & \multicolumn{3}{c}{Split documents, harmed models} \\
\cmidrule(lr){3-4}\cmidrule(l){5-7}
Setting & \multicolumn{1}{c}{C1} & \multicolumn{1}{c}{Document} & \multicolumn{1}{c}{Passage} & \multicolumn{1}{c}{Document} & \multicolumn{1}{c}{Passage} & \multicolumn{1}{c}{Difference} \\
\midrule
MedCalc-Bench & 95.1 & 39.4 & 48.1 & 88.0 & 44.0 & +44.0\,{\scriptsize[+26.7, +61.7]} \\
Medical templates & 96.9 & 27.3 & 41.3 & 70.0 & 28.9 & +41.1\,{\scriptsize[+29.7, +52.2]} \\
LegalBench & 99.7 & 19.2 & 9.2 & 40.4 & 7.0 & +33.3\,{\scriptsize[+20.0, +46.9]} \\
FinChain & 98.6 & 22.0 & 12.4 & 37.9 & 12.6 & +25.2\,{\scriptsize[+20.0, +30.2]} \\
Exercism & 98.9 & 49.4 & 53.1 & 57.9 & 47.4 & +10.5\,{\scriptsize[$-$22.7, +42.1]} \\
\midrule
All five & & & & 47.3 & 18.0 & +29.3\,{\scriptsize[+25.0, +33.4]} \\
\bottomrule
\end{tabular}}
}
\caption{\textbf{On split documents, the document breaks far more right answers than an unrelated passage of the same length; over all requests, the passage breaks at least as many in three of five settings.} Break rate (\%): the share of answers right without a document that are wrong with the top document or with the passage, averaged over the five open models; 500 sampled requests per setting, all three answers generated again in one job. C1 (\%): the share of regenerated answers with the stored grade. Split documents: the documents of Table~\ref{tab:failure-inputs} that substantially help one model and harm another, read on the models they harm (604 requests, 628 right answers in all). Difference: document minus passage, in points, with its 95\% paired bootstrap interval over requests.}\label{tab:failure-control}
\end{table}

\paragraph{Predictions and limits.}
Before the read, we registered 23 predictions on the failure-audit data. One of them could not be read, and 16 of the other 22 hold. For example, at most 25\% of documents hold half the breaks in the two medical settings. Two of the six that fail appear above: the audit's share of wrong answers and the probe rule's stops of helped pairs. In addition, a 10\% share of requests on split documents and a retrieval score near chance each appear in four procedure and API settings, where we predicted five. We also predicted lower break rates in every fact setting, but SciFact has the highest of all. Finally, we predicted that formulas with a unit conversion lead in split share, but they trail plain formulas (36\% against 43\%). As limits, our twelve primary settings score single-step answers, whereas Appendix~\ref{app:multiagent} evaluates multi-step clinical DAG and coding-agent workflows. The 20-request requirement excludes most coding skills. We chose the benchmarks for comparison, not by sampling deployed systems. Our control uses one kind of unrelated text, and a passage from the same domain could distract more. We also registered a count of breaks in the public per-trial results of SkillsBench~\citep{skillsbench}. Its per-trial files reproduce the public board in only 7 of 24 configurations, so we do not count breaks there (not a test).

\section{The published methods (RQ1)}\label{app:rq1}

This appendix gives the evidence behind Table~\ref{tab:published} and RQ1. It supports the main-text finding that
\method{} leads published methods in six of thirteen comparisons unadjusted (five after 13-row Holm correction), with no reliable loss among them; outside Table~\ref{tab:published}, \ragrouter{} at its own cost beats \method{} on LegalBench and NovelAPIBench. First, we give the paired intervals of Table~\ref{tab:published}, single-request controls for \ragrouter{}, and the second open-domain QA draw. Then, we compare Section~3's estimator on a new catalog against \hmrouter{}, which learns each document as one more option.

\subsection{Paired intervals against the published methods}\label{app:published}

The paired 95\% intervals of our gains in Table~\ref{tab:published} are, over \llmt{}, $+$0.8 [$-$0.1, 1.9] in coding skills (Holm $p=0.56$), $+$17.5 [16.2, 18.7] on the medical templates (13-row Holm $p<10^{-6}$), $+$0.7
[$-$0.4, 1.8] on LegalBench (Holm $p=0.97$) and $-$0.4 [$-$1.3, 0.4] on NovelAPIBench (resampling the fold groups of each setting);
over \ragrouter{} at or below its own cost under size-64 test-batch inference, $+$2.3 [1.2, 3.5] on TriviaQA (Holm $p=4.3\times 10^{-4}$), $-$0.6 [$-$2.1, 0.8] on NQ, $+$1.3 [0.6, 2.1] on
open-domain QA over two draws of 3,000 questions (Holm $p=0.0059$; the second confirmation draw confirms no reliable loss relative to \ragrouter{} at batch 64), $+$2.7 [1.7, 3.8] on medical templates (unadjusted $p = 1.4\times 10^{-7}$, Holm $p = 1.5\times 10^{-6}$; spend \$0.121 vs.\ \$0.151 per 1k), $+$1.5 [0.3, 2.8] on MedCalc-Bench (unadjusted $p = 0.012$, Holm $p = 0.099$; \$0.398 vs.\ \$0.456), $+$0.4 [$-$0.4, 1.2] on FinChain (\$0.087 vs.\ \$0.151), and $+$0.2 [$-$1.4, 1.8] on Exercism (\$0.197 vs.\ \$0.269) (resampling questions within each set); and on the new-skill library against \hmrouter{}, $+$0.7
[$-$0.0, 1.3] with three commercial models (unadjusted $p = 0.056$, Holm $p = 0.39$) and $+$2.9 [2.0, 4.0] with four open models (Holm $p = 5.2\times 10^{-8}$) under the Section~3 \method{} estimator (resampling target-skill groups, paired within each of the five seeds and averaged over them). Removing \ragrouter{}'s size-64 test-batch coupling changes its predictions on 3.1\% of templates, 17.2\% of MedCalc-Bench, 37.7\% of FinChain, and 11.4\% of Exercism prompts because the released \ragrouter{} implementation calls \texttt{attn\_fusion} with \texttt{batch\_first=True} on unbatched 2-D inputs, coupling documents across all 64 queries in a test batch. For budget curves, `\ragrouter{}, margin' sorts models by training-fold mean loaded cost and picks the cheapest model within score margin $\theta$ of each request's top score ($\theta$ tuned per training fold and budget). Because \ragrouter{} outputs bounded cosine similarities in $[-1,1]$ whose raw logistic transformation $\sigma(x)\in[0.27,0.73]$ compresses accuracy differences against cost, we evaluate a hybrid extension, our \emph{calibrated value rule} on its scores (`Hybrid, cal.\ value'), by fitting per-model 1-D Platt maps on the training folds' scores before Eq.~\eqref{eq:value}; because training-row scores come from out-of-fold models whose encoders saw other folds, minor cross-fold overlap can shift Platt calibration in either direction, while the calibration-free margin rule yields +10.8 on templates and +4.7 [3.5, 5.9] on MedCalc-Bench. Under deployable single-request inference, \method{} significantly beats \ragrouter{} at or below its own cost on templates, MedCalc-Bench, FinChain and Exercism (+3.1 [2.1, 4.2] templates, +3.2 [1.8, 4.5] MedCalc-Bench, +1.8 [0.8, 2.7] FinChain, and +3.2 [1.5, 5.0] Exercism, uncalibrated as published), and leads \ragrouter{}'s score-margin curve by +4.0 to +10.8 points under size-64 batches and +5.1 to +11.8 points under single-request inference (+3.7 to +7.6 calibrated single-request). When \ragrouter{}'s own rule picks from Platt-calibrated scores, \method{} at or below its cost gains +3.3 [2.3, 4.4], +0.2 [$-$1.0, 1.4], +0.3 [$-$0.5, 1.1], and +1.9 [0.3, 3.8] under single-request inference and +2.5 [1.5, 3.5], +0.7 [$-$0.5, 1.9], +0.6 [$-$0.3, 1.4], and +2.8 [1.1, 4.7] under size-64 batches, in the same order, so it beats this point on templates and Exercism and ties it on MedCalc-Bench and FinChain. Under our hybrid extension that applies Section~\ref{sec:settings}'s calibrated value rule to \ragrouter{}'s scores with loads on, \method{} leads it across these four settings by +5.3 [4.4, 6.1] (templates), +4.0 [2.9, 5.1] (MedCalc-Bench), +4.0 [3.2, 4.8] (FinChain), and +7.5 [5.8, 9.3] (Exercism) points under size-64 batches (+7.4 [6.4, 8.3], +2.7 [1.6, 3.9], +5.9 [5.0, 6.8], and +7.4 [5.6, 9.3] under single-request inference; uncalibrated size-64: +8.2 [7.2, 9.2], +3.9 [2.9, 5.0], +3.7 [2.9, 4.5], +9.1 [7.3, 10.8]; uncalibrated single-request: +3.9 to +8.8), while \method{}'s ablation \lfa{} leads this calibrated hybrid by +3.3 [2.6, 3.9], +2.5 [1.7, 3.4], $-$0.6 [$-$1.2, +0.0], and +2.9 [1.9, 4.0] (+6.2, +2.4, $-$0.9, and +4.5 uncalibrated). Our second hybrid extension also scores \ragrouter{}'s jointly trained query-only head $x_0 = \cos(q, K)$ in Eq.~\eqref{eq:value} (joint value). Calibrated at batch 64, \method{} leads it by +5.4 [4.7, 6.2] (templates), +2.4 [1.4, 3.3] (MedCalc-Bench), and +3.0 [1.6, 4.4] (Exercism) but loses on FinChain, $-$0.8 [$-$1.5, $-$0.0] on shared support (Holm $p = 0.078$ within its seven-setting family, so not significant) and $-$0.4 [$-$1.1, +0.2] across all nine budgets. At single-request inference, \method{} leads it strictly across these four benchmarks (+6.9 [6.0, 7.8], +4.5 [3.3, 5.7], +1.1 [0.3, 2.0], and +3.9 [2.6, 5.3]; +2.3 to +12.9 uncalibrated). For completeness across both batch sizes required by our protocol, allowing value-rule loading on \ragrouter{}'s uncalibrated scores helps FinChain (+4.5 batched / +3.2 single) and Exercism (+5.3 / +2.2) and changes MedCalc-Bench (+0.3 batched vs.\ $-$5.4 [$-$6.7, $-$4.0] single) and templates (+2.6 [1.8, 3.3] vs.\ $-$4.1 [$-$5.3, $-$2.9]) oppositely under single-request scale mismatch between $x_0$ and $x_1$, while under Platt calibration the differences are $-$0.1 [$-$0.7, +0.4] / +0.5 [$-$0.1, +1.0] (templates), +1.6 [0.9, 2.4] / $-$1.8 [$-$2.6, $-$0.8] (MedCalc-Bench), +4.8 [3.9, 5.6] / +4.8 [3.9, 5.7] (FinChain), and +4.6 [3.0, 6.1] / +3.5 [1.8, 5.1] (Exercism).

\paragraph{Coding skills, LegalBench and NovelAPIBench.}
The same procedure on the other three settings of Table~\ref{tab:headline} gives ties on coding skills and NovelAPIBench and a loss on LegalBench. We call a gap within one point a tie, and a larger gap whose 95\% interval excludes zero a win or a loss. At or below \ragrouter{}'s own cost, \method{} shows no reliable gap on coding skills ($-$0.9 [$-$3.0, 1.1] under size-64 batches, +1.0 [$-$1.1, 3.1] single-request) but trails on LegalBench ($-$7.9 [$-$9.7, $-$6.0]; $-$5.4 [$-$7.6, $-$3.3]) and NovelAPIBench ($-$2.8 [$-$4.3, $-$1.5]; $-$1.6 [$-$3.1, $-$0.2]). Against the size-64 calibrated value hybrid, the gaps are +0.9 [$-$0.1, 1.9] on coding skills, $-$5.1 [$-$6.8, $-$3.5] on LegalBench and $-$1.0 [$-$2.1, 0.2] on NovelAPIBench; against the joint-value hybrid, they are +2.2 [1.1, 3.2], $-$7.5 [$-$8.9, $-$6.0] and $-$1.1 [$-$2.3, $-$0.1], a win and two losses. On LegalBench, the loss lies in the estimate of each LLM's accuracy, not in the load decision. With the rule text always loaded, our ablation \lfa{} trails the value hybrid by 11.0 points ($-$11.0 [$-$12.7, $-$9.5]), whereas on \ragrouter{}'s own scores the joint rule still leads always loading by +2.3 [1.3, 3.5]. There, the best single LLM with the rule reaches 75\%, and \ragrouter{}'s own choice 86.7\% at its cost, so its trained request encoder separates the LLMs' strengths better than our estimator. We had predicted a win of at least 3 points on LegalBench, a win on coding skills and no loss on NovelAPIBench; only the last holds.

\subsection{HM-Router per document on a new catalog}\label{app:protocol}

This comparison evaluates the unified Section~3 \method{} estimator against \hmrouter{} across all three splits under matched 13-row rules. On a new catalog, \method{} and one score threshold reach the accept rate of always loading with no graded answers on new skills, while \hmrouter{} ranks the load decision less accurately than \method{}. Here, \method{} keeps Section~3's per-document term, which uses the graded answers of training documents and, for $n_s>0$, those of each held-out or new document. The new catalog is the banded library of coding skills, and the first one is the stars catalog. Table~\ref{tab:nolabel} compares them as we add $n_s$ requests with graded answers for each held-out or new document.

\paragraph{Comparison protocol.}
We run \hmrouter{}~\citep{hmrouter} with one harness per skill file, where a harness is the software and instructions around a model. For each request and model, its candidates are the retrieved skill file or no document, so \hmrouter{} learns each document from graded answers on it. Before the test of Table~\ref{tab:headline}, we fixed five folds grouped by skill, the cost budgets, and the rule that every threshold is tuned on the training folds.

\begin{table*}[tbp]\centering\small
{\footnotesize\setlength{\tabcolsep}{4pt}
\begin{tabular}{@{}lcrrrr@{}}
\toprule
Design & Graded answers per document & \multicolumn{2}{c}{Accept rate (\%)} & \multicolumn{2}{c}{Ranking score} \\
\cmidrule(lr){3-4}\cmidrule(l){5-6}
 & & $n_s=0$ & $n_s=3$ & $n_s=0$ & $n_s=3$ \\
\midrule
\multicolumn{6}{@{}l}{\emph{Held-out skills within the catalog (5 commercial models)}} \\
\emph{Always load} & -- & 38.8 & 38.8 & -- & -- \\
\emph{Oracle} & -- & 42.3 & 42.3 & -- & -- \\
\rowcolor{oursrow} \method{} & $n_s$ ($\kappa=10$) & \textbf{39.0} & 38.8 & \textbf{0.83} & \textbf{0.85} \\
One score threshold, tuned once & none & 38.8 & \textbf{38.9} & \textbf{0.83} & 0.83 \\
HM-Router, a term per document & $n_s$ & 34.6 & 36.5 & 0.62 & 0.67 \\
\midrule
\multicolumn{6}{@{}l}{\emph{New catalog, 229 skills never seen (3 commercial models)}} \\
\emph{Always load} & -- & 39.0 & 39.0 & -- & -- \\
\emph{Oracle} & -- & 42.1 & 42.1 & -- & -- \\
\rowcolor{oursrow} \method{} & $n_s$ ($\kappa=10$) & \textbf{39.1} & \textbf{39.2} & \textbf{0.92} & \textbf{0.90} \\
One score threshold, tuned once & none & \textbf{39.1} & 39.1 & 0.87 & 0.87 \\
HM-Router, a term per document & $n_s$ & 38.5 & 36.3 & 0.68 & 0.65 \\
\midrule
\multicolumn{6}{@{}l}{\emph{New catalog, 229 skills never seen (4 open models)}} \\
\emph{Always load} & -- & 12.9 & 12.9 & -- & -- \\
\emph{Oracle} & -- & 14.3 & 14.3 & -- & -- \\
\rowcolor{oursrow} \method{} & $n_s$ ($\kappa=10$) & 13.2 & 13.2 & \textbf{0.93} & \textbf{0.91} \\
One score threshold, tuned once & none & \textbf{13.4} & \textbf{13.3} & 0.90 & 0.90 \\
HM-Router, a term per document & $n_s$ & 9.3 & 10.3 & 0.62 & 0.69 \\
\bottomrule
\end{tabular}}

\caption{\textbf{On a new catalog, \method{} and one score threshold match always loading with no graded answers on new skills, while \method{} beats \hmrouter{} cleanly within-catalog and on open models.} $n_s$: each held-out or new skill's requests added to training with graded answers. Upper
block: half the stars skills held out (392--401 test requests per seed). Lower blocks: trained on stars and tested on the banded catalog (229 of 343 skills are new; 408 commercial / 695 open-4 test requests per seed). Left: accept rate (\%) of the load decision. Right: per-model AUROC of the load score. All \method{} entries use the unified Section~3 estimator with its per-document term ($\kappa=10$); means over five seeds. Bold: best per column.}\label{tab:nolabel}
\end{table*}

\paragraph{Results under the unified Section~3 estimator.}
In Table~\ref{tab:nolabel}, within the stars catalog at $n_s=0$, \method{} reaches 39.0\% (0.835 AUROC) against 34.6\% (0.624 AUROC) for \hmrouter{} ($k=0$), and at $n_s=3$ leads best-$k$ \hmrouter{} ($k=3$, 36.5\%) by $+$2.4 points [1.6, 3.2] ($p=1.3\times 10^{-9}$). On the unseen banded catalog at $n_s=0$, \method{} achieves 39.1\% (range 38.9--39.5\%, 0.916 AUROC) against 38.5\% (0.684 AUROC) for commercial \hmrouter{} ($k=0$, $+$0.7 [$-$0.0, 1.3], $p=0.056$), and 13.2\% (range 12.9--13.5\%, 0.933 AUROC) against 9.3\% for open-4 \hmrouter{} ($k=0$, $+$3.9 [3.0, 4.9], $p<10^{-15}$; $+$2.9 [2.0, 4.0], $p=4.3\times 10^{-9}$ against best-$k=3$ \hmrouter{} at 10.3\%).

\section{The main comparison in detail (RQ2a--RQ2b)}\label{app:budgets}\label{app:numbers}

This appendix gives the comparisons behind Table~\ref{tab:headline} and RQ2a--RQ2b. They support the main-text finding that
no design reliably leads the joint decision outside two cells (\lfm{} on Exercism and our joint-value hybrid of \ragrouter{} on FinChain, each by 0.8 points), while each two-step design falls behind in some setting. First, we give the
gains with their intervals. Next, we give the gains at the top budget. Then, we ask how much
the joint step can add over each two-step order. Finally, we read the cost at a matched accept rate and at the accept rate of the largest model.

\subsection{Gains and their intervals}

\begin{figure*}[tbp]\centering
\includegraphics[width=\textwidth]{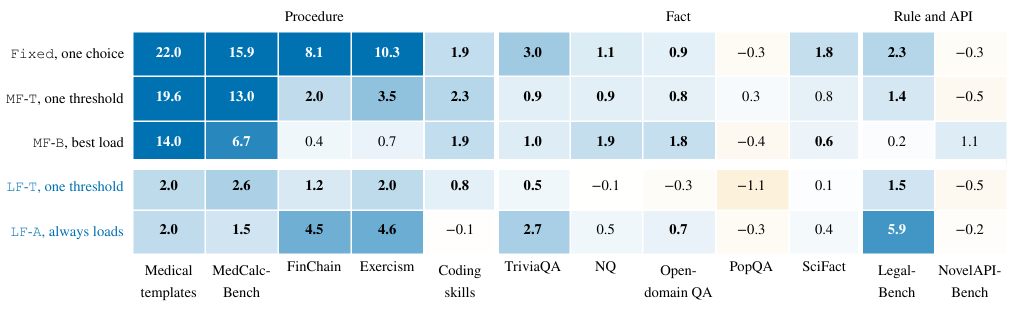}
\caption{\textbf{Model first loses most on the medical settings. Our ablation \lft{} (blue labels) loses at most 2.6 points, and \lfa{} loses 4.5 to 5.9 points on FinChain, Exercism and LegalBench.} Gain of ours
over each design in accept points, the mean over the setting's cost window (the numbers of Tables~\ref{tab:headline} and~\ref{tab:headline_facts}).
Bold: the 95\% paired interval lies above zero (Appendix~\ref{app:numbers}).}\label{fig:design_gaps}
\end{figure*}

No design is reliably ahead of the joint decision in the fact settings, as their small predicted shortfall says. Table~\ref{tab:headline_facts} is Table~\ref{tab:headline}
for the five settings where the document is a passage or a paper abstract. The training folds predict a shortfall of at
most 3.4 points there, and the joint decision ties our ablation \lft{} (58.2\% against 58.4\%).
Figure~\ref{fig:design_gaps} maps the gains over \fixed{} and the four two-step designs in the twelve settings.

\begin{table*}[tbp]\centering
\resizebox{\textwidth}{!}{{\footnotesize\setlength{\tabcolsep}{3.6pt}
\begin{tabular}{@{}lrrrrrrrrrr}
\toprule
 & &  & \multicolumn{3}{c}{\itshape Model first (baselines)} & \multicolumn{4}{c}{\itshape KnowCap ablations (our estimator)} &  \\
\cmidrule(lr){4-6}\cmidrule(lr){7-10}
Setting & \multicolumn{1}{c}{\scriptsize\color{darkgray}Oracle} & \multicolumn{1}{c}{\begin{tabular}[b]{@{}c@{}}\fixed{}\\{\scriptsize one choice}\end{tabular}} & \multicolumn{1}{c}{\begin{tabular}[b]{@{}c@{}}\mfn{}\\{\scriptsize never loads}\end{tabular}} & \multicolumn{1}{c}{\begin{tabular}[b]{@{}c@{}}\mft{}\\{\scriptsize one threshold}\end{tabular}} & \multicolumn{1}{c}{\begin{tabular}[b]{@{}c@{}}\mfb{}\\{\scriptsize best load}\end{tabular}} & \multicolumn{1}{c}{\begin{tabular}[b]{@{}c@{}}\mfm{}\\{\scriptsize mean over loads}\end{tabular}} & \multicolumn{1}{c}{\begin{tabular}[b]{@{}c@{}}\lfm{}\\{\scriptsize mean over models}\end{tabular}} & \multicolumn{1}{c}{\begin{tabular}[b]{@{}c@{}}\lft{}\\{\scriptsize one threshold}\end{tabular}} & \multicolumn{1}{c}{\begin{tabular}[b]{@{}c@{}}\lfa{}\\{\scriptsize always loads}\end{tabular}} & \multicolumn{1}{c}{\begin{tabular}[b]{@{}c@{}}\method{}\\{\scriptsize \phantom{x}}\end{tabular}} \\
\midrule
\multicolumn{11}{@{}l}{\scriptsize\itshape Fact tasks} \\
\quad TriviaQA & {\color{darkgray}\emph{82.6}} & 67.6{\scriptsize$\pm$2.5} & 69.4{\scriptsize$\pm$2.8} & 69.7{\scriptsize$\pm$2.8} & 69.5{\scriptsize$\pm$3.1} & \cellcolor{oursabl}70.4{\scriptsize$\pm$2.4} & \cellcolor{oursabl}69.7{\scriptsize$\pm$3.1} & \cellcolor{oursabl}70.1{\scriptsize$\pm$2.7} & \cellcolor{oursabl}67.8{\scriptsize$\pm$2.9} & \cellcolor{oursrow}\textbf{70.6}{\scriptsize$\pm$2.6} \\
\quad NQ & {\color{darkgray}\emph{63.8}} & 44.4{\scriptsize$\pm$2.8} & 34.2{\scriptsize$\pm$1.2} & 44.5{\scriptsize$\pm$2.9} & 43.6{\scriptsize$\pm$2.8} & \cellcolor{oursabl}44.4{\scriptsize$\pm$2.3} & \cellcolor{oursabl}45.1{\scriptsize$\pm$2.6} & \cellcolor{oursabl}\textbf{45.5}{\scriptsize$\pm$2.9} & \cellcolor{oursabl}45.0{\scriptsize$\pm$2.9} & \cellcolor{oursrow}\textbf{45.5}{\scriptsize$\pm$2.8} \\
\quad Open-domain QA & {\color{darkgray}\emph{68.2}} & 50.7{\scriptsize$\pm$2.0} & 45.0{\scriptsize$\pm$1.0} & 50.8{\scriptsize$\pm$1.9} & 49.8{\scriptsize$\pm$1.6} & \cellcolor{oursabl}51.1{\scriptsize$\pm$1.9} & \cellcolor{oursabl}51.4{\scriptsize$\pm$2.0} & \cellcolor{oursabl}\textbf{51.8}{\scriptsize$\pm$1.8} & \cellcolor{oursabl}50.8{\scriptsize$\pm$2.1} & \cellcolor{oursrow}51.5{\scriptsize$\pm$1.8} \\
\quad PopQA (pilot) & {\color{darkgray}\emph{61.0}} & 48.9{\scriptsize$\pm$4.5} & 32.7{\scriptsize$\pm$2.6} & 48.3{\scriptsize$\pm$5.0} & 49.0{\scriptsize$\pm$4.9} & \cellcolor{oursabl}48.0{\scriptsize$\pm$4.7} & \cellcolor{oursabl}49.2{\scriptsize$\pm$3.8} & \cellcolor{oursabl}\textbf{49.7}{\scriptsize$\pm$5.2} & \cellcolor{oursabl}48.9{\scriptsize$\pm$4.5} & \cellcolor{oursrow}48.6{\scriptsize$\pm$5.1} \\
\quad SciFact & {\color{darkgray}\emph{97.4}} & 73.1{\scriptsize$\pm$2.0} & 47.9{\scriptsize$\pm$4.7} & 74.1{\scriptsize$\pm$2.6} & 74.3{\scriptsize$\pm$2.1} & \cellcolor{oursabl}74.2{\scriptsize$\pm$2.1} & \cellcolor{oursabl}74.6{\scriptsize$\pm$1.8} & \cellcolor{oursabl}74.8{\scriptsize$\pm$1.4} & \cellcolor{oursabl}74.6{\scriptsize$\pm$1.5} & \cellcolor{oursrow}\textbf{74.9}{\scriptsize$\pm$1.6} \\
\midrule
Mean & {\color{darkgray}\emph{74.6}} & 56.9 & 45.8 & 57.5 & 57.2 & \cellcolor{oursabl}57.6 & \cellcolor{oursabl}58.0 & \cellcolor{oursabl}\textbf{58.4} & \cellcolor{oursabl}57.4 & \cellcolor{oursrow}58.2 \\
\bottomrule
\end{tabular}}
}
\caption{\textbf{Where the document carries a fact, no design is reliably ahead of the joint decision, as the small predicted shortfall says.} The five
fact settings, as Table~\ref{tab:headline}, with \method{}'s ablations beside the full decision. Here
our ablation \lft{} has the best mean, a tie. Mean accept rate (\%) over each setting's cost window, with its standard
deviation over the five test folds. Shading as in Table~\ref{tab:headline}. Bold: best. The oracle, in grey, is an upper bound.}\label{tab:headline_facts}
\end{table*}

In the main comparison across all 111 intervals in Tables~\ref{tab:headline_gains} and~\ref{tab:ties_gains}, only two unadjusted intervals lie below zero: our ablation \lfm{} on Exercism and our calibrated joint-value hybrid of \ragrouter{} with size-64 test batches on FinChain, the latter Holm-significant within its family (under deployable single-request inference, \method{} leads \ragrouter{} and every hybrid under all calibrated and uncalibrated rules).
Each gain is the mean over the cost window of ours minus the design, with its 95\% paired bootstrap interval.
The fixed mixture uses the randomised reading, which mixes the two operating points around each budget.
Table~\ref{tab:headline_gains} gives their gains in the seven procedure and API settings behind Table~\ref{tab:headline} and Figure~\ref{fig:shortfall}.

\begin{table*}[tbp]\centering
{\footnotesize\setlength{\tabcolsep}{1.3pt}
\resizebox{\textwidth}{!}{%
\begin{tabular}{@{}>{\raggedright\arraybackslash}p{0.88in}rrrrrrr@{}}
\toprule
Gain of \method{} over & \multicolumn{1}{c}{Medical templates} & \multicolumn{1}{c}{MedCalc-Bench} & \multicolumn{1}{c}{FinChain} & \multicolumn{1}{c}{Exercism} & \multicolumn{1}{c}{Coding skills} & \multicolumn{1}{c}{LegalBench} & \multicolumn{1}{c}{NovelAPIBench} \\
\midrule
\fixed{}, one pair & +22.0$^\ddagger$\,{\scriptsize[+20.7, +23.4]} & +15.9$^\ddagger$\,{\scriptsize[+14.6, +17.3]} & +8.1$^\ddagger$\,{\scriptsize[+7.0, +9.2]} & +10.3$^\ddagger$\,{\scriptsize[+8.9, +11.9]} & +1.9$^\ddagger$\,{\scriptsize[+1.0, +2.8]} & +2.3\,{\scriptsize[+0.7, +3.9]} & $-$0.3\,{\scriptsize[$-$1.6, +1.1]} \\
\fixed{}, mixture & \multicolumn{1}{c}{--} & \multicolumn{1}{c}{--} & +7.0$^\ddagger$\,{\scriptsize[+6.0, +8.0]} & +9.1$^\ddagger$\,{\scriptsize[+7.7, +10.8]} & \multicolumn{1}{c}{--} & +2.5\,{\scriptsize[+0.8, +4.1]} & $-$0.9\,{\scriptsize[$-$2.0, +0.2]} \\
\mft{} & +19.6$^\ddagger$\,{\scriptsize[+18.4, +20.8]} & +13.0$^\ddagger$\,{\scriptsize[+11.6, +14.4]} & +2.0$^\ddagger$\,{\scriptsize[+1.3, +2.8]} & +3.5$^\ddagger$\,{\scriptsize[+2.4, +4.6]} & +2.3$^\ddagger$\,{\scriptsize[+1.2, +3.4]} & +1.4\,{\scriptsize[+0.2, +2.4]} & $-$0.5\,{\scriptsize[$-$1.8, +0.9]} \\
\mfb{} & +14.0$^\ddagger$\,{\scriptsize[+12.8, +15.1]} & +6.7$^\ddagger$\,{\scriptsize[+5.5, +7.8]} & +0.4\,{\scriptsize[$-$0.1, +1.0]} & +0.7\,{\scriptsize[$-$0.1, +1.5]} & +1.9$^\ddagger$\,{\scriptsize[+0.8, +3.0]} & +0.2\,{\scriptsize[$-$0.7, +0.9]} & +1.1\,{\scriptsize[$-$0.5, +2.4]} \\
Hybrid, cal.\ value & +5.3$^\ddagger$\,{\scriptsize[+4.4, +6.1]} & +4.0$^\ddagger$\,{\scriptsize[+2.9, +5.1]} & +4.0$^\ddagger$\,{\scriptsize[+3.2, +4.8]} & +7.5$^\ddagger$\,{\scriptsize[+5.8, +9.3]} & +0.9\,{\scriptsize[$-$0.1, +1.9]} & $-$5.1$^\ddagger$\,{\scriptsize[$-$6.8, $-$3.5]} & $-$1.0\,{\scriptsize[$-$2.1, +0.2]} \\
Hybrid, raw value & +8.2$^\ddagger$\,{\scriptsize[+7.2, +9.2]} & +3.9$^\ddagger$\,{\scriptsize[+2.9, +5.0]} & +3.7$^\ddagger$\,{\scriptsize[+2.9, +4.5]} & +9.1$^\ddagger$\,{\scriptsize[+7.3, +10.8]} & +1.1$^\ddagger$\,{\scriptsize[+0.1, +2.2]} & $-$5.0$^\ddagger$\,{\scriptsize[$-$6.7, $-$3.4]} & $-$1.3$^\ddagger$\,{\scriptsize[$-$2.4, $-$0.3]} \\
\ragrouter{}, margin & +10.8$^\ddagger$\,{\scriptsize[+9.7, +11.9]} & +4.7$^\ddagger$\,{\scriptsize[+3.5, +5.9]} & +4.0$^\ddagger$\,{\scriptsize[+3.2, +4.8]} & +5.0$^\ddagger$\,{\scriptsize[+3.1, +6.8]} & $-$0.2\,{\scriptsize[$-$1.2, +0.9]} & $-$4.7$^\ddagger$\,{\scriptsize[$-$6.4, $-$3.0]} & $-$1.3$^\ddagger$\,{\scriptsize[$-$2.5, $-$0.2]} \\
Hybrid, cal.\ joint & +5.4$^\ddagger$\,{\scriptsize[+4.7, +6.2]} & +2.4$^\ddagger$\,{\scriptsize[+1.4, +3.3]} & $-$0.8\,{\scriptsize[$-$1.5, $-$0.0]} & +3.0$^\ddagger$\,{\scriptsize[+1.6, +4.4]} & +2.2$^\ddagger$\,{\scriptsize[+1.1, +3.2]} & $-$7.5$^\ddagger$\,{\scriptsize[$-$8.9, $-$6.0]} & $-$1.1\,{\scriptsize[$-$2.3, $-$0.1]} \\
\mname{Per-Doc} table & +1.5$^\ddagger$\,{\scriptsize[+0.9, +2.1]} & $-$0.3\,{\scriptsize[$-$1.0, +0.3]} & +0.2\,{\scriptsize[$-$0.3, +0.7]} & +0.2\,{\scriptsize[$-$0.7, +1.0]} & +1.1$^\ddagger$\,{\scriptsize[+0.3, +1.8]} & +0.0\,{\scriptsize[$-$1.2, +1.2]} & $-$0.6\,{\scriptsize[$-$1.8, +0.6]} \\
\midrule
\multicolumn{8}{@{}l}{\scriptsize\itshape Our ablations} \\
\lft{} & +2.0$^\ddagger$\,{\scriptsize[+1.4, +2.7]} & +2.6$^\ddagger$\,{\scriptsize[+1.8, +3.4]} & +1.2$^\ddagger$\,{\scriptsize[+0.7, +1.8]} & +2.0$^\ddagger$\,{\scriptsize[+1.1, +2.9]} & +0.8$^\ddagger$\,{\scriptsize[+0.4, +1.3]} & +1.5\,{\scriptsize[+0.3, +2.5]} & $-$0.5\,{\scriptsize[$-$1.2, +0.2]} \\
\lfa{} & +2.0$^\ddagger$\,{\scriptsize[+1.3, +2.6]} & +1.5$^\ddagger$\,{\scriptsize[+0.8, +2.1]} & +4.5$^\ddagger$\,{\scriptsize[+3.7, +5.3]} & +4.6$^\ddagger$\,{\scriptsize[+3.1, +6.2]} & $-$0.1\,{\scriptsize[$-$0.8, +0.5]} & +5.9$^\ddagger$\,{\scriptsize[+4.4, +7.5]} & $-$0.2\,{\scriptsize[$-$0.9, +0.6]} \\
\mfm{} & +2.3$^\ddagger$\,{\scriptsize[+1.8, +2.8]} & +2.4$^\ddagger$\,{\scriptsize[+1.7, +3.0]} & +0.4\,{\scriptsize[+0.0, +0.8]} & +1.1$^\ddagger$\,{\scriptsize[+0.5, +1.7]} & +1.1\,{\scriptsize[+0.2, +1.9]} & +0.6\,{\scriptsize[$-$0.2, +1.3]} & +0.1\,{\scriptsize[$-$0.5, +0.8]} \\
\lfm{} & +2.5$^\ddagger$\,{\scriptsize[+2.0, +3.0]} & +0.9$^\ddagger$\,{\scriptsize[+0.4, +1.3]} & +0.7\,{\scriptsize[+0.2, +1.2]} & $-$0.8\,{\scriptsize[$-$1.4, $-$0.2]} & +0.3\,{\scriptsize[$-$0.1, +0.7]} & +0.6\,{\scriptsize[$-$0.2, +1.3]} & $-$0.2\,{\scriptsize[$-$0.5, +0.2]} \\
\bottomrule
\end{tabular}}
}

\caption{\textbf{\method{} leads each \ragrouter{} rule on at least four of five procedure settings and ties or beats \mname{Per-Doc}, but trails \ragrouter{}'s rules on LegalBench and three of them, by about one point, on NovelAPIBench.}
Ours minus each design (accept points over the cost window, Section~\ref{sec:setup}), with 95\% paired bootstrap intervals.
$^\ddagger$: Holm-significant ($p\le 0.05$) within its family (64 base, 24 mean-ablation, four 7-setting \ragrouter{} and hybrid families, or 7 \mname{Per-Doc} rows), a loss when below zero. Hybrid: our extension that applies our value rule to \ragrouter{}'s trained scores, with loading on (value) or also scoring its query head for the no-load option (joint), Platt-calibrated (cal.) or not (raw).
Last four rows: \method{} ablations.}\label{tab:headline_gains}
\end{table*}

The five fact settings also have no interval below zero.
Table~\ref{tab:ties_gains} completes the gains in the same order.

\begin{table*}[tbp]\centering
{\footnotesize\setlength{\tabcolsep}{3pt}
\begin{tabular}{@{}>{\raggedright\arraybackslash}p{1.25in}rrrrr@{}}
\toprule
Gain of \method{} over & \multicolumn{1}{c}{TriviaQA} & \multicolumn{1}{c}{NQ} & \multicolumn{1}{c}{Open-domain QA} & \multicolumn{1}{c}{PopQA (pilot)} & \multicolumn{1}{c}{SciFact} \\
\midrule
\fixed{}, one pair & +3.0$^\ddagger$\,{\scriptsize[+2.3, +3.7]} & +1.1\,{\scriptsize[+0.3, +1.9]} & +0.9\,{\scriptsize[+0.2, +1.7]} & $-$0.3\,{\scriptsize[$-$1.8, +1.0]} & +1.8\,{\scriptsize[+0.3, +3.5]} \\
\fixed{}, mixture & -- & -- & -- & -- & -- \\
\mft{} & +0.9$^\ddagger$\,{\scriptsize[+0.4, +1.5]} & +0.9\,{\scriptsize[+0.1, +1.7]} & +0.8\,{\scriptsize[+0.1, +1.5]} & +0.3\,{\scriptsize[$-$1.0, +1.5]} & +0.8\,{\scriptsize[$-$0.1, +1.7]} \\
\mfb{} & +1.0$^\ddagger$\,{\scriptsize[+0.7, +1.4]} & +1.9$^\ddagger$\,{\scriptsize[+1.0, +2.8]} & +1.8$^\ddagger$\,{\scriptsize[+1.2, +2.4]} & $-$0.4\,{\scriptsize[$-$1.9, +0.8]} & +0.6\,{\scriptsize[+0.1, +1.1]} \\
\midrule
\multicolumn{6}{@{}l}{\scriptsize\itshape Our ablations} \\
\lft{} & +0.5\,{\scriptsize[+0.1, +0.8]} & $-$0.1\,{\scriptsize[$-$0.7, +0.6]} & $-$0.3\,{\scriptsize[$-$0.7, +0.1]} & $-$1.1\,{\scriptsize[$-$2.7, +0.3]} & +0.1\,{\scriptsize[$-$0.8, +1.0]} \\
\lfa{} & +2.7$^\ddagger$\,{\scriptsize[+1.8, +3.7]} & +0.5\,{\scriptsize[$-$0.3, +1.2]} & +0.7\,{\scriptsize[+0.1, +1.3]} & $-$0.3\,{\scriptsize[$-$1.8, +1.1]} & +0.4\,{\scriptsize[$-$0.8, +1.5]} \\
\mfm{} & +0.2\,{\scriptsize[$-$0.1, +0.5]} & +1.0\,{\scriptsize[+0.3, +1.7]} & +0.5\,{\scriptsize[$-$0.1, +1.1]} & +0.6\,{\scriptsize[$-$0.1, +1.3]} & +0.7\,{\scriptsize[+0.2, +1.2]} \\
\lfm{} & +0.8\,{\scriptsize[+0.2, +1.4]} & +0.4\,{\scriptsize[$-$0.1, +0.9]} & +0.1\,{\scriptsize[$-$0.4, +0.6]} & $-$0.6\,{\scriptsize[$-$2.3, +0.9]} & +0.3\,{\scriptsize[$-$0.3, +1.0]} \\
\bottomrule
\end{tabular}}

\caption{\textbf{No interval lies below zero in the five fact settings.}
As Table~\ref{tab:headline_gains}.}\label{tab:ties_gains}
\end{table*}

\paragraph{Selection depends on retrieval across settings.}\label{app:selection_depends}
Table~\ref{tab:selection_depends} reports the fixed-pair S1 decomposition (budgets where loading shifts the cost-optimal LLM across $\ge 4$ of 5 folds, and the paired gain of joint fixed pair over selecting the model then choosing its load) beside the S3a switch rate vs.\ \mft{} and switched-request gain share across all twelve base settings. Because S1 captures any fixed-pair budget shift including cost compression without capability reversal, S1 is large in Open-domain QA (100\%) and NovelAPIBench (83.3\%) where routed gains over \mft{} are small or null, whereas on FinChain and Exercism, with no fixed-pair shift, switched requests carry only +0.3 of +2.0 and +1.6 of +3.5 points, and the rest comes from requests that keep \mft{}'s LLM.
\begin{table}[tbp]\centering
{\scriptsize\setlength{\tabcolsep}{3pt}\resizebox{\columnwidth}{!}{%
\begin{tabular}{@{}lrrrr@{}}
\toprule
Setting & S1 chg.\ (\%) & S1 gain [95\% CI] & S3a sw.\ (\%) & Sw.\ / Total \\
\midrule
Medical templates & 50.0 (4/8) & +4.7 [3.5, 5.8] & 49.5 & +17.3 / +19.6 \\
MedCalc-Bench & 50.0 (4/8) & +3.9 [2.8, 5.0] & 49.1 & +9.3 / +13.0 \\
FinChain & 0.0 (0/6) & 0.0 [0.0, 0.0] & 30.7 & +0.3 / +2.0 \\
Exercism & 0.0 (0/6) & 0.0 [0.0, 0.0] & 26.1 & +1.6 / +3.5 \\
Coding skills & 25.0 (2/8) & +3.8 [3.1, 4.6] & 46.1 & +1.9 / +2.3 \\
LegalBench & 0.0 (0/6) & 0.0 [0.0, 0.0] & 22.7 & +0.4 / +1.4 \\
NovelAPIBench & 83.3 (5/6) & +18.3 [16.3, 20.1] & 56.4 & $-$0.1 / $-$0.5 \\
TriviaQA & 0.0 (0/6) & 0.0 [0.0, 0.0] & 37.1 & +0.7 / +0.9 \\
NQ & 66.7 (4/6) & +8.3 [6.1, 10.7] & 29.5 & +0.3 / +0.9 \\
Open-domain QA & 100.0 (6/6) & +6.6 [5.3, 8.0] & 44.5 & +0.8 / +0.8 \\
PopQA & 33.3 (2/6) & +3.3 [0.9, 5.7] & 19.8 & +0.4 / +0.3 \\
SciFact & 66.7 (4/6) & +14.6 [12.4, 17.0] & 8.4 & +0.7 / +0.8 \\
\bottomrule
\end{tabular}}}
\caption{\textbf{Fixed-pair S1 selection shifts capture cost compression in fact QA and NovelAPIBench, whereas LLM switches carry most of the gain on the medical settings and coding skills.} S1 budget shift fraction, fixed-pair gain over choosing model then load, S3a LLM switch rate vs.\ \mft{}, and switched vs.\ total window gain across all 12 base settings.}\label{tab:selection_depends}
\end{table}

\paragraph{Where each design falls behind.}
Across the settings, the two-step designs fall behind on different tasks.
On the templates, \mfb{} accounts for 14.0 of the 19.6 points. Splitting the templates into QTc calculators (1,000 notes) vs.\ non-QTc calculators (1,200 notes), \method{} gains $+$22.3 vs.\ \mft{} on QTc and $+$8.6 [7.0, 10.4] vs.\ \mft{}, $+$7.0 [5.6, 8.5] vs.\ \mfb{}, and $+$2.7 [1.6, 3.9] vs.\ \mname{Per-Doc} on non-QTc notes. On \mname{Per-Doc} across Table~\ref{tab:headline_gains}, \method{} gains $+$1.5 [0.9, 2.1] on templates and $+$1.1 [0.3, 1.8] in coding skills while matching warm pools on MedCalc-Bench ($-$0.3 [$-$1.0, 0.3]), FinChain ($+$0.2), Exercism ($+$0.2), LegalBench ($+$0.0), and NovelAPIBench ($-$0.6). Over the 12 base settings (reproducing Table~\ref{tab:headline} to 0.0 points), \method{} switches LLMs relative to \mft{} on 49.5\% of template requests, 49.1\% on MedCalc-Bench, 46.1\% in coding skills, 30.7\% on FinChain, 26.1\% on Exercism, 22.7\% on LegalBench, 56.4\% on NovelAPIBench, and 8.4\%--44.5\% in fact QA.
The full gain compares the joint decision with \mft{}.
Of the two medical settings, the templates use notes that we generated for eleven calculators.
MedCalc-Bench is exploratory because we amended its grader after the run.
In both medical settings, most of the gain comes from a few formulas whose document helps one model and harms another.
Our ablation \lfa{} loses 2.7 points on TriviaQA, 0.7 on open-domain QA, 1.5 to 2.0 in the medical settings, 4.5 on FinChain, 4.6 on Exercism and 5.9 on LegalBench.
Of the two ablations with a fixed load, \lft{} comes closest on average, since it already picks the model by our estimate of its chance with the document.
Among the four designs of Section~\ref{sec:restricted}, the closest per setting is \lfa{} on the templates (we lead it by 2.0 points, as close as \lft{}) and on MedCalc-Bench (1.5), and \mfb{} on FinChain (0.4), Exercism (0.7) and LegalBench (0.2). In coding skills, \lfa{} is 0.1 points ahead on the mean, within its interval. On NovelAPIBench, \lft{} and \mft{} are each 0.5 points ahead on the mean, within their intervals (Table~\ref{tab:headline_gains}).
\lft{} falls behind in seven settings: on the templates by 2.0 [1.4, 2.7] points, on MedCalc-Bench by 2.6 [1.8, 3.4], on FinChain by 1.2 [0.7, 1.8], on Exercism by 2.0 [1.1, 2.9], on LegalBench by 1.5 [0.3, 2.5], in coding skills by 0.8 [0.4, 1.3] and on TriviaQA by 0.5 [0.1, 0.8].
In the first three, the formula helps some models and harms others. On FinChain, for example, the formula sheet lowers Qwen2.5-7B from 80.5\% to 68.9\% and raises Llama-3.1-70B from 80.9\% to 84.3\%.
On Exercism, the description helps Llama-3.1-70B by 14 points and the other models by 1.5 to 4.2 points.
Of our two ablations that take a mean over the other choice, \mfm{} falls behind by 2.3 points on the templates, 2.4 on MedCalc-Bench, 1.1 on Exercism and in coding skills, 1.0 on NQ, 0.7 on SciFact and 0.4 on FinChain.
\lfm{} falls behind by 2.5 points on the templates, 0.9 on MedCalc-Bench, 0.8 on TriviaQA and 0.7 on FinChain.
On Exercism, \lfm{} is ahead by 0.8 [0.2, 1.4] points; in Tables~\ref{tab:headline_gains} and~\ref{tab:ties_gains}, only \lfm{} on Exercism and the batched cal.\ joint hybrid of \ragrouter{} on FinChain ($-$0.8 [$-$1.5, $-$0.0], Holm-significant within its family) lie below zero (while under single-request inference \method{} leads \ragrouter{} and its hybrids under all calibrated and raw rules by +1.1 to +12.9 points).
\fixed{} loses in ten settings, by 0.9 to 22.0 points.
The fixed mixture, read in four settings, loses on FinChain (7.0), Exercism (9.1) and LegalBench (2.5).
Figure~\ref{fig:design_gaps} shows these gains from Table~\ref{tab:headline} by design.

\paragraph{Multiple comparisons.}
Across all 123 intervals in Tables~\ref{tab:headline_gains} and~\ref{tab:ties_gains}, 73 intervals lie above zero, 9 unadjusted intervals lie below zero, and 61 survive family-wise Holm correction at $\alpha = 0.05$ (55 gains and 6 losses). Within the 64 base two-step and fixed-baseline intervals (where 1.6 on each side would arise by chance under global null), 43 intervals lie above zero, 0 below zero, and 31 survive 64-way Holm correction (including gains over \mft{} on medical templates, MedCalc-Bench, FinChain, Exercism, coding skills, and TriviaQA). Within the 24 mean-ablation intervals (\mfm{} and \lfm{}), 11 lie above zero, 1 lies below (\lfm{} on Exercism), and 5 survive 24-way Holm correction (all positive). Within the four 7-setting families of \ragrouter{}'s margin and our three hybrids (28 intervals), 17 lie above zero and 8 below (LegalBench in all four families, NovelAPIBench in three, and the size-64 calibrated joint-value hybrid on FinChain, $-$0.8 [$-$1.5, $-$0.0]). Of these, 23 survive their 7-way Holm correction, 17 gains and 6 losses (LegalBench in all four families, NovelAPIBench under the margin and the raw value); the FinChain loss does not (adjusted $p = 0.078$). Under single-request inference, a \ragrouter{} rule or hybrid beats \method{} only on LegalBench and NovelAPIBench. Finally, across the 7 \mname{Per-Doc} intervals in Table~\ref{tab:headline_gains}, 2 lie above zero (templates and coding skills, both surviving 7-way Holm correction) and 0 below. Each $p$-value uses the normal approximation to the paired bootstrap interval.

\paragraph{Budgets on the test folds.}
The nested reading at the batch price keeps every design within its budget on the test folds. In any of the twelve
settings and at any budget, no design spends more than its budget.

\subsection{Top-budget comparison}\label{app:top_budget}

In coding skills, the gain over \mft{} is larger at the top budget than over the cost window, because the strong models fit only the upper budgets.
In the medical settings, the gain is similar to the window mean; in the other settings, it stays within two points of zero except on FinChain (+2.2), Exercism (+4.7), LegalBench (+2.6) and NovelAPIBench (+2.1).
As the top budget, we use the most expensive budget of each window, where every design can buy the strongest model with the document.
Tables~\ref{tab:top_budget} and~\ref{tab:top_budget_b} give these gains under the Section~3 estimator.

\begin{table*}[tbp]\centering
\resizebox{\textwidth}{!}{{\footnotesize\setlength{\tabcolsep}{1.6pt}
\begin{tabular}{@{}>{\raggedright\arraybackslash}p{0.86in}rrrrrrr@{}}
\toprule
Gain of \method{} over & \multicolumn{1}{c}{Medical templates} & \multicolumn{1}{c}{MedCalc-Bench} & \multicolumn{1}{c}{FinChain} & \multicolumn{1}{c}{Exercism} & \multicolumn{1}{c}{Coding skills} & \multicolumn{1}{c}{LegalBench} & \multicolumn{1}{c}{NovelAPIBench} \\
\midrule
\fixed{}, one pair & +15.5\,{\scriptsize[+13.9, +17.1]} & +13.2\,{\scriptsize[+11.2, +15.0]} & +6.9\,{\scriptsize[+5.7, +8.1]} & +4.3\,{\scriptsize[+2.5, +6.3]} & +2.3\,{\scriptsize[+0.7, +4.2]} & +3.8\,{\scriptsize[+1.8, +5.8]} & $-$1.0\,{\scriptsize[$-$2.7, +0.7]} \\
\fixed{}, mixture & -- & -- & -- & -- & -- & -- & -- \\
\mft{} & +16.3\,{\scriptsize[+14.5, +18.0]} & +12.3\,{\scriptsize[+10.4, +14.0]} & +2.2\,{\scriptsize[+1.3, +3.1]} & +4.7\,{\scriptsize[+2.9, +6.6]} & +7.7\,{\scriptsize[+5.7, +9.8]} & +2.6\,{\scriptsize[+0.9, +4.1]} & +2.1\,{\scriptsize[+0.0, +4.2]} \\
\mfb{} & +6.0\,{\scriptsize[+5.0, +7.1]} & +5.6\,{\scriptsize[+4.2, +6.9]} & +0.5\,{\scriptsize[$-$0.2, +1.2]} & +1.7\,{\scriptsize[+0.4, +3.0]} & +7.8\,{\scriptsize[+5.9, +9.8]} & +0.6\,{\scriptsize[$-$0.6, +1.8]} & +2.3\,{\scriptsize[+0.6, +4.1]} \\
\midrule
\multicolumn{8}{@{}l}{\scriptsize\itshape Our ablations} \\
\lft{} & +2.3\,{\scriptsize[+1.3, +3.4]} & +2.5\,{\scriptsize[+1.4, +3.7]} & +0.2\,{\scriptsize[$-$0.6, +0.9]} & +1.0\,{\scriptsize[$-$0.5, +2.5]} & +0.5\,{\scriptsize[$-$0.1, +1.0]} & +3.0\,{\scriptsize[+1.4, +4.8]} & $-$0.4\,{\scriptsize[$-$0.7, $-$0.1]} \\
\lfa{} & +1.9\,{\scriptsize[+1.0, +2.9]} & +0.8\,{\scriptsize[$-$0.1, +1.7]} & +0.5\,{\scriptsize[$-$0.3, +1.3]} & +1.0\,{\scriptsize[$-$0.5, +2.5]} & +0.2\,{\scriptsize[$-$0.7, +1.1]} & +2.9\,{\scriptsize[+1.3, +4.5]} & +0.6\,{\scriptsize[$-$0.3, +1.6]} \\
\mfm{} & +0.7\,{\scriptsize[+0.2, +1.2]} & +1.1\,{\scriptsize[+0.4, +1.9]} & +0.3\,{\scriptsize[$-$0.3, +0.8]} & +0.4\,{\scriptsize[$-$0.3, +1.2]} & +1.0\,{\scriptsize[+0.2, +1.8]} & +0.9\,{\scriptsize[$-$0.2, +2.0]} & $-$0.4\,{\scriptsize[$-$1.3, +0.5]} \\
\lfm{} & +2.1\,{\scriptsize[+1.4, +3.0]} & +0.2\,{\scriptsize[$-$0.6, +0.9]} & +0.5\,{\scriptsize[$-$0.1, +1.2]} & +0.5\,{\scriptsize[$-$0.4, +1.6]} & $-$0.1\,{\scriptsize[$-$0.5, +0.3]} & +0.6\,{\scriptsize[$-$0.4, +1.7]} & $-$0.3\,{\scriptsize[$-$0.6, +0.0]} \\
\bottomrule
\end{tabular}}
}
\caption{\textbf{At the top budget, the gain over model first is larger than the window mean in coding skills.}
As Table~\ref{tab:headline_gains}, at the most expensive budget of each window instead of the window mean.
This budget is the cost of the strongest model with the document.
The fixed mixture has no reading at one budget. On NovelAPIBench, our ablation \lft{} is reliably
ahead at this budget, by 0.4 points.}\label{tab:top_budget}
\end{table*}

\begin{table*}[tbp]\centering
\resizebox{\textwidth}{!}{{\footnotesize\setlength{\tabcolsep}{3pt}
\begin{tabular}{@{}>{\raggedright\arraybackslash}p{1.25in}rrrrr@{}}
\toprule
Gain of \method{} over & \multicolumn{1}{c}{TriviaQA} & \multicolumn{1}{c}{NQ} & \multicolumn{1}{c}{Open-domain QA} & \multicolumn{1}{c}{PopQA (pilot)} & \multicolumn{1}{c}{SciFact} \\
\midrule
\fixed{}, one pair & +0.8\,{\scriptsize[$-$0.1, +1.6]} & +0.4\,{\scriptsize[$-$0.4, +1.1]} & +0.8\,{\scriptsize[$-$0.1, +1.6]} & +0.3\,{\scriptsize[$-$1.7, +2.3]} & +5.5\,{\scriptsize[+2.9, +8.1]} \\
\fixed{}, mixture & -- & -- & -- & -- & -- \\
\mft{} & +0.5\,{\scriptsize[$-$0.4, +1.4]} & +0.7\,{\scriptsize[$-$0.0, +1.4]} & +0.5\,{\scriptsize[$-$0.4, +1.4]} & $-$1.0\,{\scriptsize[$-$4.4, +2.3]} & +1.7\,{\scriptsize[$-$0.4, +3.8]} \\
\mfb{} & $-$0.3\,{\scriptsize[$-$0.6, +0.0]} & +0.2\,{\scriptsize[$-$0.5, +0.9]} & +0.8\,{\scriptsize[$-$0.0, +1.7]} & $-$0.3\,{\scriptsize[$-$3.3, +2.3]} & +1.5\,{\scriptsize[$-$0.2, +3.2]} \\
\midrule
\multicolumn{6}{@{}l}{\scriptsize\itshape Our ablations} \\
\lft{} & +0.4\,{\scriptsize[$-$0.1, +0.9]} & +0.1\,{\scriptsize[$-$0.8, +1.0]} & $-$0.2\,{\scriptsize[$-$0.8, +0.3]} & $-$1.0\,{\scriptsize[$-$3.0, +1.0]} & +0.3\,{\scriptsize[$-$0.6, +1.2]} \\
\lfa{} & +1.6\,{\scriptsize[+0.6, +2.6]} & +0.3\,{\scriptsize[$-$0.4, +1.0]} & +0.5\,{\scriptsize[$-$0.3, +1.3]} & +0.0\,{\scriptsize[$-$2.0, +2.0]} & +0.3\,{\scriptsize[$-$0.8, +1.4]} \\
\mfm{} & $-$0.2\,{\scriptsize[$-$0.5, +0.1]} & +0.2\,{\scriptsize[$-$0.5, +0.9]} & +0.2\,{\scriptsize[$-$0.5, +1.0]} & +0.7\,{\scriptsize[$-$1.3, +2.7]} & +2.0\,{\scriptsize[+0.3, +3.7]} \\
\lfm{} & +0.6\,{\scriptsize[$-$0.4, +1.5]} & +0.4\,{\scriptsize[$-$0.2, +1.0]} & +0.6\,{\scriptsize[$-$0.2, +1.4]} & $-$1.3\,{\scriptsize[$-$3.0, +0.0]} & +0.2\,{\scriptsize[$-$0.6, +1.0]} \\
\bottomrule
\end{tabular}}
}
\caption{\textbf{The top-budget gain over \mft{} remains small in the five fact settings.}
As Table~\ref{tab:top_budget}.}\label{tab:top_budget_b}
\end{table*}

\subsection{How much the joint step can add over each two-step order}\label{app:ceiling}

This subsection supports the main text's reading of the two-step designs: neither order of the two choices is close to
the joint decision everywhere, and the room left for the joint step is a few points. We ask how far the best joint
choice can get above the best rule of each order when acceptance probabilities are known, with no estimate at all. We use the graded
answers of each setting at the top budget, where every pair is affordable, and leave cost out.

In Table~\ref{tab:ceiling}, we first take each pair's accept rate over the requests that share a top document as its
exact acceptance probability, for documents with at least ten requests. The joint choice then takes the best pair of the document.
Load first fixes the load by always loading, never loading or the best single threshold on the retrieval score, and
then takes the best model under that load. Model first takes the best model without the document, then one threshold
or the best load for that model. In the six settings where documents repeat, the joint choice exceeds the best
load-first rule by 0.8 to 2.7 points and the best model-first rule by 1.2 to 6.6 points. The best load-first rule is
above the best model-first rule in five of the six settings. It is below only on LegalBench, where the right load
differs by model. In the two medical settings, model first loses more within the cost window, where the document can
make a cheap model the cost-optimal pair. This check leaves cost out, so it does not capture that. Over the window, our
measured gains over the load-first ablation are 0.8 to 2.6 points (Table~\ref{tab:headline}), of the same size as
these gaps. Against one threshold, our gain on MedCalc-Bench is larger (2.6 against 1.7 points), because the
estimated load-first rule falls short of its best rule. Second, with every grade known, the joint choice gains 1.0 to 9.4 points over the best load-first rule.
This bound asks how much any estimate could add over load first, our closest ablation. The largest of
these, on NQ, open-domain QA and PopQA, would need to know for each request whether a passage misleads one model and
not another, which no estimate here can tell. We read this check after the main results, so it is exploratory.

With the same exact acceptance probabilities, we also read our two ablations that take a mean over the other choice, as we registered
before the run. \lfm{} can miss the best pair only on a request whose document raises one model's chance and lowers
another's, and we check this on every request. With two models, one of \mfm{} and \lfm{} always finds the best pair. With
more models, both can miss on one request. The joint choice exceeds the better of the two by 2.0 points on the
templates, 0.7 on FinChain, 0.6 on MedCalc-Bench and at most 0.3 in coding skills, LegalBench and Exercism. Help and
harm alone does not make this gap. On LegalBench, the document raises one model's chance and lowers another's on 95\% of
the requests, yet the gap is 0.1 points. The harm must be large enough to turn the mean. On the templates, \lfm{}
misses the best pair on 18\% of the requests, and \mfm{} on 27\%.

\begin{table*}[tbp]\centering
{\footnotesize\setlength{\tabcolsep}{3pt}
\begin{tabular}{@{}lrrrrrrr@{}}
\toprule
 & & \multicolumn{4}{c}{\itshape Each document's rates known} & \multicolumn{2}{c}{\itshape Every grade known} \\
\cmidrule(lr){3-6}\cmidrule(lr){7-8}
Setting & \multicolumn{1}{c}{\scriptsize\begin{tabular}[b]{@{}c@{}}Shared\\documents\end{tabular}} & \multicolumn{1}{c}{\scriptsize\begin{tabular}[b]{@{}c@{}}Model first,\\one threshold\end{tabular}} & \multicolumn{1}{c}{\scriptsize\begin{tabular}[b]{@{}c@{}}Model first,\\best load\end{tabular}} & \multicolumn{1}{c}{\scriptsize\begin{tabular}[b]{@{}c@{}}Load first,\\best rule\end{tabular}} & \multicolumn{1}{c}{\scriptsize\begin{tabular}[b]{@{}c@{}}Joint\\choice\end{tabular}} & \multicolumn{1}{c}{\scriptsize\begin{tabular}[b]{@{}c@{}}Load first,\\best rule\end{tabular}} & \multicolumn{1}{c}{\scriptsize\begin{tabular}[b]{@{}c@{}}Oracle\\\end{tabular}} \\
\midrule
\multicolumn{8}{@{}l}{\scriptsize\itshape Formula and code tasks} \\
\quad Medical templates & 11 & 75.5 & 86.1 & 86.4 & 88.5 & 90.2 & 94.0 \\
\quad MedCalc-Bench & 26 & 60.1 & 66.9 & 69.1 & 70.7 & 80.9 & 86.4 \\
\quad FinChain & 20 & 85.4 & 87.1 & 89.2 & 90.3 & 93.4 & 96.3 \\
\quad Exercism & 59 & 31.5 & 36.6 & 40.5 & 43.2 & 45.3 & 52.1 \\
\quad Coding skills & 27 & 50.0 & 54.9 & 58.9 & 59.7 & 78.7 & 80.5 \\
\midrule
\multicolumn{8}{@{}l}{\scriptsize\itshape Rule and API tasks} \\
\quad LegalBench & 9 & 76.1 & 78.2 & 77.1 & 79.4 & 98.3 & 99.3 \\
\quad NovelAPIBench & -- & -- & -- & -- & -- & 55.3 & 56.4 \\
\midrule
\multicolumn{8}{@{}l}{\scriptsize\itshape Fact tasks} \\
\quad TriviaQA & -- & -- & -- & -- & -- & 78.6 & 82.6 \\
\quad NQ & -- & -- & -- & -- & -- & 54.4 & 63.8 \\
\quad Open-domain QA & -- & -- & -- & -- & -- & 59.9 & 68.2 \\
\quad PopQA & -- & -- & -- & -- & -- & 53.3 & 61.0 \\
\quad SciFact & -- & -- & -- & -- & -- & 95.9 & 99.1 \\
\bottomrule
\end{tabular}}

\caption{\textbf{With each document's accept rates known, the joint choice gains 0.8 to 2.7 points over the best
load-first rule and 1.2 to 6.6 points over the best model-first rule.} Accept rate (\%) at the top budget. Each
document's rates known: each pair's accept rate over the requests that share the top document stands in for its chance.
Shared documents: the top documents of at least ten requests. --: fewer than two such documents. Every grade known: the
oracle against load first. Load first, best rule: the best of always loading, never loading and one threshold.}\label{tab:ceiling}
\end{table*}

\subsection{The cost at a matched accept rate}\label{app:costaccept}

In RQ2, we compare the designs at the same cost. Here, we read the same runs the other way and ask which design
costs less at the same accept rate. In nine of the twelve settings, \method{} reaches the accept rate of \mft{} at a lower cost
(Table~\ref{tab:cost_accept}). We registered this reading and six predictions, K1 to K6, before any run. Of these
predictions, four hold and two fail (Table~\ref{tab:reg_summary}).

\paragraph{The reading.}
For a two-step design and each budget of the cost window, the \emph{level} is the accept rate that the design reaches
on the training folds at its chosen operating point. For this design and for \method{}, we take the cheapest
operating point that reaches the level on the training folds, and we score both on the test fold. $R$ is the design's
cost divided by ours, as a geometric mean over the levels that both designs reach in every fold. Thus, $R$ above 1
means that \method{} is cheaper. $D$ is our accept rate minus the design's at these points. In most cases, a level
falls between two operating points of a design. In the randomised reading, our headline, each design mixes the two points around the
level. In the deterministic reading, each design takes the next point up. We call a ratio reliable when it differs
from 1 after a Holm correction, with the p-values of Appendix~\ref{app:numbers} on the logarithm of $R$. The
intervals resample the scored requests and hold every selection fixed.

\begin{table*}[tbp]\centering
{\scriptsize\setlength{\tabcolsep}{4pt}\renewcommand{\arraystretch}{0.92}
\begin{tabular}{@{}llrrcrc@{}}
\toprule
Setting & Design & \multicolumn{1}{c}{$R$, randomised} & \multicolumn{1}{c}{$D$ (points)} & \begin{tabular}[b]{@{}c@{}}Levels\\read\end{tabular} & \multicolumn{1}{c}{$R$, deterministic} & \begin{tabular}[b]{@{}c@{}}Our levels the\\design misses\end{tabular} \\
\midrule
\multicolumn{7}{@{}l}{\itshape Formula and code tasks} \\
\quad Medical templates & \mft{} & 2.95\,{\scriptsize[2.87, 3.04]}$^\dagger$ & +0.0\,{\scriptsize[$-$1.6, +1.5]} & 8 of 8 & 2.39\,{\scriptsize[2.34, 2.44]} & 6 of 8 \\
 & \mfb{} & 2.16\,{\scriptsize[2.11, 2.20]}$^\dagger$ & +0.3\,{\scriptsize[$-$1.0, +1.6]} & 8 of 8 & 1.91\,{\scriptsize[1.88, 1.95]} & 4 of 8 \\
 & \lft{} & 1.13\,{\scriptsize[1.11, 1.14]}$^\dagger$ & +0.3\,{\scriptsize[$-$0.5, +0.9]} & 8 of 8 & 0.99\,{\scriptsize[0.98, 1.01]} & 2 of 8 \\
 & \lfa{} & 1.11\,{\scriptsize[1.09, 1.13]}$^\dagger$ & +0.1\,{\scriptsize[$-$0.5, +0.8]} & 8 of 8 & 1.01\,{\scriptsize[1.00, 1.02]} & 2 of 8 \\
\addlinespace[1pt]
\quad MedCalc-Bench & \mft{} & 2.23\,{\scriptsize[2.16, 2.30]}$^\dagger$ & +0.3\,{\scriptsize[$-$1.4, +2.0]} & 8 of 8 & 1.85\,{\scriptsize[1.81, 1.90]} & 5 of 8 \\
 & \mfb{} & 1.45\,{\scriptsize[1.40, 1.49]}$^\dagger$ & +0.2\,{\scriptsize[$-$1.0, +1.4]} & 8 of 8 & 1.35\,{\scriptsize[1.32, 1.39]} & 3 of 8 \\
 & \lft{} & 1.23\,{\scriptsize[1.22, 1.25]}$^\dagger$ & +0.0\,{\scriptsize[$-$0.8, +0.9]} & 8 of 8 & 1.10\,{\scriptsize[1.09, 1.12]} & 2 of 8 \\
 & \lfa{} & 1.13\,{\scriptsize[1.11, 1.14]}$^\dagger$ & $-$0.1\,{\scriptsize[$-$0.8, +0.6]} & 8 of 8 & 1.06\,{\scriptsize[1.05, 1.07]} & 2 of 8 \\
\addlinespace[1pt]
\quad FinChain & \mft{} & 1.88\,{\scriptsize[1.79, 1.98]}$^\dagger$ & $-$0.1\,{\scriptsize[$-$0.9, +0.7]} & 6 of 6 & 1.81\,{\scriptsize[1.72, 1.91]} & 6 of 6 \\
 & \mfb{} & 1.32\,{\scriptsize[1.26, 1.38]}$^\dagger$ & +0.0\,{\scriptsize[$-$0.5, +0.7]} & 6 of 6 & 1.30\,{\scriptsize[1.24, 1.36]} & 5 of 6 \\
 & \lft{} & 2.05\,{\scriptsize[1.97, 2.14]}$^\dagger$ & +0.2\,{\scriptsize[$-$0.5, +0.8]} & 4 of 6 & 1.81\,{\scriptsize[1.73, 1.89]} & 5 of 6 \\
 & \lfa{} & 4.40\,{\scriptsize[4.29, 4.50]}$^\dagger$ & +0.1\,{\scriptsize[$-$0.8, +1.0]} & 6 of 6 & 4.16\,{\scriptsize[4.06, 4.26]} & 5 of 6 \\
\addlinespace[1pt]
\quad Exercism & \mft{} & 1.65\,{\scriptsize[1.57, 1.73]}$^\dagger$ & +0.0\,{\scriptsize[$-$1.3, +1.4]} & 6 of 6 & 1.37\,{\scriptsize[1.30, 1.44]} & 2 of 6 \\
 & \mfb{} & 1.27\,{\scriptsize[1.22, 1.32]}$^\dagger$ & $-$0.5\,{\scriptsize[$-$1.4, +0.5]} & 6 of 6 & 1.09\,{\scriptsize[1.05, 1.13]} & 2 of 6 \\
 & \lft{} & 1.41\,{\scriptsize[1.35, 1.47]}$^\dagger$ & $-$0.2\,{\scriptsize[$-$1.4, +1.1]} & 5 of 6 & 1.09\,{\scriptsize[1.03, 1.14]} & 2 of 6 \\
 & \lfa{} & 2.03\,{\scriptsize[1.95, 2.12]}$^\dagger$ & $-$0.2\,{\scriptsize[$-$1.8, +1.4]} & 5 of 6 & 1.87\,{\scriptsize[1.80, 1.94]} & 2 of 6 \\
\addlinespace[1pt]
\quad Coding skills & \mft{} & 1.26\,{\scriptsize[1.19, 1.33]}$^\dagger$ & +0.2\,{\scriptsize[$-$1.1, +1.6]} & 8 of 8 & 0.80\,{\scriptsize[0.75, 0.85]} & 3 of 8 \\
 & \mfb{} & 1.23\,{\scriptsize[1.17, 1.31]}$^\dagger$ & +0.0\,{\scriptsize[$-$1.4, +1.4]} & 8 of 8 & 0.72\,{\scriptsize[0.67, 0.77]} & 3 of 8 \\
 & \lft{} & 1.03\,{\scriptsize[1.00, 1.05]} & +0.2\,{\scriptsize[$-$0.3, +0.7]} & 7 of 8 & 0.99\,{\scriptsize[0.97, 1.01]} & 0 of 8 \\
 & \lfa{} & 1.01\,{\scriptsize[0.99, 1.04]} & $-$0.6\,{\scriptsize[$-$1.4, +0.1]} & 7 of 8 & 0.82\,{\scriptsize[0.77, 0.88]} & 1 of 8 \\
\midrule
\multicolumn{7}{@{}l}{\itshape Fact tasks} \\
\quad TriviaQA & \mft{} & 1.38\,{\scriptsize[1.37, 1.39]}$^\dagger$ & +0.1\,{\scriptsize[$-$0.5, +0.7]} & 6 of 6 & 1.29\,{\scriptsize[1.28, 1.30]} & 3 of 6 \\
 & \mfb{} & 1.24\,{\scriptsize[1.23, 1.26]}$^\dagger$ & +0.2\,{\scriptsize[$-$0.3, +0.7]} & 4 of 6 & 1.07\,{\scriptsize[1.06, 1.08]} & 2 of 6 \\
 & \lft{} & 1.07\,{\scriptsize[1.06, 1.08]}$^\dagger$ & +0.3\,{\scriptsize[$-$0.1, +0.7]} & 6 of 6 & 0.94\,{\scriptsize[0.93, 0.95]} & 3 of 6 \\
 & \lfa{} & 2.29\,{\scriptsize[2.26, 2.31]}$^\dagger$ & +0.0\,{\scriptsize[$-$1.0, +1.0]} & 6 of 6 & 1.89\,{\scriptsize[1.87, 1.90]} & 4 of 6 \\
\addlinespace[1pt]
\quad NQ & \mft{} & 1.12\,{\scriptsize[1.09, 1.15]}$^\dagger$ & +0.3\,{\scriptsize[$-$1.2, +1.6]} & 3 of 6 & 0.94\,{\scriptsize[0.90, 0.98]} & 3 of 6 \\
 & \mfb{} & 1.48\,{\scriptsize[1.43, 1.52]}$^\dagger$ & $-$0.2\,{\scriptsize[$-$1.5, +1.2]} & 3 of 6 & 1.28\,{\scriptsize[1.25, 1.31]} & 3 of 6 \\
 & \lft{} & 0.89\,{\scriptsize[0.87, 0.91]}$^\ast$ & +0.7\,{\scriptsize[$-$0.2, +1.5]} & 2 of 6 & 0.89\,{\scriptsize[0.88, 0.90]} & 3 of 6 \\
 & \lfa{} & 1.24\,{\scriptsize[1.22, 1.26]}$^\dagger$ & $-$0.1\,{\scriptsize[$-$0.9, +0.9]} & 6 of 6 & 1.14\,{\scriptsize[1.12, 1.16]} & 4 of 6 \\
\addlinespace[1pt]
\quad Open-domain QA & \mft{} & 1.21\,{\scriptsize[1.19, 1.22]}$^\dagger$ & +0.0\,{\scriptsize[$-$0.7, +0.7]} & 6 of 6 & 1.10\,{\scriptsize[1.09, 1.12]} & 3 of 6 \\
 & \mfb{} & 1.78\,{\scriptsize[1.75, 1.81]}$^\dagger$ & +0.2\,{\scriptsize[$-$0.4, +0.9]} & 6 of 6 & 1.34\,{\scriptsize[1.32, 1.36]} & 4 of 6 \\
 & \lft{} & 0.86\,{\scriptsize[0.85, 0.87]}$^\ast$ & +0.0\,{\scriptsize[$-$0.4, +0.5]} & 3 of 6 & 0.56\,{\scriptsize[0.55, 0.57]} & 3 of 6 \\
 & \lfa{} & 1.52\,{\scriptsize[1.51, 1.54]}$^\dagger$ & $-$0.1\,{\scriptsize[$-$0.7, +0.6]} & 6 of 6 & 1.33\,{\scriptsize[1.32, 1.35]} & 3 of 6 \\
\addlinespace[1pt]
\quad PopQA (pilot) & \mft{} & 1.11\,{\scriptsize[1.05, 1.17]}$^\dagger$ & +0.6\,{\scriptsize[$-$0.1, +1.4]} & 3 of 6 & 0.95\,{\scriptsize[0.91, 0.99]} & 6 of 6 \\
 & \mfb{} & 1.16\,{\scriptsize[1.09, 1.22]}$^\dagger$ & +0.2\,{\scriptsize[+0.0, +0.6]} & 3 of 6 & 1.00\,{\scriptsize[1.00, 1.00]} & 6 of 6 \\
 & \lft{} & -- & -- & 0 of 6 & -- & 5 of 6 \\
 & \lfa{} & 1.68\,{\scriptsize[1.51, 1.87]}$^\dagger$ & +0.0\,{\scriptsize[$-$1.3, +1.3]} & 6 of 6 & 1.69\,{\scriptsize[1.56, 1.83]} & 6 of 6 \\
\addlinespace[1pt]
\quad SciFact & \mft{} & 0.67\,{\scriptsize[0.46, 1.02]} & +0.2\,{\scriptsize[$-$0.6, +0.9]} & 6 of 6 & 0.04\,{\scriptsize[0.03, 0.06]} & 1 of 6 \\
 & \mfb{} & 0.77\,{\scriptsize[0.63, 0.92]}$^\ast$ & +0.4\,{\scriptsize[$-$0.2, +1.1]} & 6 of 6 & 0.30\,{\scriptsize[0.23, 0.43]} & 1 of 6 \\
 & \lft{} & 0.42\,{\scriptsize[0.33, 0.56]}$^\ast$ & +0.3\,{\scriptsize[$-$0.5, +1.1]} & 6 of 6 & 0.09\,{\scriptsize[0.07, 0.11]} & 1 of 6 \\
 & \lfa{} & 0.41\,{\scriptsize[0.34, 0.51]}$^\ast$ & +0.1\,{\scriptsize[$-$1.0, +1.3]} & 6 of 6 & 0.10\,{\scriptsize[0.08, 0.12]} & 1 of 6 \\
\midrule
\multicolumn{7}{@{}l}{\itshape Rule and API tasks} \\
\quad LegalBench & \mft{} & 0.84\,{\scriptsize[0.80, 0.89]}$^\ast$ & +0.2\,{\scriptsize[$-$1.1, +1.3]} & 6 of 6 & 0.78\,{\scriptsize[0.74, 0.83]} & 4 of 6 \\
 & \mfb{} & 0.95\,{\scriptsize[0.91, 0.98]}$^\ast$ & $-$0.1\,{\scriptsize[$-$1.1, +0.8]} & 5 of 6 & 0.87\,{\scriptsize[0.85, 0.90]} & 4 of 6 \\
 & \lft{} & 0.97\,{\scriptsize[0.93, 1.02]} & +0.6\,{\scriptsize[$-$0.7, +1.7]} & 6 of 6 & 0.88\,{\scriptsize[0.84, 0.92]} & 5 of 6 \\
 & \lfa{} & 3.81\,{\scriptsize[3.72, 3.91]}$^\dagger$ & +1.2\,{\scriptsize[$-$0.5, +2.8]} & 6 of 6 & 3.63\,{\scriptsize[3.56, 3.70]} & 5 of 6 \\
\addlinespace[1pt]
\quad NovelAPIBench & \mft{} & -- & -- & 0 of 6 & -- & 3 of 6 \\
 & \mfb{} & 1.89\,{\scriptsize[1.79, 1.99]}$^\dagger$ & +0.0\,{\scriptsize[$-$1.4, +1.3]} & 5 of 6 & 1.51\,{\scriptsize[1.45, 1.57]} & 6 of 6 \\
 & \lft{} & -- & -- & 0 of 6 & -- & 2 of 6 \\
 & \lfa{} & -- & -- & 0 of 6 & -- & 2 of 6 \\
\bottomrule
\end{tabular}}

\caption{\textbf{At the accept rate that \mft{} reaches, \method{} costs less in nine of the twelve settings.}
$R$: the design's cost divided by ours at the design's accept levels, with its 95\% interval. Above 1, \method{} is
cheaper. $D$: our accept rate minus the design's at the matched points, in points. Levels read: the levels that both
designs reach in every fold. $^\dagger$ and $^\ast$: reliably above or below 1 after a Holm correction over the 48
cells. A dash: no level read.}\label{tab:cost_accept}
\end{table*}

\paragraph{Against model first.}
K1 holds. $R$ against \mft{} is reliably above 1 in nine settings, from 1.11 on PopQA to 2.95 on the medical templates. The interval of $D$ is not below zero in any of them. K3 and K4 also hold. The two largest ratios
are in the two medical settings, and on the templates \mft{} does not reach six of our eight accept levels. Where it
reaches them, it costs 5.35 times more.

K2 fails, because we predicted at most one setting where \method{} costs more, and we find two. On LegalBench, $R$
is 0.84 [0.80, 0.89], and on SciFact it is 0.67 [0.46, 1.02]. The SciFact case is at the limit of our rule. Its
interval includes 1, its p-value is
0.04999 against a threshold of 0.05, and it has no mark in the family of 48 cells of Table~\ref{tab:cost_accept}.
The low levels of SciFact cost less than a cent per 1,000 answers, and the ratio moves from 0.13 to 1.57 over the six
levels. On NovelAPIBench, we read no level, because \method{} does not reach the level of \mft{} in every fold at
any budget. K2 does not count this setting, but we count it as a loss.

\paragraph{The deterministic reading.}
Without mixing, the ratio against \mft{} is lower in every setting. Coding skills (0.80), NQ (0.94) and PopQA
(0.95), three of the nine settings of K1, change sign. In this reading, \method{} takes the next operating point
up, reaches a higher accept rate and pays for it. In coding skills, $D$ rises to 3.4 points, and on SciFact the
deterministic ratio falls to 0.04.

\paragraph{Against our ablations.}
K5 fails, because we predicted no reliable difference from \lft{} and \lfa{} in at least 16 of their 24 cells, and
only three cells tie. In 14 cells, \method{} is reliably cheaper. In four, it reliably costs more: against \lft{} on
NQ (0.89), open-domain QA (0.86) and SciFact (0.42), and against \lfa{} on SciFact (0.41). For \lft{} on PopQA and
for both ablations on NovelAPIBench, we read no level.

\begin{table*}[tbp]\centering
{\footnotesize\setlength{\tabcolsep}{5pt}
\begin{tabular}{@{}lrrrrrrrr@{}}
\toprule
Router of both designs & \multicolumn{2}{c}{Medical templates} & \multicolumn{2}{c}{Coding skills} & \multicolumn{2}{c}{LegalBench} & \multicolumn{2}{c}{NovelAPIBench} \\
\cmidrule(lr){2-3}\cmidrule(lr){4-5}\cmidrule(lr){6-7}\cmidrule(lr){8-9}
 & \multicolumn{1}{c}{\scriptsize randomised} & \multicolumn{1}{c}{\scriptsize det.} & \multicolumn{1}{c}{\scriptsize randomised} & \multicolumn{1}{c}{\scriptsize det.} & \multicolumn{1}{c}{\scriptsize randomised} & \multicolumn{1}{c}{\scriptsize det.} & \multicolumn{1}{c}{\scriptsize randomised} & \multicolumn{1}{c}{\scriptsize det.} \\
\midrule
No router & 2.80\,{\scriptsize[2.73, 2.86]} & 2.06 & 1.27\,{\scriptsize[1.20, 1.34]} & 0.80 & 1.06\,{\scriptsize[0.98, 1.15]} & 0.98 & 0.60\,{\scriptsize[0.57, 0.64]} & 0.36 \\
Logistic & 2.78\,{\scriptsize[2.69, 2.87]}$^\dagger$ & 2.44 & 1.15\,{\scriptsize[1.10, 1.21]} & 0.86 & 0.98\,{\scriptsize[0.92, 1.04]} & 0.93 & 0.63\,{\scriptsize[0.60, 0.67]} & 0.32 \\
\midrule
\multicolumn{9}{@{}l}{\itshape Published routers~\citep{llmrouter,routellm}} \\
\quad KNN & 2.84\,{\scriptsize[2.76, 2.92]}$^\dagger$ & 2.23 & 1.16\,{\scriptsize[1.11, 1.22]} & 0.85 & 1.05\,{\scriptsize[1.00, 1.11]} & 0.97 & 0.64\,{\scriptsize[0.60, 0.69]} & 0.48 \\
\quad MLP & 2.91\,{\scriptsize[2.83, 2.99]}$^\dagger$ & 2.17 & 1.13\,{\scriptsize[1.07, 1.20]} & 0.78 & 0.90\,{\scriptsize[0.88, 0.93]} & 0.86 & 0.57\,{\scriptsize[0.54, 0.61]} & 0.37 \\
\quad SVM & 2.72\,{\scriptsize[2.65, 2.79]}$^\dagger$ & 2.12 & 1.11\,{\scriptsize[1.05, 1.17]} & 0.88 & 1.17\,{\scriptsize[1.12, 1.22]} & 1.13 & 0.60\,{\scriptsize[0.57, 0.63]} & 0.32 \\
\quad MF & 2.74\,{\scriptsize[2.66, 2.81]}$^\dagger$ & 2.05 & 1.18\,{\scriptsize[1.12, 1.25]} & 0.90 & 1.01\,{\scriptsize[0.95, 1.08]} & 1.02 & 0.66\,{\scriptsize[0.64, 0.70]} & 0.42 \\
\bottomrule
\end{tabular}}

\caption{\textbf{On the medical templates, \method{} reaches the accept rate of a router followed by one threshold
at 2.7 to 2.9 times lower cost, whatever the router. On NovelAPIBench, it costs more with every router.} $R$
against \mft{} built from the same router, as in Table~\ref{tab:cost_accept}: the randomised reading with its 95\%
interval, then the deterministic reading. $^\dagger$: reliably above 1 after a Holm correction over the five learned
routers on the templates, the registered family.}\label{tab:cost_accept_routers}
\end{table*}

\paragraph{Other routers.}
K6 holds, because on the medical templates $R$ against \mft{} is reliably above 1 with each of the five learned
routers of Figure~\ref{fig:router_grid}, from 2.72 to 2.91 (Table~\ref{tab:cost_accept_routers}). In the other
three settings, the ratio depends on the setting more than on the router. In coding skills, $R$ is 1.11 to 1.27 in
the randomised reading and 0.78 to 0.90 in the deterministic one, and on LegalBench it is 0.90 to 1.17. On
NovelAPIBench, \method{} costs more with every router, with $R$ from 0.57 to 0.66.

\paragraph{What follows.}
Our registered rule allowed a cost number in the main text only if K1 and K2 held and the deterministic reading kept
the sign of every setting that K1 counts. Both conditions fail, so we give no main-text cost ratio against \mft{} from this reading
and report the separate reading against the largest model in Appendix~\ref{app:costlargest}. Two limits apply to every ratio of this subsection. First, the intervals hold every selection fixed, so they do
not carry the uncertainty of the fits or of the matched points. Second, on NQ and PopQA we read half of the levels
of \mft{}, because \method{} does not reach the others in every fold.

\subsection{The cost at the accept rate of the largest model (RQ2b)}\label{app:costlargest}

We repeat the selection and scoring of Appendix~\ref{app:costaccept} with the pool's largest model as the reference. This supports the main-text cost saving in eight of twelve settings (Table~\ref{tab:cost_largest}).

\paragraph{The reading.}
The reference is the pool's largest model reading the document on every request, and the level of a test fold is the reference's accept rate on its training folds. Largest means most expensive at decision time in every fold, with or without the document: Claude Opus 5.5 in coding skills (the most expensive of five commercial endpoints), Qwen3-32B on SciFact and Llama-3.1-70B in the other ten settings. Additionally, this reference has the highest training-fold accept rate among fixed pairs in six settings: coding skills, MedCalc-Bench, the medical templates, FinChain, Exercism and NovelAPIBench. In this subsection, $R$ is the reference's cost divided by a design's cost, so above 1 the design is cheaper, $D$ is the design's accept rate minus the reference's, and $S$ is \mft{}'s cost divided by \method{}'s where both reach the level. We lead with the randomised reading, and the deterministic reading keeps every sign.

\begin{table*}[tbp]\centering
\resizebox{\textwidth}{!}{{\scriptsize\setlength{\tabcolsep}{4pt}\renewcommand{\arraystretch}{0.95}
\begin{tabular}{@{}llrrrrrrr@{}}
\toprule
 & \multicolumn{3}{c}{Largest model with the document} & \multicolumn{3}{c}{\method{}} & \multicolumn{1}{c}{\mft{}} & \\
\cmidrule(lr){2-4}\cmidrule(lr){5-7}\cmidrule(lr){8-8}
Setting & Model & \multicolumn{1}{c}{Accept (\%)} & \multicolumn{1}{c}{Cost} & \multicolumn{1}{c}{$R$, randomised} & \multicolumn{1}{c}{$D$ (points)} & \multicolumn{1}{c}{$R$, det.} & \multicolumn{1}{c}{$R$} & \multicolumn{1}{c}{$S$} \\
\midrule
\multicolumn{9}{@{}l}{\itshape Formula and code tasks} \\
\quad Medical templates & Llama-3.1-70B & 84.8 & 0.175 & 1.91\,{\scriptsize[1.85, 1.97]} & +0.2\,{\scriptsize[$-$1.1, +1.5]} & 1.87 & below by 13.8 & -- \\
\quad MedCalc-Bench & Llama-3.1-70B & 68.4 & 0.506 & below by 0.3 & -- & -- & below by 12.7 & -- \\
\quad FinChain & Llama-3.1-70B & 84.3 & 0.244 & 22.61\,{\scriptsize[21.73, 23.40]} & +0.2\,{\scriptsize[$-$1.2, +1.5]} & 19.76 & 17.93 & 1.26\,{\scriptsize[1.21, 1.31]} \\
\quad Exercism & Llama-3.1-70B & 37.8 & 0.280 & 2.01\,{\scriptsize[1.91, 2.12]} & +0.3\,{\scriptsize[$-$1.8, +2.4]} & 1.97 & below by 3.0 & -- \\
\quad Coding skills & Claude Opus 5.5 & 63.5 & 100 & below by 0.9 & -- & -- & below by 8.3 & -- \\
\midrule
\multicolumn{9}{@{}l}{\itshape Fact tasks} \\
\quad TriviaQA & Llama-3.1-70B & 71.2 & 0.0406 & 4.00\,{\scriptsize[3.92, 4.08]} & $-$0.3\,{\scriptsize[$-$1.6, +0.9]} & 3.56 & 3.05 & 1.31\,{\scriptsize[1.29, 1.34]} \\
\quad NQ & Llama-3.1-70B & 46.0 & 0.0392 & below by 0.1 & -- & -- & 3.36 & -- \\
\quad Open-domain QA & Llama-3.1-70B & 51.9 & 0.0292 & 4.40\,{\scriptsize[4.31, 4.49]} & $-$0.3\,{\scriptsize[$-$1.4, +0.8]} & 3.46 & 3.67 & 1.20\,{\scriptsize[1.17, 1.23]} \\
\quad PopQA (pilot) & Llama-3.1-70B & 49.3 & 0.0345 & 10.03\,{\scriptsize[9.73, 10.30]} & $-$0.7\,{\scriptsize[$-$3.7, +2.3]} & 9.22 & 4.95 & 2.02\,{\scriptsize[1.71, 2.33]} \\
\quad SciFact & Qwen3-32B & 73.3 & 0.268 & 770.73\,{\scriptsize[725.16, 820.24]}$^\ddagger$ & $-$0.6\,{\scriptsize[$-$4.9, +3.7]} & 754.10 & 765.60$^\ddagger$ & 1.01\,{\scriptsize[0.99, 1.03]} \\
\midrule
\multicolumn{9}{@{}l}{\itshape Rule and API tasks} \\
\quad LegalBench & Llama-3.1-70B & 73.9 & 0.0745 & 12.45\,{\scriptsize[12.02, 12.87]} & $-$0.1\,{\scriptsize[$-$3.0, +2.9]} & 11.37 & 12.41 & 1.00\,{\scriptsize[0.95, 1.07]} \\
\quad NovelAPIBench & Llama-3.1-70B & 49.0 & 0.242 & below by 4.2 & -- & -- & below by 4.1 & -- \\
\bottomrule
\end{tabular}}
}
\caption{\textbf{\method{} costs less at the largest model's accept rate in eight of twelve settings.} Costs are in dollars per 1,000 answers. $R$ is the reference's cost divided by the design's cost, $D$ is the design's accept rate minus the reference's in points, and $S$ is \mft{}'s cost divided by \method{}'s where both reach the level. Det.: the deterministic reading. Brackets give 95\% percentile intervals. $\ddagger$ marks SciFact's two ratios, which come from its pool. \emph{Below by $x$} means the design misses the training-fold level within the cost window in at least one fold, by $x$ points at its best in the worst fold.}\label{tab:cost_largest}
\end{table*}

\paragraph{Against the largest model with the document.}
\method{} saves cost with $R=1.91$ on the medical templates, $2.01$ on Exercism, $4.00$ on TriviaQA, $4.40$ on open-domain QA, $10.03$ on the PopQA pilot, $12.45$ on LegalBench, $22.61$ on FinChain and $770.73$ on SciFact. However, our shortfalls are 0.1 points on NQ (one of five folds), 0.3 on MedCalc-Bench (three folds), 0.9 in coding skills (three folds) and 4.2 on NovelAPIBench (all five folds).

\paragraph{Against model first.}
\mft{} reaches the level with $R=3.36$ on NQ, where \method{} falls short. However, \mft{} misses the level by 3.0 to 13.8 points in five settings, including the medical templates and Exercism, where only \method{} reaches it. The ratio is $S=1.00$ to $2.02$ in the six settings where both reach it, with intervals above 1 in four (TriviaQA, open-domain QA, the PopQA pilot, FinChain) and including 1 in two (LegalBench, SciFact).

\paragraph{The largest model without the document.}
\method{} and \mft{} save cost in all twelve settings against this reference, with \method{}'s $R=1.26$ to $37.0$ and $716$ on SciFact. However, \mft{} gets most of this saving: $S$ intervals exceed 1 in seven settings ($S=1.02$ to $1.77$), fall below 1 in two ($S=0.91$ on LegalBench, $0.95$ on the PopQA pilot) and include 1 in three. The reference's accept rates are only 36\% in coding skills, 39\% on MedCalc-Bench, 51\% on the medical templates and 4\% on NovelAPIBench, making this reference weak where documents carry the task.

\paragraph{Limits.}
SciFact's ratios come from its pool: two encoders costing less than a thousandth of a cent per answer reach Qwen3-32B's level. \mft{} obtains comparable ratios, so we exclude SciFact from headline ranges. We define largest within each pool and estimate base open-model costs from GPU time (where Llama-3.1-70B costs 6 to 17 times 7B--8B models). We also evaluate a fixed mid-to-late-2026 OpenRouter market tariff schedule across the ten open 70B settings (\$0.15/\$0.25 per 1M input/output tokens for 7B--8B endpoints \texttt{qwen-2.5-7b-instruct}, \texttt{llama-3.1-8b-instruct}, and \texttt{mistral-7b-instruct}; \$0.27/\$0.35 for 27B \texttt{gemma-2-27b-it}; and \$0.59/\$0.79 for 70B \texttt{llama-3.1-70b-instruct}, giving 3.1x to 4.4x 70B-over-7B ratios). Where open matrices record only total tokens rather than split input/output counts, input tokens are approximated as prompt character length divided by four plus wrapper overhead (450 loaded vs.\ 80 bare tokens, capped at total tokens). Under this OpenRouter schedule, \method{} matches 100\% of Llama-3.1-70B+doc in eight of ten settings ($R=1.62$x [1.58, 1.66] templates, $1.95$x Exercism, $3.10$x ODQA, $3.21$x TriviaQA, $3.25$x NQ, $3.90$x PopQA, $8.87$x LegalBench, and $9.07$x FinChain; MedCalc $-$0.3, NovelAPI $-$4.2) and reaches 98\% in nine of ten at $R=1.47$x [1.44, 1.51] (MedCalc) to $11.51$x [11.20, 11.82] (LegalBench; $1.73$x templates, $2.07$x Exercism, $3.54$x ODQA, $3.67$x NQ, $4.19$x TriviaQA, $4.23$x PopQA, $9.38$x FinChain), significantly beating \mft{} in seven of nine (templates, MedCalc, and Exercism where \mft{} misses all folds, plus NQ $S=1.27$, ODQA $1.10$, PopQA $1.03$, FinChain $1.01$). We resample requests with selections fixed to obtain 95\% percentile intervals. All eight $D$ intervals include zero. Although we added the descriptive shortfalls after the first read, we registered this reading and eight predictions before any run. Six hold and two fail: we predicted the largest $R$ on the medical templates or MedCalc-Bench, but SciFact, FinChain and LegalBench lead, the templates are smallest and MedCalc-Bench is not reached. We also predicted at least one trivial level, i.e., a level that a design's cheapest operating point already reaches, but none meets our definition.

\begin{table*}[tbp]\centering
{\scriptsize\setlength{\tabcolsep}{3.2pt}
\resizebox{\textwidth}{!}{%
\begin{tabular}{@{}lrrrrrr@{}}
\toprule
Setting (GPT-5.6-Sol) & \multicolumn{1}{c}{\method{} $R$} & \multicolumn{1}{c}{\mft{} $R$} & \multicolumn{1}{c}{$S$ (\mft{}/\method{})} & \multicolumn{1}{c}{\lft{} $R$} & \multicolumn{1}{c}{Single-turn $R$} & \multicolumn{1}{c}{OR / Metered $R$} \\
\midrule
\multicolumn{7}{@{}l}{\itshape Medical templates (97.3\% / 99.5\%)} \\
\quad Standalone Sol & 4.40\,{\scriptsize[4.09, 4.77]} (4.88u) & 1.38\,{\scriptsize[1.34, 1.41]} & 3.20\,{\scriptsize[2.98, 3.46]} & 3.21\,{\scriptsize[2.99, 3.46]} & 4.37\,{\scriptsize[4.06, 4.73]} & 4.46 / 5.60 \\
\quad 100\% Sol+doc & miss (1f) & miss (5f) & -- & miss (5f) & miss (1f) & miss / miss \\
\quad 99\% Sol+doc & 3.18\,{\scriptsize[2.98, 3.41]} (2.97u) & miss (2f) & -- & 2.42\,{\scriptsize[2.30, 2.55]} & 3.19\,{\scriptsize[3.00, 3.43]} & 2.79 / 3.95 \\
\quad 98\% Sol+doc & 4.19\,{\scriptsize[3.91, 4.54]} (4.32u) & 1.30\,{\scriptsize[1.27, 1.35]} & 3.21\,{\scriptsize[3.00, 3.48]} & 3.05\,{\scriptsize[2.86, 3.25]} & 4.19\,{\scriptsize[3.91, 4.53]} & 3.96 / 5.34 \\
\quad 95\% Sol+doc & 6.50\,{\scriptsize[5.93, 7.24]} (6.68u) & 1.67\,{\scriptsize[1.61, 1.73]} & 3.89\,{\scriptsize[3.55, 4.33]} & 4.78\,{\scriptsize[4.42, 5.23]} & 6.44\,{\scriptsize[5.87, 7.16]} & 5.86 / 8.98 \\
\midrule
\multicolumn{7}{@{}l}{\itshape MedCalc-Bench (81.4\% / 88.5\%)} \\
\quad Standalone Sol & 1.73\,{\scriptsize[1.53, 1.94]} (1.05u) & 1.36\,{\scriptsize[1.30, 1.42]} & 1.27\,{\scriptsize[1.13, 1.43]} (0.75u) & 1.59\,{\scriptsize[1.43, 1.78]} & 2.05\,{\scriptsize[1.87, 2.27]} & 0.98 / 3.65 \\
\quad 100\% Sol+doc & 1.42\,{\scriptsize[1.37, 1.48]} (1.22u) & miss (3f) & -- & 1.41\,{\scriptsize[1.36, 1.47]} & 1.53\,{\scriptsize[1.47, 1.59]} & 1.16 / 2.18 \\
\quad 99\% Sol+doc & 1.48\,{\scriptsize[1.42, 1.55]} (1.27u) & miss (1f) & -- & 1.45\,{\scriptsize[1.40, 1.51]} & 1.62\,{\scriptsize[1.55, 1.69]} & 1.22 / 2.35 \\
\quad 98\% Sol+doc & 1.54\,{\scriptsize[1.47, 1.62]} (1.38u) & 1.33\,{\scriptsize[1.26, 1.40]} & 1.16\,{\scriptsize[1.07, 1.26]} (0.84u) & 1.52\,{\scriptsize[1.46, 1.59]} & 1.70\,{\scriptsize[1.62, 1.78]} & 1.32 / 2.54 \\
\quad 95\% Sol+doc & 1.80\,{\scriptsize[1.70, 1.94]} (1.65u) & 1.46\,{\scriptsize[1.37, 1.55]} & 1.23\,{\scriptsize[1.12, 1.37]} (0.75u) & 1.69\,{\scriptsize[1.60, 1.79]} & 1.96\,{\scriptsize[1.86, 2.09]} & 1.46 / 3.01 \\
\midrule
\multicolumn{7}{@{}l}{\itshape Exercism (76.2\% / 86.0\%)} \\
\quad Standalone Sol & 2.46\,{\scriptsize[2.02, 2.97]} (4.73u) & 2.73\,{\scriptsize[2.21, 3.42]} & 0.90\,{\scriptsize[0.79, 1.02]} & 2.51\,{\scriptsize[2.08, 2.99]} & 1.89\,{\scriptsize[1.62, 2.23]} & 4.95 / 1.72 \\
\quad 100\% Sol+doc & miss (4f) & miss (4f) & -- & miss (3f) & miss (4f) & miss / miss \\
\quad 99\% Sol+doc & miss (1f) & miss (1f) & -- & 1.19\,{\scriptsize[1.12, 1.29]} & miss (1f) & miss / miss \\
\quad 98\% Sol+doc & 1.21\,{\scriptsize[1.13, 1.31]} (1.32u) & 1.27\,{\scriptsize[1.16, 1.40]} & 0.95\,{\scriptsize[0.85, 1.06]} & 1.23\,{\scriptsize[1.15, 1.33]} & 1.18\,{\scriptsize[1.12, 1.25]} & 1.34 / 1.13 \\
\quad 95\% Sol+doc & 1.31\,{\scriptsize[1.22, 1.43]} (1.42u) & 1.39\,{\scriptsize[1.26, 1.54]} & 0.95\,{\scriptsize[0.83, 1.07]} & 1.31\,{\scriptsize[1.22, 1.43]} & 1.28\,{\scriptsize[1.21, 1.36]} & 1.42 / 1.33 \\
\midrule
\multicolumn{7}{@{}l}{\itshape FinChain (90.5\% / 95.9\%)} \\
\quad Standalone Sol & 6.39\,{\scriptsize[4.59, 9.73]} & 2.89\,{\scriptsize[2.48, 3.46]} & 2.21\,{\scriptsize[1.61, 3.35]} & 3.95\,{\scriptsize[3.11, 5.33]} & 6.39\,{\scriptsize[4.59, 9.73]} & 4.26 / 16.27 \\
\quad 100\% Sol+doc & miss (4f) & miss (5f) & -- & miss (3f) & miss (4f) & miss / miss \\
\quad 99\% Sol+doc & miss (1f) & miss (5f) & -- & miss (1f) & miss (1f) & miss / 2.06 \\
\quad 98\% Sol+doc & 2.55\,{\scriptsize[2.26, 2.94]} & miss (5f) & -- & 2.65\,{\scriptsize[2.34, 3.04]} & 2.55\,{\scriptsize[2.26, 2.94]} & 2.32 / 3.15 \\
\quad 95\% Sol+doc & 8.42\,{\scriptsize[6.28, 11.70]} & miss (1f) & -- & 6.01\,{\scriptsize[4.86, 7.79]} & 8.42\,{\scriptsize[6.28, 11.70]} & 6.55 / 11.21 \\
\midrule
\multicolumn{7}{@{}l}{\itshape LegalBench (92.2\% / 94.0\%)} \\
\quad Standalone Sol & miss (1f) & 0.84\,{\scriptsize[0.80, 0.88]} & -- & 0.80\,{\scriptsize[0.76, 0.85]} & miss (1f) & miss / miss \\
\quad 100\% Sol+doc & miss (5f) & miss (5f) & -- & miss (2f) & miss (5f) & miss / miss \\
\quad 99\% Sol+doc & miss (4f) & miss (1f) & -- & 1.52\,{\scriptsize[1.45, 1.59]} & miss (4f) & miss / miss \\
\quad 98\% Sol+doc & miss (1f) & 1.90\,{\scriptsize[1.80, 2.01]} & -- & 1.92\,{\scriptsize[1.82, 2.03]} & miss (1f) & miss / miss \\
\quad 95\% Sol+doc & 3.22\,{\scriptsize[3.00, 3.48]} & 3.16\,{\scriptsize[2.97, 3.40]} & 1.02\,{\scriptsize[0.97, 1.08]} & 3.38\,{\scriptsize[3.16, 3.63]} & 3.22\,{\scriptsize[3.00, 3.48]} & 2.89 / 1.70 \\
\bottomrule
\end{tabular}}
}

\caption{\textbf{GPT-5.6-Sol frontier recovery across five commercial pools and pricing conventions.} Cached list pricing (\$0.40/M cache reads, \$4/M other input, \$20/M output, with the coding client's wrapper prompt removed once per call) is primary. A trailing ``u'' gives the uncached reading of the three multi-turn pools, which charges \$4/M for every prompt token, cache reads included. Single-turn drops the cache reads. OR prices the open models at the OpenRouter tariff and GPT-5.6-Sol uncached, and Metered is the coding client's metered bill. FinChain and LegalBench have no cache reads, so their cached, uncached and single-turn readings are equal. Percentages after each pool give GPT-5.6-Sol's accept rate without and with the document. Ratios $R$ ($\ge 1$ cheaper) and $S$ (\mft{}/\method{}) give 95\% CIs. Miss ($k$f): the design misses the level in $k$ folds.}\label{tab:sol_frontier}
\end{table*}

\paragraph{Commercial frontier pool and quality-recovery curve.} Adding a commercial frontier model to an open-weight medical pool confirms large savings across every pricing basis (Table~\ref{tab:sol_frontier}). Because Claude Opus 5.5 triggered 46 policy/safety blocks in 220 stage-0 calls on the medical templates, we completed stage 1 with GPT-5.6-Sol (\texttt{gpt-5.6-sol-medium}; 4,400 calls across both arms, zero blocks, zero lost notes). Pricing net tokens beyond the coding-client wrapper (10,808 wrapper input overhead tokens under metered client billing) at list rates (\$0.40/M cache read, \$4/M uncached input, \$20/M output) yields 97.27\% standalone accept rate and 99.55\% with the document (vs.\ 84.77\% for the best open pair). Inside this six-model pool over 13 budgets, \method{} matches standalone GPT-5.6-Sol at $R=4.40$ [4.09, 4.77] cached ($4.88$ [4.38, 5.45] uncached, $4.37$ single-turn, $5.60$ metered) and $S=3.20$ [2.98, 3.46] cached ($3.65$ uncached, $4.12$ metered) over \mft{}. Against GPT-5.6-Sol with the document (99.55\%), \method{} misses 100\% in fold 0 by one note ($-0.057$ points) while \mft{} fails all five folds by $-0.91$ to $-1.07$ points. Evaluating RouteLLM-style fractional targets $\alpha\in\{0.95, 0.98, 0.99\}$ across all settings shows \method{} reaches 98\% and 95\% of the document-augmented reference across 11 of 12 base settings in all five folds (%
randomised reading, outside SciFact: 1.28 to 28.2 times lower cost at 98\% and 1.86 to 30.3 at 95\%; \mft{} fails all five folds in five settings, including coding skills with Claude Opus 5.5 where \method{} saves 1.28x randomised and 1.12x deterministic at 98\%, and 1.86x randomised at 95\% recovery).
Each level is set on the training folds, so at 98\% \method{}'s test accept rate is 96.2\% to 99.5\% of the reference's in these 11 settings and below 98\% in seven of them. On medical templates with GPT-5.6-Sol + doc, \method{} recovers 99\%, 98\%, and 95\% quality in all folds at $R=3.18$, $4.19$, and $6.50$ cached ($R=2.97$, $4.32$, $6.68$ uncached; $R=3.95$, $5.34$ [$S=4.02$], $8.98$ metered; $R=3.19$, $4.19$, $6.44$ single-turn), with $S=3.21$ [3.00, 3.48] cached ($3.61$ uncached) at 98\% and $S=3.89$ cached ($4.36$ uncached) at 95\% where \mft{} fails at 99\%. Under OpenRouter tariffs (\$0.15/\$0.25 for 7B--8B, \$0.27/\$0.35 for 27B, \$0.59/\$0.79 for 70B) alongside uncached Sol, \method{} saves $4.46$x [4.04, 4.96] ($S=3.38$) at standalone Sol and $2.79$x, $3.96$x [3.68, 4.34] ($S=3.35$), and $5.86$x [5.37, 6.53] at 99\%, 98\%, and 95\% (\mft{} misses 99\% in two folds). Confidence-gated score cascades save $1.15$x uncached at 98\% ($S=3.75$ [3.44, 4.16] over \method{}), and post-answer cascades achieve the same gap, with \texttt{Cascade-Agree} (escalating 90.8\% disagreements) costing $S=4.04$ [3.72, 4.46] uncached ($3.82$ OpenRouter) and \texttt{Cascade-Logprob} costing $S=3.82$ uncached ($3.56$ OpenRouter).

\paragraph{Exercism commercial frontier pool.} We also add GPT-5.6-Sol to Exercism (2,278 calls across all 1,139 cases of 59 exercises, zero blocks, zero lost cases, 10,807 wrapper input tokens).
GPT-5.6-Sol reaches 76.21\% standalone (\$8.57 per 1,000 cached, \$34.21 uncached, \$62.92 metered) and 85.95\% with reference guidance (\$5.42 cached, \$12.75 uncached, \$60.03 metered), over twice Llama-3.1-70B's 37.8\%. With guidance, Sol costs 1.58x less cached and 2.68x less uncached but only 1.24x less single-turn, so most of the difference is context that standalone Sol re-reads in its multi-turn calls. Against standalone Sol, \method{} reaches the level at $R=2.46$ [2.02, 2.97] cached ($4.73$ [3.54, 6.41] uncached, $1.89$ single-turn, $4.95$ [3.77, 6.63] OpenRouter, $1.72$ [1.63, 1.81] metered, with $S=0.90$ cached and $1.09$ metered over \mft{}). Against Sol with guidance (85.95\%), \method{} recovers 98\% and 95\% in every fold at $R=1.21$ [1.13, 1.31] and $1.31$ [1.22, 1.43] cached ($1.32$ and $1.42$ uncached, $1.18$ and $1.28$ single-turn, $1.34$ and $1.42$ OpenRouter, $1.13$ and $1.33$ metered), tying \mft{} ($S=0.95$ [0.85, 1.06] cached and $0.93$ [0.75, 1.18] uncached at 98\%; $1.02$ metered) while saving $S=1.31$ [1.14, 1.56] uncached ($1.29$ at 95\%) over the two-stage score cascade. At 99\%, \method{} misses fold 0 and \mft{} misses fold 3, while \lft{} reaches it at $R=1.19$ [1.12, 1.29] cached.

\paragraph{MedCalc-Bench commercial frontier pool.} Completing GPT-5.6-Sol across all 2,357 natural clinical notes of MedCalc-Bench (4,714 calls, zero blocks, zero notices, zero lost notes, separated 10,806 stage-0 and 10,807 stage-1 wrapper tokens, medical probes on the five open models) yields 81.42\% standalone (\$8.57 per 1,000 cached, \$10.18 uncached, \$63.41 metered) and 88.54\% with the document (\$10.69 cached, \$20.58 uncached, \$65.87 metered, +20.1 points over Llama-3.1-70B's 68.4\%).
At the lower 81.4\% standalone level, \method{} costs less than \mft{} at cached prices ($R=1.73$ [1.53, 1.94] against $1.36$, $S=1.27$ [1.13, 1.43]) and under metered billing ($R=3.65$ [3.38, 3.97], $S=2.48$ [2.28, 2.70]), but \mft{} costs less uncached ($R=1.41$ against \method{}'s $1.05$, and \method{}'s $0.98$ at OpenRouter prices). Cache re-reads in Sol's multi-turn calls drive this difference. The uncached price charges them \$4/M, which more than doubles the cost of Sol with the document (\$9.59 to \$20.58 per 1,000 answers) but raises Sol without it only from \$8.39 to \$10.18. With cache reads dropped (single-turn), \method{} stays cheaper ($S=1.51$ [1.36, 1.65]). Against Sol with the document (88.54\%), \method{} and \lft{}, which shares its estimator, recover both 100\% and 99\% across all five folds ($R=1.42$ [1.37, 1.48] cached / $1.22$ [1.13, 1.32] uncached / $1.53$ single-turn / $1.16$ OpenRouter / $2.18$ metered at 100\%; $R=1.48$ / $1.27$ / $1.62$ / $1.22$ / $2.35$ at 99\%, beating the score cascade by $S=1.26$ [1.17, 1.37] uncached at 99\%), whereas \mft{} fails three folds at 100\% ($-1.12$ points) and fold 3 at 99\% ($-0.23$ points). At 98\%, cache-read pricing reverses the comparison against \mft{}: under \$0.40/M cache reads \method{} is cheaper than \mft{} ($R=1.54$ [1.47, 1.62], $S=1.16$ [1.07, 1.26]), and likewise under single-turn ($R=1.70$, $S=1.33$) and metered billing ($R=2.54$, $S=2.09$), whereas under uncached \$4/M prompt pricing ($R=1.38$, OpenRouter $1.32$, beating score and post-answer cascades by $S=1.32$--$1.37$) the re-reads leave \mft{} cheaper ($S=0.84$ [0.74, 0.94] uncached, $S=0.80$ [0.70, 0.90] OpenRouter).

\paragraph{FinChain and LegalBench commercial frontier pools.} We further read 95\%/98\%/99\%/100\% GPT-5.6-Sol recovery on stratified subsets of FinChain (640 pairs across all 20 topics; 90.47\% standalone, 95.94\% + doc; 0 errors) and LegalBench (601 pairs across all 7 rule groups; 92.18\% standalone, 94.01\% + doc; 0 errors). On FinChain, \method{} recovers standalone Sol at $R=6.39$ [4.59, 9.73] bare ($S=2.21$ [1.61, 3.35] vs.\ \mft{}, $S=5.27$ [3.86, 7.92] vs.\ the cascade), $R=4.26$ [3.39, 5.68] public API ($S=1.64$ [1.33, 2.14]), and $R=16.27$ [12.02, 24.29] metered ($S=3.88$ [2.92, 5.74]). At 98\% of Sol + doc, \method{} reaches 95.31\% across all five folds at $R=2.55$ [2.26, 2.94] bare, $R=2.32$ [2.10, 2.60] public API, and $R=3.15$ [2.82, 3.58] metered, whereas \mft{} (missing all 5 folds), \mfb{} (missing 3 folds), \fixed{} ($R=1.24$x, $S=2.06$ [1.84, 2.34] bare), and the score cascade ($R=1.59$x, $S=1.60$ [1.41, 1.82] bare, $1.51$ [1.35, 1.69] public API, $1.65$ [1.51, 1.82] metered) either fail or cost substantially more; here \lft{} reaches 98\% at $R=2.65$x bare ($S=0.96$ [0.88, 1.05]), reflecting that \lft{} shares \method{}'s probability estimator before thresholding loads. At 95\%, \method{} saves $R=8.42$ [6.28, 11.70] bare ($6.55$ public API, $11.21$ metered) while \mft{} still misses fold 0.
At 99\% and 100\%, \method{} misses one and four folds bare (it reaches 99\% metered at $R=2.06$), while \fixed{} ($R=1.11$ and $1.02$) and the score cascade ($R=1.38$ and $1.15$) reach both. On LegalBench, where the statutory rule raises Sol by only 1.83 points, \method{} recovers 95\% across all folds at $R=3.22$ [3.00, 3.48] bare ($S=2.87$ [2.66, 3.11] vs.\ the cascade), $R=2.89$ [2.72, 3.09] public API ($S=2.67$ [2.49, 2.86]), and $R=1.70$ [1.62, 1.80] metered ($S=1.11$ [1.05, 1.18] over \mft{}), but misses 98\% and standalone Sol in fold 1 (both bare and public API) where \mft{} reaches $R=1.90$ bare ($1.78$ public API, $1.21$ metered).
At 98\%, \fixed{} ($R=2.41$) and \lft{} ($R=1.92$) also reach the level. At 99\% and 100\%, \method{} misses four and five folds, while \fixed{} ($R=1.71$ and $1.15$) and the score cascade ($R=1.05$ and $1.01$) reach both and \lft{} reaches 99\% ($R=1.52$). Of the five GPT-5.6-Sol pools, only the medical templates were registered before the run, and only for the standalone and 100\% readings at the uncached price. The FinChain and LegalBench protocol says it was written before the calls, but no record of it predates the results. MedCalc-Bench and Exercism have no protocol. We therefore treat every other reading in this subsection as exploratory.

\section{Documents nobody has graded (RQ3)}\label{app:transfer}

This appendix gives the document's probe and the evidence behind RQ3. This evidence supports the main-text claims on new
types of documents: with no graded answer, \method{} gains in five of eight families, and the probe's own share is
reliable over types on the templates, FinChain's development topics and the 27 calculators with notes from published
case reports. Specifically, this share is not reliable on MedCalc-Bench, or on the 27 calculators with the notes that we
wrote. On the two families that we held back last, the share is 0.0 points on Exercism, where the probe check drops the
probe in every fold, and $-$0.7 points on FinChain's new topics, below zero over requests. First, we describe how we write and keep the probe questions. Then, we give the fit of
Eq.~\eqref{eq:testlevel}, the development rounds that fixed the method, and the confirmation on 27 held-back
calculators. Finally, we report the two families that we held back last and the families where the probe does not help.

\subsection{Writing and keeping the probe questions}

For each document, Llama-3.1-70B (FP8, temperature zero) reads only the document and writes short probe questions. Each
probe question has the inputs of the task and its answer. For a calculation, it also writes a program that computes the
answer. Then, Gemma-2-27B reads the document and the names of the inputs, and it writes its own program. We keep a
probe question when the two programs agree, within 1\% for decimals and exactly for integers. For a legal rule, Gemma-2-27B
gives its own label, and we keep the probe question when the two labels agree. For a library update of CodeUpdateArena, the
large model writes a reference solution with three test inputs. We keep the probe question when the reference runs with the
update on at least two inputs and the update changes its result, or the old library fails, on at least one. A
deployment can run the new library, so this check uses no answer of the benchmark. Then, the five models answer every
kept probe question with and without the document, graded by the task's own rule.

A document has probe rates of its own when it has at least three kept probe questions, and a legal rule when it has at
least ten. Otherwise, $\tilde n_s=0$, and the document takes, for each model, the mean probe rates of the training
documents that have their own. On the calculators of MedCalc-Bench and the templates, three rounds of writing yield 562
kept probe questions. On FinChain, we keep 166 of 199, and 19 of 20 topics have probe rates of their own. On LegalBench, we
keep 281 of 359, and no kept probe question copies a test request. On the 27 held-back calculators, we keep 725, and every
calculator has probe rates of its own. On CodeUpdateArena, we keep 598 of 1,003, and 78 of 161 updates have probe rates of
their own. On FinChain's 32 new topics, we keep 267 of 318, and every topic has probe rates of its own. On Exercism, we
keep 96 of 2,095, and 7 of 79 exercises have probe rates of their own. There, the copy rule drops 15 probe questions that
pass every other check.

\subsection{The fit}

We fit Eq.~\eqref{eq:testlevel} for each model on the training rows with the document loaded, with a ridge penalty.
Each row is one graded answer of a request. The rows of a test fold never enter its fit, and the folds group by type
of document. Besides the columns of Eq.~\eqref{eq:testlevel}, the fit has one more column, the margin of $\rho(q,s)$
over the largest similarity to a probe question of any other document. All columns from $\rho$ on are standardized on the
training rows. The probe's gain $\gamma_m(s)$ in the last column uses the probe rates of the row's model. For a document without probe rates of its own, this column takes its training mean. The blend of
Eq.~\eqref{eq:blend} counts $n_{ms}$ on the training rows of the fold.

\paragraph{Graded requests of each new type.} Figure~\ref{fig:transfer_curve}a shows the accept rate on the templates with 0, 10 and 40 graded requests of each new type. For the readings with $k$ graded requests of each new type (Table~\ref{tab:transfer}
and Figure~\ref{fig:transfer_curve}), we move the first $k$ requests of each new type from the type's fold to the next fold. The requests are ordered by the hash of their identifiers, and we move at most half of the type's requests. When the type's fold is
tested, these $k$ requests are in training, with the grades of every (model, load) pair. We do not score the moved
requests, because in the next fold the type's other requests would be in their training. Thus, every scored request of a
new type is read with exactly $k$ graded requests of its type in training, and every design reads the same folds, the
same graded answers and the same budgets. With $k=0$, no request moves. A registered amendment introduced this exclusion
after a review found that the first reading scored the moved requests (Table~\ref{tab:reg_summary}).

\subsection{Development and confirmation}

We fixed the method on four development families, the templates, MedCalc-Bench, FinChain and LegalBench, in two rounds.
For each round, we registered the tests before the round ran. In the first round, we compared two uses of the probe. The
first use is a structured estimate whose help comes from the probe rates, and the second is the blend of
Eq.~\eqref{eq:blend}. The blend passed its tests, and the structured use failed one of them on FinChain. In the second
round, we added the columns of $\rho$ to the probe-level regression. With no graded answer, these columns added 5.0
points on the templates. Three request
components in their place added 0.1 points less, and the probe rates permuted across documents lost 12.4 points against
the true rates. Thus, on the templates, the gain needs each document's own probe. The columns did not help on LegalBench, where we had
expected the largest effect.

For the confirmation, we wrote 953 notes for 27 MedCalc-Bench calculators that no development step had used. The five
models answered them with no document, with the retrieved document and with the calculator's own document, which gives
14,295 graded answers. Before the run, we registered both the blend and the blend with the columns, each with its own
tests. With no graded note of the new calculator, the blend gains 1.2 [$-$0.6, 3.1] points over \mft{}, which is not reliable. The registered reading with the earlier estimate (Appendix~\ref{app:ledger}) found
it reliable. The columns add 2.3 [1.6, 3.1] points to the blend. Over the 27 calculators, the interval of this addition is
[0.4, 4.3]. The structured use of the probe lost 5.9 [4.1, 7.7] points against \mft{} and stays out of the method.
Across the 135 pairs of a model and a calculator, the gain that the probe shows has a Spearman correlation of 0.55 with
the real gain. We wrote the notes ourselves, and every model does better on them than on the notes of MedCalc-Bench,
with and without the document. For example, Llama-3.1-8B answers 33\% of our notes without the document, against 14\%
of MedCalc-Bench's notes. This shared style may also explain why the request features transfer better here than on
the templates.

Per calculator, 16 of the 27 held-back calculators gain over \mft{} with no graded note. The gains range from a
loss of 20.2 points to a gain of 52.8 points, and the interval of the mean over calculators is [$-$1.9, 10.1]. The probe's
own contribution, \method{} minus \noprobe{}, is 1.3 points, with intervals of [$-$0.0, 2.6] over notes
and [$-$1.8, 4.6] over calculators. On these notes, the request features already carry most of the gain. The registered
reading O2 drew its own samples and gives [$-$2.4, 10.0], [$-$0.1, 2.7] and [$-$2.2, 4.8]. Here, we use the type bootstrap of
the other families.

\paragraph{Intervals over types.} Table~\ref{tab:transfer_appendix} counts the types in which \method{} is ahead, and Table~\ref{tab:transfer} marks the
gains that are reliable over types. Here we resample types with all their requests (1,000 draws, the seed of each
family). With no graded answer, the gain over \mft{} has intervals over types of [$-$2.2, 16.2] on the templates,
[$-$3.2, 8.3] on MedCalc-Bench, [$-$0.2, 5.5] on FinChain and [3.4, 16.8] on the 27 held-back calculators with case
reports. With 10 graded requests, these intervals are [6.3, 26.8], [3.2, 12.3], [0.3, 4.1] and [5.4, 16.8]. The probe's own
share with no graded answer is 18.8 [4.2, 35.0] points on the templates, 3.4 [$-$3.0, 10.8] on MedCalc-Bench, 2.0 [0.3,
4.1] on FinChain and 2.3 [0.05, 4.7] on the held-back calculators with case reports. With the notes that we wrote for these
calculators, the gain's intervals were [$-$1.9, 10.1] and [0.3, 11.7], and the share was 1.3 [$-$1.8, 4.6]. On LegalBench, whose seven types are groups of rules, the gain with no
graded answer is $-$0.2 points with an interval over types of [$-$0.9, 0.2], and 1.0 [$-$0.2, 3.0] with 10 graded
requests. However, with just seven types, the interval over types on LegalBench is only rough. The gains with no graded
answer are read over eight budgets. On FinChain, the probe's share is read over nine, since both of its designs reach
the lowest budget.

\paragraph{Does the probe favour the models that wrote and checked it?} Llama-3.1-70B writes the probe questions, and
Gemma-2-27B checks them. Over the pairs of a model and a document in the four earlier calculation families, the probe's gain follows
the real gain at a Spearman correlation of 0.75 for the writer, 0.76 for the checker and 0.52 to 0.56 for each of the
other three models (78 pairs each). The probe overstates the real gain by 3.1 points on average for the other three
models, by 5.1 points for the checker and not at all for the writer ($-$0.7). Thus, the probe ranks documents better for
the two models that made it, but it still follows the real gain for the others. The checker's overstatement is 2.0
points above that of the other three, and the writer's is 3.8 points below. On the two families that we held back last,
the bias differs (Appendix~\ref{app:heldlast}).

\paragraph{The one-time cost of a probe.} For a calculator, Llama-3.1-70B writes 30 probe questions in three prompts, and
Gemma-2-27B writes one checking program for each prompt. Then each model answers each kept probe question with and without
the document. With 27 short kept probe questions and five models, this cost is about 280 generations, paid once when the
document enters the library. For calculations and library updates, the probe questions need no grader, because a program or
the new library has already checked each answer.

\paragraph{Notes from published case reports and held-out calculators.} MedCalc-Bench has three types of notes: synthetic, template, and extracted patient cases from published case reports (PMC-Patients, CC BY-NC-SA 4.0, used inside cross-validation with no note text or fitted model released). Across the 11 calculators with extracted notes (506 in all; HEART and PERC hold 348), scoring only the new notes yields $+$2.5 [$-$0.4, 5.2] over \mft{} (not reliable), $+$4.2 [1.7, 6.8] over \mfb{}, $-$0.6 [$-$1.8, 0.7] over \lft{}, and $-$0.4 [$-$1.6, 0.8] over \lfa{}, while spending 9\% to 12\% above the cheapest window budget on longer notes. Taking up to 60 extracted notes for each of the 27 held-out calculators (1,592 in all), \method{} gains $+$9.5 [7.9, 11.3] over notes ([3.4, 16.8] over calculators; 20 of 27 calculators ahead) with no graded note and $+$10.6 [5.4, 16.8] with 10 graded notes, with probe share $+$2.3 [0.05, 4.7] ($+$1.4 [0.6, 2.3] at $k=10$) and $+$1.7 [$-$0.4, 4.3] over \lft{} ($k=10$). Because realized cost exceeds nominal budgets by up to 14.2\% ($k=0$) / 13.7\% ($k=10$) on longer case reports while \mft{} stays within 1.1\%, matching \mft{}'s curve at equal realized cost gives $+$9.2 [7.5, 11.0] over notes ([2.9, 16.7] over calculators) and probe share $+$2.5 [0.3, 4.9] at $k=0$ ($+$10.3 [4.9, 16.9] and $+$1.6 [0.7, 2.5] at $k=10$). Over five public held-out families pooled at $k=10$, \method{} leads \lft{} by $+$2.0 [1.2, 2.9] ($+$1.6 on FinChain, $+$3.2 on FinChain's 32 topics, $+$2.4 on Exercism; $+$2.1 [$-$0.5, 5.4] MedCalc-Bench; $+$0.6 [$-$0.2, 2.4] LegalBench; no family passes at $k=0$).

\begin{table*}[tb]\centering
\resizebox{\textwidth}{!}{{\footnotesize\setlength{\tabcolsep}{1.8pt}
\begin{tabular}{@{}lrrrrrrrr@{}}
\toprule
 & Graded & \multicolumn{2}{c}{Gain over \mft{}, 95\% interval} & \multicolumn{2}{c}{Accept rate (\%)} & Folds & Types & Largest cost \\
\cmidrule(lr){3-4}\cmidrule(lr){5-6}
Setting & requests each & \noprobe{} & \method{} & \mft{} & \method{} & won & ahead & over budget (\%) \\
\midrule
Medical templates & 0 & \cellcolor{oursabl}$-$12.2 [$-$13.7, $-$10.7] & \cellcolor{oursrow}+6.6 [+5.2, +8.0] & 58.8 & 65.4 & 3/5 & 7/11 & $-$4.1 \\
 & 10 & \cellcolor{oursabl}+14.5 [+12.9, +16.0] & \cellcolor{oursrow}+15.4 [+13.8, +17.0] & 57.8 & 73.3 & 5/5 & 11/11 & $-$5.2 \\
 & 40 & \cellcolor{oursabl}+23.0 [+21.2, +24.7] & \cellcolor{oursrow}+23.6 [+21.9, +25.2] & 51.0 & 74.6 & 5/5 & 11/11 & $-$2.1 \\
MedCalc-Bench & 0 & \cellcolor{oursabl}$-$0.8 [$-$2.0, +0.5] & \cellcolor{oursrow}+2.7 [+1.3, +4.1] & 44.3 & 46.9 & 3/5 & 15/28 & +0.4 \\
 & 10 & \cellcolor{oursabl}+7.2 [+5.7, +8.6] & \cellcolor{oursrow}+7.7 [+6.4, +9.2] & 46.6 & 54.3 & 5/5 & 17/28 & $-$4.7 \\
FinChain & 0 & \cellcolor{oursabl}+0.2 [$-$0.5, +0.8] & \cellcolor{oursrow}+2.4 [+1.6, +3.2] & 79.6 & 82.0 & 4/5 & 11/20 & $-$3.3 \\
 & 10 & \cellcolor{oursabl}+0.8 [+0.1, +1.4] & \cellcolor{oursrow}+2.0 [+1.4, +2.7] & 82.3 & 84.3 & 4/5 & 14/20 & $-$1.7 \\
LegalBench & 0 & \cellcolor{oursabl}+0.2 [$-$0.6, +1.1] & \cellcolor{oursrow}$-$0.2 [$-$1.1, +0.8] & 71.3 & 71.2 & 2/5 & 4/7 & $-$4.5 \\
 & 10 & \cellcolor{oursabl}+1.4 [+0.5, +2.3] & \cellcolor{oursrow}+1.0 [+0.3, +1.7] & 69.7 & 70.7 & 3/5 & 3/7 & $-$11.9 \\
\midrule
27 new calculators, our notes & 0 & \cellcolor{oursabl}+2.2 [+0.2, +4.1] & \cellcolor{oursrow}+3.6 [+1.8, +5.4] & 65.1 & 68.7 & 3/5 & 16/27 & $-$32.7 \\
 & 10 & \cellcolor{oursabl}+6.6 [+4.6, +8.7] & \cellcolor{oursrow}+5.4 [+3.4, +7.2] & 66.1 & 71.5 & 4/5 & 18/27 & $-$42.0 \\
 & 40 & \cellcolor{oursabl}+9.8 [+7.2, +12.4] & \cellcolor{oursrow}+10.8 [+8.4, +13.1] & 65.7 & 76.5 & 5/5 & 20/27 & $-$34.5 \\
27 new calculators, public notes & 0 & \cellcolor{oursabl}+7.2 [+5.5, +9.0] & \cellcolor{oursrow}+9.5 [+7.9, +11.3] & 47.8 & 57.4 & 4/5 & 20/27 & +14.2 \\
 & 10 & \cellcolor{oursabl}+9.1 [+7.4, +11.0] & \cellcolor{oursrow}+10.6 [+9.0, +12.1] & 50.5 & 61.1 & 5/5 & 23/27 & +13.7 \\
\midrule
Exercism & 0 & \cellcolor{oursabl}$-$1.1 [$-$1.7, $-$0.4] & \cellcolor{oursrow}$-$1.1 [$-$1.7, $-$0.4] & 18.5 & 17.4 & 0/5 & 27/79 & $-$11.7 \\
 & 10 & \cellcolor{oursabl}+2.9 [+1.7, +4.1] & \cellcolor{oursrow}+3.0 [+1.8, +4.1] & 23.2 & 26.2 & 4/5 & 31/79 & $-$13.1 \\
FinChain, new topics & 0 & \cellcolor{oursabl}+1.2 [+0.7, +1.7] & \cellcolor{oursrow}+0.6 [+0.0, +1.1] & 79.7 & 80.2 & 3/5 & 18/32 & +1.7 \\
 & 10 & \cellcolor{oursabl}+3.8 [+3.2, +4.5] & \cellcolor{oursrow}+3.7 [+3.1, +4.4] & 81.2 & 84.9 & 5/5 & 20/32 & +1.6 \\
\bottomrule
\end{tabular}}
}
\caption{\textbf{Every reading of the documents nobody has graded.} Gain over \mft{} in accept points, the
mean over the cost window with its 95\% bootstrap interval over requests. Graded requests each: per held-out type,
in training. Folds won and types ahead: the test folds and held-out types in which \method{} is ahead.
Largest cost over budget: the largest realized cost of \method{} over its budget, in percent of the budget. Negative: every
budget held. On the 27 calculators, only the new notes count, and on FinChain's new topics,
only their instances.}\label{tab:transfer_appendix}
\end{table*}

\subsection{Two families held back last}\label{app:heldlast}

After the confirmation, we registered one more test of the probe's own share, on two families that no step of the
probe's development had used. In Exercism, each of the 79 exercises is a type, its document is the exercise's description, and
every question counts. In FinChain, only the 4,423 new instances of 32 unused topics count, and the 20 development
topics stay in training. For Exercism, the writer sees the description and the input keys and types of each property.
Then, Gemma-2-27B writes a second program, which must return the same value. Most Exercism probe questions fail this
check because the two programs disagree (884 cases) or the second program returns no value (422 cases). Thus, 72 of the
79 exercises take the mean probe rates of the training exercises that have their own, which are at most seven.

Our primary prediction was that the probe's own share pooled over the two families with equal weight lies above zero over types with no graded answer. This prediction failed, at $-$0.3 [$-$1.2, 0.4] points. On Exercism, the probe check drops the probe in every fold, so
the share is exactly 0.0 points. On FinChain's new topics, the share is $-$0.7 points, below zero over requests
([$-$1.2, $-$0.2]), and [$-$2.3, 0.9] over types. Before any probe question existed, we also registered
a control in which each type takes the probe of another type of its family. With its own probes and pooled over the two families, \method{} is 0.4 points above this control, with an interval over types of [$-$0.1, 1.0]. On Exercism, this lead
is exactly 0.0 points, and on FinChain's new topics, 0.9 [0.4, 1.4] points over requests. Thus, on FinChain's new topics,
the probes carry some information, but less than the blend with them costs. This control also failed its bar. With no graded
answer, the gain of \method{} over \mft{} is 0.6 [0.003, 1.1] points over requests on FinChain's new topics,
[$-$1.3, 2.2] over topics. On Exercism, this gain equals the gain of \noprobe{}, $-$1.1 [$-$1.7, $-$0.4] over requests and [$-$2.4, 0.2]
over exercises. With 10 graded requests of each new type, the
gain is 3.0 points on Exercism and 3.7 points on FinChain's new topics, with intervals over types of [1.0, 4.9] and [1.8, 5.7]. There, the probe's share is 0.1 points on Exercism and $-$0.1 points on FinChain's new topics.

On the two families held back last, the probe overstates what the document adds. On the seven Exercism exercises with
their own rates (35 pairs of a model and an exercise), the probe overstates the help of the description by 13.2 points
for the writer and 11.6 points for the checker, but not for the other three models ($-$0.1). The 72 exercises without
their own rates take the mean of these
rates. On FinChain's new topics, the probe overstates the sheet's help by 3.0 to 3.6 points for the writer, the checker
and the other three alike. For example, the sheet lowers Mistral-7B from 37.6\% to 24.3\% correct, a loss of 12.7
points per topic on average, and the probe shows a loss of only 8.1 points per topic. The probe's gain follows the real gain at a Spearman correlation of 0.395 on
Exercism (35 pairs) and 0.386 on FinChain's new topics (160 pairs), below the registered bar of 0.4. Pooled with the
27 calculators over three families, the probe's share is 0.2 [$-$1.0, 1.5] points. On Exercism's 59 exercises of
the full run alone, the gain with no graded answer is $-$1.2 [$-$1.9, $-$0.6] points. In the main comparison, the
folds of Exercism group questions, so every exercise appears in training, and there we gain 3.5 points over \mft{}. Tables~\ref{tab:transfer}
and~\ref{tab:transfer_appendix} give both families. Their intervals over types use the draws of this registration.

\subsection{Where the probe does not help}\label{app:probenohelp}

On LegalBench, the document is a rule whose answer is a label. There, the probe follows the rule's real gain poorly, with a Spearman correlation of 0.21 over 40 pairs of a model and a rule against 0.55 to 0.74 for the calculations. With no
graded answer, \method{} ties \mft{}, at $-$0.2 [$-$1.1, 0.8] points. With ten graded
requests, it is ahead by 1.0 [0.3, 1.7] points (Table~\ref{tab:transfer_appendix}). On CodeUpdateArena, the tasks of the 54 functions are held out by
function. With no graded answer of the held-out function, \method{} is at $+$0.4 [$-$2.2, 3.1] points against \mft{}, and \noprobe{} at $+$1.4 [$-$1.1, 3.8]. The probe follows the real gain of a note at a
Spearman correlation of 0.23 over 390 pairs of a model and an update. Thus, this correlation failed its registered bar
of 0.4. Here, the note
helps every model, by 1.7 to 15.5 points, and Llama-3.1-70B stays the best model with and without it. The retriever
also puts the task's own note first for only 4\% of the tasks, because the updates of one function share most of their
note. In these readings, the realized cost never exceeds the budget.

The realized cost exceeds the budget in three places: by 0.4\% of the budget on MedCalc-Bench with no graded answer,
by up to 14.2\% on the 27 calculators with notes from published case reports (above), and by up to
1.7\% on FinChain's new topics. There, \noprobe{} exceeds the budget by up to 1.6\%, and \mft{} by 1.7\% with 10 graded requests. Every other reading of \method{} stays within its budget.

\section{Multi-step agent workflows (RQ4)}\label{app:multiagent}

\begin{figure*}[tbp]\centering
\includegraphics[width=\textwidth]{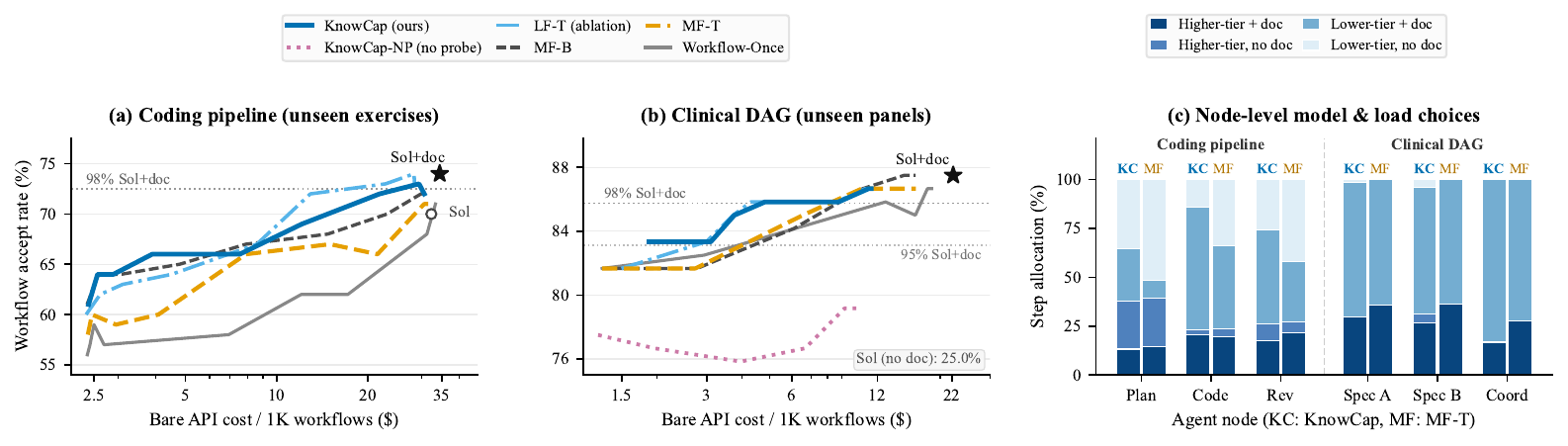}
\caption{\textbf{Per-step joint routing and zero-shot probes recover frontier multi-agent quality at lower cost across sequential coding and parallel clinical topologies.} \textbf{(a)}~Sequential coding accept rate (\%) vs.\ bare API cost per 1,000 workflows (log scale, unseen exercises; dotted: 98\% of All-Sol+Doc). \textbf{(b)}~Parallel clinical consult DAG accept rate vs.\ bare cost (unseen panels), where zero-shot probes lift \method{} (+7.6 points) over \noprobe{}. \textbf{(c)}~Node-level model and loading allocation across coding roles and clinical DAG nodes.}\label{fig:multiagent}
\end{figure*}

This appendix details the 220 chained three-agent workflows behind RQ4 in Section~\ref{sec:results_multiagent} across two complementary topologies (Figure~\ref{fig:multiagent} and Table~\ref{tab:multiagent}): a sequential software-engineering pipeline ($N=100$) testing role-dependent capability-context shifts across chained steps, and a parallel fan-out/fan-in clinical consult DAG ($N=120$) testing conjunctive synthesis under unseen institutional protocols, operating end to end without combinatorial $O((2M)^K)$ trajectory retraining.

\paragraph{1. Sequential coding pipeline ($N=100$).} Each workflow solves a Python specification task from clean Exercism exercises organized as three sequential steps chained by the harness, with each agent answering in one call of a commercial agent CLI in its read-only ask mode: (1) a \textbf{Planner} reading the brief plus one smoke example; (2) a \textbf{Coder} writing an executable module from the brief and upstream plan; and (3) a \textbf{Reviewer} auditing both to emit the final module. At every step $r\in\{0,1,2\}$, the frozen E5+BGE retriever queries a 466-document library (124 clean specifications and 342 public \texttt{SKILL.md} skills; 70/100 exact top-1 hits at step 0), across Claude Haiku 5.5, GPT-5.6-Luna, Composer 2.5, and GPT-5.6-Sol. Calibration covers 2,400 $(m_r,\ell_r)$ step arms (four timeouts, 0.17\%), 63 retrieved documents receive three verification probes each, and grading executes deterministically inside an isolated Python subprocess over held-out unit tests. In each fold, \method{} fits a logistic step router per model on eight principal components of the step request, the role and whether the upstream step loaded a document. It then fits a head with the eight inputs of Appendix~\ref{app:pretrained} on the training-fold calibration steps, and the $\kappa=10$ residual of Eq.~\eqref{eq:docterm}. Inner cross-validation drops the five probe inputs in all five coding folds, so the coding head has three inputs. Ask mode lets an agent read and search files. The rollout calls ran under \texttt{sandbox-exec} with workspace permission denies and a prompt guard, which block these tools. The calibration and probe calls ran without the sandbox and the denies. The rollouts reuse a cached calibration answer when the prompt is the same. This holds for every planner step and for some coder and reviewer steps, so part of every coding workflow ran in the mode that allows these tools. We did not check whether those answers used a tool.

\paragraph{2. Parallel clinical consult DAG ($N=120$).} Here two independent upstream specialists (\textbf{Specialist A} and \textbf{Specialist B}) compute quantitative clinical scores in parallel from composite admission sub-charts across 24 verified MedCalc-Bench calculators, while a downstream \textbf{Clinical Coordinator} queries synthetic institutional synthesis protocols to combine both specialist outputs into a numeric composite index and a four-tier inpatient disposition. We pair the 24 calculators into 12 completely disjoint panels (10 admissions per panel, 120 DAGs) spanning six multi-factor piecewise protocols, three linear weighted protocols, and three baseline consensus rules paired with specialty override distractors. We author the nine adult synthesis protocols and 27 subpopulation override distractors from composite clinical risk structures (pediatric, transplant, or chronic dialysis criteria inapplicable to general adult admissions) so that coordinator rules cannot be solved from pretrained weights alone (25.0\%--25.8\% unaugmented accuracy by construction), alongside the 55 MedCalc calculator guides in a 91-document library (top-1 BGE hits reach 120/120 and 114/120 on specialists, 86/90 adult protocols on piecewise/linear panels, and 30/30 distractors on consensus panels). Each agent executes as a single tool-free call under kernel \texttt{sandbox-exec} isolation and workspace permission denies, avoiding Anthropic clinical safety-filter blocks (Appendix~\ref{app:costlargest}) and local workspace reads across GPT-5.6-Luna, Gemini-3.8-Flash, GPT-5.6-Terra, and GPT-5.6-Sol. Calibration spans 2,880 arms (zero errors after transient API retries) with 40 probed documents and strict conjunctive grading requiring both specialist answers and the coordinator index/disposition to pass. All bare API costs count tokens with \texttt{o200k\_base}. \method{} fits the same estimate as on coding, and inner cross-validation keeps the probe inputs in all five clinical folds. \pretrained{} instead uses the head of Appendix~\ref{app:pretrained}, refitted without MedCalc-Bench and the medical templates for the clinical DAG, and without Exercism for the coding pipeline, where it still trains on the NovelAPIBench coding tasks.

\begin{table*}[tbp]\centering
{\scriptsize\setlength{\tabcolsep}{3pt}
\resizebox{\textwidth}{!}{%
\begin{tabular}{@{}lrrrrrrrrrr@{}}
\toprule
 & & \multicolumn{3}{c}{100\% of All-Sol+Doc} & \multicolumn{3}{c}{98\% of All-Sol+Doc} & \multicolumn{3}{c}{95\% of All-Sol+Doc} \\
\cmidrule(lr){3-5}\cmidrule(lr){6-8}\cmidrule(l){9-11}
Design & Accept (\%) & $R$, training folds & Reach (\%) & $R$, pooled test & $R$, training folds & Reach (\%) & $R$, pooled test & $R$, training folds & Reach (\%) & $R$, pooled test \\
\midrule
\multicolumn{11}{@{}l}{\emph{Coding pipeline, unseen exercises (100 workflows)}} \\
\method{} & 67.4 & miss & 24 & miss\,{\scriptsize(44)} & 1.26$^{\dagger}$\,{\scriptsize[1.17, 6.05]} & 28 & 1.17\,{\scriptsize(58)} & 1.57$^{\dagger}$\,{\scriptsize[1.22, 12.70]} & 36 & 1.58\,{\scriptsize(80)} \\
\mft{} & 64.2 & miss & 7 & miss\,{\scriptsize(14)} & miss & 12 & miss\,{\scriptsize(28)} & 1.12$^{\dagger}$\,{\scriptsize[1.07, 4.42]} & 31 & 1.13\,{\scriptsize(67)} \\
\mfb{} & 67.0 & miss & 23 & miss\,{\scriptsize(32)} & miss & 29 & miss\,{\scriptsize(44)} & 1.28$^{\dagger}$\,{\scriptsize[1.12, 9.09]} & 41 & 1.15\,{\scriptsize(72)} \\
\lft{} & 67.6 & miss & 11 & 1.22\,{\scriptsize(65)} & miss & 28 & 1.51\,{\scriptsize(87)} & 2.16\,{\scriptsize[1.64, 4.47]} & 62 & 2.67\,{\scriptsize(100)} \\
\mname{WF-Once} & 61.1 & miss & 3 & miss\,{\scriptsize(14)} & miss & 9 & miss\,{\scriptsize(29)} & 1.03$^{\dagger}$\,{\scriptsize[1.00, 1.46]} & 32 & 1.03\,{\scriptsize(66)} \\
\midrule
\multicolumn{11}{@{}l}{\emph{Coding pipeline, warm sibling tasks (100 workflows)}} \\
\method{} & 68.3 & miss & 2 & miss\,{\scriptsize(11)} & miss & 2 & miss\,{\scriptsize(21)} & miss & 6 & miss\,{\scriptsize(52)} \\
\mft{} & 65.0 & miss & 6 & miss\,{\scriptsize(21)} & miss & 10 & miss\,{\scriptsize(34)} & miss & 18 & 1.10\,{\scriptsize(63)} \\
\mfb{} & 67.2 & miss & 5 & miss\,{\scriptsize(32)} & miss & 8 & miss\,{\scriptsize(44)} & miss & 22 & 1.21\,{\scriptsize(73)} \\
\lft{} & 68.3 & miss & 0 & miss\,{\scriptsize(20)} & miss & 2 & miss\,{\scriptsize(37)} & miss & 10 & 2.21\,{\scriptsize(76)} \\
\mname{WF-Once} & 63.0 & miss & 7 & miss\,{\scriptsize(21)} & miss & 12 & miss\,{\scriptsize(33)} & miss & 28 & 1.05\,{\scriptsize(61)} \\
\midrule
\multicolumn{11}{@{}l}{\emph{Clinical DAG, unseen panels (120 workflows)}} \\
\method{} & 85.5 & miss & 1 & miss\,{\scriptsize(35)} & 2.79\,{\scriptsize[1.99, 11.47]} & 47 & 4.62\,{\scriptsize(87)} & 10.07\,{\scriptsize[3.27, 15.56]} & 72 & 11.85\,{\scriptsize(100)} \\
\mft{} & 84.3 & miss & 18 & miss\,{\scriptsize(61)} & 2.10\,{\scriptsize[1.56, 7.71]} & 50 & 2.10\,{\scriptsize(100)} & miss & 46 & 3.40\,{\scriptsize(100)} \\
\mfb{} & 84.4 & miss & 26 & 1.49\,{\scriptsize(100)} & 2.08\,{\scriptsize[1.50, 5.88]} & 61 & 2.08\,{\scriptsize(100)} & miss & 40 & 3.65\,{\scriptsize(100)} \\
\lft{} & 85.3 & miss & 0 & miss\,{\scriptsize(35)} & 2.86\,{\scriptsize[2.05, 13.40]} & 42 & 5.18\,{\scriptsize(87)} & miss & 45 & 7.45\,{\scriptsize(100)} \\
\mname{WF-Once} & 84.0 & miss & 8 & miss\,{\scriptsize(38)} & 1.43\,{\scriptsize[1.15, 17.20]} & 36 & 1.73\,{\scriptsize(92)} & miss & 41 & 3.61\,{\scriptsize(100)} \\
\midrule
\multicolumn{11}{@{}l}{\emph{Clinical DAG, warm sibling cases (120 workflows)}} \\
\method{} & 83.6 & miss & 1 & miss\,{\scriptsize(5)} & miss & 19 & miss\,{\scriptsize(40)} & miss & 38 & 12.11\,{\scriptsize(87)} \\
\mft{} & 83.4 & miss & 1 & miss\,{\scriptsize(9)} & 1.50$^{\dagger}$\,{\scriptsize[1.39, 16.63]} & 41 & 1.51\,{\scriptsize(63)} & miss & 46 & 2.45\,{\scriptsize(99)} \\
\mfb{} & 82.9 & miss & 0 & miss\,{\scriptsize(3)} & miss & 26 & miss\,{\scriptsize(39)} & miss & 34 & 2.52\,{\scriptsize(92)} \\
\lft{} & 84.4 & miss & 1 & miss\,{\scriptsize(18)} & miss & 21 & 5.34\,{\scriptsize(70)} & 12.64\,{\scriptsize[7.01, 17.47]} & 72 & 12.00\,{\scriptsize(98)} \\
\mname{WF-Once} & 82.6 & miss & 1 & miss\,{\scriptsize(3)} & miss & 24 & miss\,{\scriptsize(40)} & miss & 32 & 1.90\,{\scriptsize(92)} \\
\bottomrule
\end{tabular}}
}

\caption{\textbf{Chained three-agent workflows across coding pipelines ($N=100$) and clinical consult DAGs ($N=120$).} Accept is the mean accept rate over nine budgets. In each outer fold, a design runs at the cheapest budget whose accept rate on the other four folds reaches 100\%, 98\%, or 95\% of All-Sol+Doc (\$34.46 coding and \$22.23 clinical per 1,000 workflows, bare), falling back to the largest configured budget when no budget reaches it ($^\dagger$ marks readings where at least one fold used this top-budget fallback). A design reaches the level when its pooled held-out accept rate meets the target, and $R$ is All-Sol+Doc bare cost over the design's bare cost. Reach is the share of 1,000 cluster-bootstrap draws (resampling exercises or panels) in which the design reaches the level, with 95\% CIs over reaching draws. The pooled-test $R$ selects the budget on pooled test outcomes instead, with its reach share in parentheses.}\label{tab:multiagent}
\end{table*}

\paragraph{Findings across topologies.} On sequential coding (Table~\ref{tab:multiagent}, top), general Python specification patterns already live partially in model weights, so inner CV drops the five probe features in all five folds (+1.78 pts ahead of forced probes); however, capability-context tradeoffs shift sharply across planner, coder, and reviewer roles ($\Gamma_{\text{MF-T}}=3.49$, $\Gamma_{\text{MF-B}}=0.59$, $\Gamma_{\text{LF-T}}=2.91$ points vs.\ All-Sol+Doc 74.0\% at \$34.46 bare and standalone Sol 70.0\% at \$32.34 bare, Haiku 5.5 59.0\%--66.0\%, Luna 5.6 56.0\%--64.0\%). On unseen exercises, \method{} switches models on 14.8\% of steps relative to \mft{}, reaches 67.4\% (0 errors), significantly beats single-decision \mname{WF-Once} (+6.33 pts; workflow CI [1.78, 11.33], cluster CI [0.44, 12.33]), leads \mft{} (+3.22 pts; [$-$0.34, 7.56], cluster [$-$0.78, 7.67]) and \mfb{} (+0.44 pts; [$-$1.11, 2.11]) numerically, and ties \lft{} (67.6\%, $-$0.11 pts). Under training-fold budget selection with top-budget fallback, \method{} is the only design to reach 98\% of Sol+doc (73.0\% vs.\ 72.52\% target) at $1.26\times^\dagger$ [1.17, 6.05] lower bare cost (1.33$\times$ metered, 28\% of exercise resamples; one training fold falls back to the top grid budget, whereas \mft{}, \mfb{}, \lft{}, and \mname{WF-Once} all miss at 71.0\%--72.0\%). At 95\%, all five designs clear the 70.3\% target (\lft{} 2.16$\times$ [1.64, 4.47] in 62\% of draws; \method{} $1.57\times^\dagger$ [1.22, 12.70] in 36\%; \mfb{} $1.28\times^\dagger$; \mft{} $1.12\times^\dagger$; \mname{WF-Once} $1.03\times^\dagger$); under pooled-test selection, \method{} gives 1.17$\times$ and \lft{} 1.51$\times$ at 98\%. On warm sibling tickets ($\Gamma_{\text{MF-T}}=3.58$, $\Gamma_{\text{LF-T}}=2.89$), \method{} (68.3\%, 0 errors, tying \lft{}, 19.0\% switches) significantly beats \mname{WF-Once} (+5.33 pts, workflow [1.00, 10.33], cluster [0.89, 10.56]), while no design reaches 95\% of Sol+doc at training-fold budgets.

The parallel clinical consult DAG (Table~\ref{tab:multiagent}, bottom) tests the complementary cold-start regime: withholding documents collapses all four models to 25.0\%--25.8\% by construction because the authored coordinator protocols do not live in weights and only consensus panels pass without rules, whereas loading documents lifts end-to-end compliance across every tier (Luna+doc 81.7\% at \$1.28 bare vs.\ Sol+doc 87.5\% at \$22.23 bare; $\Gamma_{\text{MF-T}}=1.92$, $\Gamma_{\text{MF-B}}=1.10$, $\Gamma_{\text{LF-T}}=0.62$ unseen; $0.83$ warm). With each step reading single tool-free calls in isolation, inner CV retains the zero-shot probe features in all five folds, driving statistically significant cold-start lifts for \method{} (85.5\%, 0 errors, 42.1\% model switches vs.\ \mft{}) over \noprobe{} (+7.59 pts; workflow [3.61, 12.31], cluster [1.39, 15.28]) and zero-shot \pretrained{} (+3.61 pts; [0.74, 7.13]), while numerically leading \mft{} (+1.20 pts, [$-$0.46, 2.87]), \mfb{} (+1.02), \lft{} (+0.19), and \mname{WF-Once} (+1.48). Under training-fold budgets, \method{} reaches 98\% of Sol+doc (85.83\% vs.\ 85.75\% target, zero workflows to spare) at 2.79$\times$ [1.99, 11.47] lower bare cost (3.46$\times$ metered, 47\% of panel resamples), 1.33$\times$ cheaper than \mft{} (2.10$\times$ [1.56, 7.71], 50\% reach; \lft{} 2.86$\times$ [2.05, 13.40], 42\%; \mfb{} 2.08$\times$, 61\%; \mname{WF-Once} 1.43$\times$, 36\%), and stands as the only design reaching 95\% (83.33\% vs.\ 83.12\%, 10.07$\times$ [3.27, 15.56], 72\% reach). Pooled-test selection gives \method{} 4.62$\times$ at 98\% and 11.85$\times$ at 95\% (\mfb{} 1.49$\times$ at 100\%). On warm sibling cases (\lft{} 84.4\% vs.\ \method{} 83.6\%), \method{} misses 98\% and 95\% at training-fold budgets while \mft{} reaches 98\% at $1.50\times^\dagger$ [1.39, 16.63] (41\% reach, three top-budget fallback folds) and \lft{} reaches 95\% at 12.64$\times$ [7.01, 17.47] (72\% reach).

\section{Where the gain appears, and the reasoning budget (RQ5)}\label{app:where}

This appendix gives the evidence behind RQ5. It supports the main-text claim that the shortfall predicted on the
training folds tells where the joint decision gains. First, we compare the predicted shortfall with the measured gains,
and we show the learning curves. Then, we let the decision
choose the reasoning budget in place of the load.

\subsection{Predicted shortfall and learning curves}

\paragraph{The predicted shortfall.}
The measured gain follows the shortfall predicted from the training folds.
For each two-step design, we compute the shortfall of Definition~\ref{def:shortfall} at the largest value $v$ of the grid, using only the training folds.
In place of exact acceptance probabilities, we use held-out predictions of the direct estimate.
To express the shortfall in accept points, we divide by $v$.

\begin{figure}[tbp]\centering
\includegraphics[width=\columnwidth]{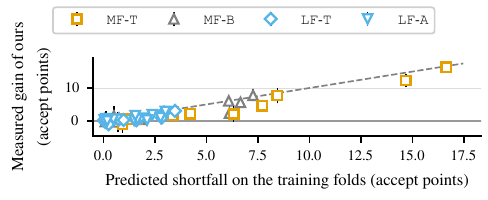}
\caption{\textbf{The measured gain rises with the shortfall predicted on the training folds.} One point per setting and two-step design, at the top budget. Light blue: our ablations. Bars: $\pm$ one standard deviation over five test folds. Dashed: gain equal to prediction.}\label{fig:shortfall}
\end{figure}

Across the 48 points, the rank correlation between the predicted shortfall and the measured gain is 0.86.
For \mft{}, we predict 16.6 points on the templates and measure +16.3.
On MedCalc-Bench, we predict 14.7 points and measure +12.3.
In coding skills, we predict 8.4 points and measure +7.7 at the top budget, compared with +2.3 over the full cost window (smallest at the lower middle budgets where the strongest commercial models are unaffordable).
Where the prediction is below one point, the measured loss stays within 1.0 points.
The prediction is too high on FinChain (4.2 against +2.2) and Exercism (7.7 against +4.7).
The largest miss is NovelAPIBench, with 2.1 points measured against a prediction of 6.3.
Both axes rest on the direct estimate's held-out predictions.
Thus, the comparison also checks how well calibrated the estimate is.
Figure~\ref{fig:shortfall} compares the prediction with our measured gain at the top budget of the window, where every pair is affordable.

\begin{figure*}[tbp]\centering
\includegraphics[width=\textwidth]{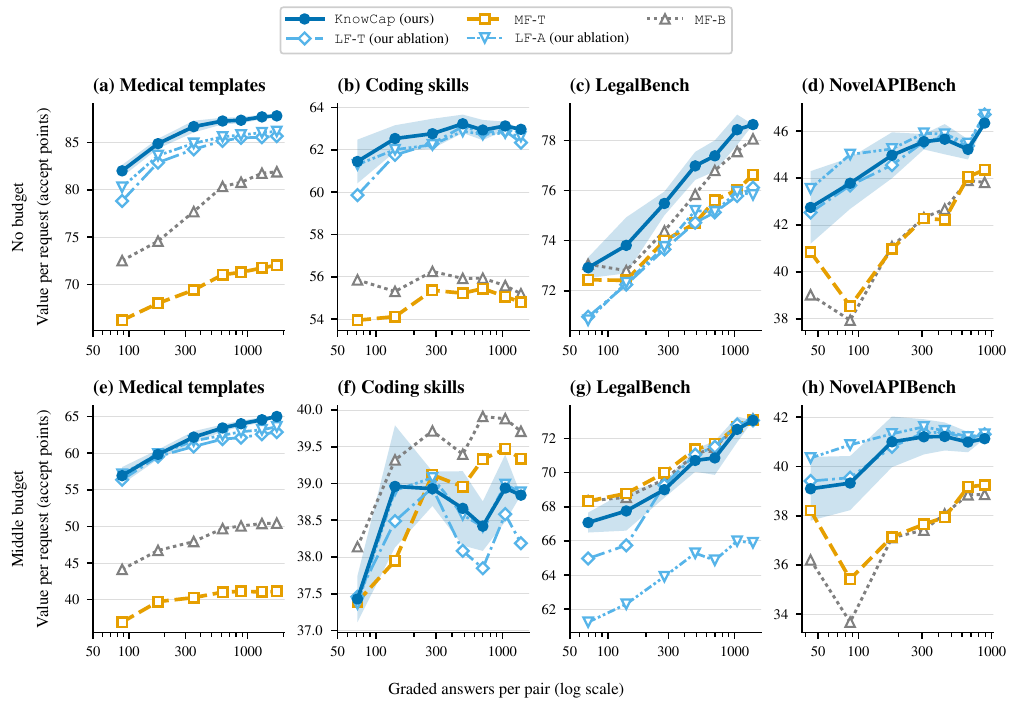}
\caption{\textbf{Where model first has a shortfall, more graded answers do not remove it.} Value per request,
$100\,(\text{accept}-\text{cost}/v)$, against the graded answers per pair. The top row uses the largest value $v$ of the
grid. The bottom row uses the value $v$ at which the joint decision spends the middle budget of the window. At each
point, we fit the direct estimate on a share of the training requests and decide on the same test folds. The band is one
standard deviation of ours over five random shares.}\label{fig:learning}
\end{figure*}

\paragraph{The learning curves.}
Where we predict a large shortfall, model first remains below the joint decision at every training size.
On the templates, the joint decision rises from 82.0 to 87.8 value points between 88 and 1,760 graded answers per pair.
Over the same range, \mft{} rises from 66.2 to 72.0.
With a predicted shortfall of 2.9 points there, \lft{} stays 1.9 to 3.2 points below the joint decision at every size.
In contrast, model first ends closer where its predicted shortfall is smaller, as on LegalBench (0.6 to 2.0 points at the end).
With few graded answers, the joint decision can trail because it estimates more chances.
To examine Theorem~\ref{thm:consistency}, we fit the direct estimate on a growing share of the training requests.
We measure value per request, $100\,(\text{accept}-\text{cost}/v)$ in value points, at a fixed value $v$.
Figure~\ref{fig:learning} gives these learning curves.

\subsection{The reasoning budget}\label{app:thinking}

This subsection gives the test of RQ5 on the reasoning budget. With
thinking off or on in place of the load, this test supports two claims. First, no two-step design is reliably ahead of
\method{} over the cost window. Second, the shortfall predicted on the training folds ranks the measured gains. Before
any model answered, we registered the designs, the readings and three predictions (O6 in Table~\ref{tab:reg_summary}).

\paragraph{Setup.} A pair is now a model and a reasoning budget, thinking off or on. Five Qwen3
models~\citep{qwen3}, with 1.7B, 4B, 8B, 14B and 32B parameters, answer every request twice through the switch for
thinking in their chat template. With thinking off, decoding is greedy, with the answer limit of the main runs. With
thinking on, we use the sampling of the model card (temperature 0.6, top-p 0.95, top-k 20, seed 0). In each reply, we
grade the text after the thinking with the setting's own rule. When the thinking does not end within the limit, we do
not accept the reply. The registration capped the thinking at 4,096 tokens, but the code gives the thinking and the
answer one shared limit of 5,120 new tokens. Before any model answered, we fixed this limit in the code. Each setting
holds 800 requests drawn with a fixed seed from
MedCalc-Bench, FinChain, LegalBench and PopQA, with the prompts of the main runs and no document. The cost is the
estimated GPU time from the tokens, priced at the batch price as for the open models of the main text. The direct estimate reads 32
components of the request embedding.

\paragraph{Designs.} With no document, there is no retrieval score, and its slot holds a constant. Thus, a design with
one threshold serves to every request the one budget that the training folds favour, i.e., thinking off or on. Model first (\mname{MF}) takes the model with the best estimated value without thinking. Then, \mfn{} keeps thinking off, \mfa{} turns thinking on, \mft{} applies one budget, and \mfb{} takes the best budget for the model, by comparing the model's two budgets. Budget first (\mname{BF}) fixes the budget for every request and then picks the model. \bft{} applies one budget, and \bfa{} always thinks. In our first reading, the threshold had
no candidate below the constant score, so a design with one threshold could never think. We found this problem in the
evidence check before the
paper used the result, and we report only the corrected reading here.

\begin{table*}[tb]\centering
{\footnotesize\setlength{\tabcolsep}{4pt}
\begin{tabular}{@{}lrrrrrrrr}
\toprule
 & & \multicolumn{4}{c}{\itshape Model first} & \multicolumn{2}{c}{\itshape Budget first, our ablations} & \\
\cmidrule(lr){3-6}\cmidrule(lr){7-8}
Setting & \multicolumn{1}{c}{\begin{tabular}[b]{@{}c@{}}\fixed{}\\{\scriptsize one choice}\end{tabular}} & \multicolumn{1}{c}{\begin{tabular}[b]{@{}c@{}}\mfn{}\\{\scriptsize thinking off}\end{tabular}} & \multicolumn{1}{c}{\begin{tabular}[b]{@{}c@{}}\mfa{}\\{\scriptsize thinking on}\end{tabular}} & \multicolumn{1}{c}{\begin{tabular}[b]{@{}c@{}}\mft{}\\{\scriptsize one budget}\end{tabular}} & \multicolumn{1}{c}{\begin{tabular}[b]{@{}c@{}}\mfb{}\\{\scriptsize best budget}\end{tabular}} & \multicolumn{1}{c}{\begin{tabular}[b]{@{}c@{}}\bft{}\\{\scriptsize one budget}\end{tabular}} & \multicolumn{1}{c}{\begin{tabular}[b]{@{}c@{}}\bfa{}\\{\scriptsize always thinks}\end{tabular}} & \multicolumn{1}{c}{\begin{tabular}[b]{@{}c@{}}\method{}\\{\scriptsize \phantom{x}}\end{tabular}} \\
\midrule
MedCalc-Bench & 29.6{\scriptsize$\pm$1.8} & 34.8{\scriptsize$\pm$1.7} & 31.9{\scriptsize$\pm$1.8} & 36.4{\scriptsize$\pm$2.3} & 36.9{\scriptsize$\pm$2.0} & \cellcolor{oursabl}37.4{\scriptsize$\pm$2.8} & \cellcolor{oursabl}36.9{\scriptsize$\pm$2.9} & \cellcolor{oursrow}\textbf{38.2}{\scriptsize$\pm$2.9} \\
FinChain & 84.4{\scriptsize$\pm$4.5} & 85.1{\scriptsize$\pm$4.0} & 50.9{\scriptsize$\pm$4.0} & 85.1{\scriptsize$\pm$4.0} & 85.1{\scriptsize$\pm$3.8} & \cellcolor{oursabl}85.1{\scriptsize$\pm$4.0} & \cellcolor{oursabl}54.3{\scriptsize$\pm$3.6} & \cellcolor{oursrow}\textbf{85.5}{\scriptsize$\pm$3.9} \\
LegalBench & 80.4{\scriptsize$\pm$0.9} & 66.0{\scriptsize$\pm$3.6} & 77.9{\scriptsize$\pm$2.1} & 79.6{\scriptsize$\pm$1.7} & 78.8{\scriptsize$\pm$3.7} & \cellcolor{oursabl}82.5{\scriptsize$\pm$1.4} & \cellcolor{oursabl}81.6{\scriptsize$\pm$1.5} & \cellcolor{oursrow}\textbf{83.2}{\scriptsize$\pm$1.2} \\
PopQA & 17.0{\scriptsize$\pm$2.8} & 17.1{\scriptsize$\pm$2.7} & 16.7{\scriptsize$\pm$2.7} & 17.9{\scriptsize$\pm$2.7} & 17.8{\scriptsize$\pm$2.7} & \cellcolor{oursabl}17.9{\scriptsize$\pm$2.6} & \cellcolor{oursabl}16.8{\scriptsize$\pm$2.8} & \cellcolor{oursrow}\textbf{18.4}{\scriptsize$\pm$3.2} \\
\midrule
Mean & 52.8 & 50.8 & 44.3 & 54.8 & 54.6 & \cellcolor{oursabl}55.7 & \cellcolor{oursabl}47.4 & \cellcolor{oursrow}\textbf{56.3} \\
\bottomrule
\end{tabular}}

\caption{\textbf{Over the cost window, neither model first nor our budget-first ablations are reliably ahead of \method{} when it chooses whether each
model thinks.} Five Qwen3 models with thinking off or on, and no document. Mean accept rate (\%) over the cost window,
with its standard deviation over the five test folds. Bold: best. The \mname{MF} designs take the model with the best estimated value without thinking. The \mname{BF} designs, our ablations, fix one budget for every request and then pick the model by our estimate. Shading as in Table~\ref{tab:headline}.}\label{tab:budget}
\end{table*}

\begin{table*}[tb]\centering
{\footnotesize\setlength{\tabcolsep}{4pt}
\begin{tabular}{@{}lccccc@{}}
\toprule
Setting & Qwen3-1.7B & Qwen3-4B & Qwen3-8B & Qwen3-14B & Qwen3-32B \\
\midrule
MedCalc-Bench & 7.3 / 15.9 (100) & 14.8 / 22.9 (111) & 18.8 / 31.0 (46) & 31.3 / 40.3 (6) & 39.8 / 50.8 (23) \\
FinChain & 67.1 / 45.9 (311) & 73.0 / 48.4 (345) & 70.5 / 12.4 (461) & 84.4 / 60.8 (279) & 84.0 / 50.3 (272) \\
LegalBench & 44.5 / 54.5 (0) & 59.5 / 90.9 (0) & 67.0 / 94.0 (0) & 61.8 / 94.9 (0) & 66.3 / 93.9 (0) \\
PopQA & 12.4 / 11.5 (0) & 13.4 / 16.3 (2) & 16.3 / 18.8 (4) & 17.8 / 20.8 (0) & 17.3 / 20.8 (3) \\
\bottomrule
\end{tabular}}

\caption{\textbf{Thinking helps every model on MedCalc-Bench and LegalBench, and lowers every model on FinChain.}
Accept rate (\%) of each Qwen3 model with thinking off / on, over the 800 requests of each setting. In brackets: the
replies with thinking on whose thinking does not end within the limit of 5,120 tokens. They count as not accepted.}\label{tab:budget_accept}
\end{table*}

\paragraph{Accept rates.} In Table~\ref{tab:budget_accept}, thinking raises every model by 8.1 to 12.3 points on
MedCalc-Bench. On LegalBench, thinking raises Qwen3-1.7B by 10.0 points and the other four models by 27.0 to 33.1
points. Thus, with thinking, Qwen3-4B (90.9\%) is above every model without thinking (at most 67.0\%). On FinChain,
thinking lowers every model by 21.3 to 58.1 points. For four of the five models, this drop is mainly because 272 to 345
of the 800 thinking replies do not end within the limit. For Qwen3-8B, 461 replies do not end, and many of the others give the
value only in a box (see the grading on FinChain below). On PopQA, thinking changes the accept rate by $-$0.9 to 3.5 points.

\paragraph{Gains.} In Table~\ref{tab:budget}, \method{} has the best mean accept rate, 56.3\% against 55.7\% for \bft{}. Table~\ref{tab:budget_gains} gives each gain with its 95\% paired interval over requests. Over
the cost window, no interval lies below zero. All four \mname{MF} designs fall behind on MedCalc-Bench and LegalBench. \mfn{} loses 3.4 and 17.2 points, \mfa{} 6.3 and 5.3 points, \mft{} 1.9 and 3.5 points, and \mfb{} 1.3 and 4.4 points. \mfb{} also falls behind on FinChain, by 0.4 points. \bfa{} falls behind on FinChain by 31.2 points, on LegalBench by 1.6 points and on PopQA by 1.6 points. \bft{} ties in every setting. At the top budget, the cost
of Qwen3-32B with thinking on, \bft{} and \bfa{} are ahead on MedCalc-Bench by 2.1 [0.5, 3.8] points. There, thinking raises every model by 8.1 to 12.3 points, so a design that always thinks gives up
little.

\begin{table*}[tb]\centering
{\footnotesize\setlength{\tabcolsep}{3pt}
\begin{tabular}{@{}lrrrr@{}}
\toprule
Design & MedCalc-Bench & FinChain & LegalBench & PopQA \\
\midrule
\multicolumn{5}{@{}l}{\itshape Mean over the cost window} \\
\fixed{} & +8.6 [+6.7, +10.5] & (+1.1 [$-$0.6, +3.0]) & +2.8 [+1.7, +4.0] & +1.4 [+0.2, +2.5] \\
\mfn{} & +3.4 [+1.7, +5.2] & (+0.4 [$-$0.2, +1.0]) & +17.2 [+14.8, +19.7] & +1.2 [+0.2, +2.2] \\
\mfa{} & +6.3 [+4.4, +8.2] & +34.6 [+31.5, +37.7] & +5.3 [+3.8, +6.9] & +1.7 [+0.5, +2.9] \\
\mft{} & +1.9 [+0.5, +3.4] & (+0.4 [$-$0.2, +1.0]) & +3.5 [+2.4, +4.8] & (+0.5 [$-$0.3, +1.3]) \\
\mfb{} & +1.3 [+0.1, +2.7] & +0.4 [+0.0, +0.8] & +4.4 [+3.1, +5.7] & (+0.6 [$-$0.0, +1.3]) \\
\bft{} (our ablation) & (+0.8 [$-$0.4, +2.1]) & (+0.4 [$-$0.2, +1.0]) & (+0.7 [$-$0.1, +1.6]) & (+0.4 [$-$0.3, +1.2]) \\
\bfa{} (our ablation) & (+1.3 [$-$0.1, +2.9]) & +31.2 [+28.1, +34.6] & +1.6 [+0.3, +2.9] & +1.6 [+0.5, +2.8] \\
\midrule
\multicolumn{5}{@{}l}{\itshape Top budget} \\
\fixed{} & ($-$1.1 [$-$3.8, +1.5]) & (+1.1 [$-$0.6, +3.0]) & (+1.4 [$-$0.1, +2.9]) & (+1.3 [$-$0.6, +3.3]) \\
\mfn{} & +6.4 [+3.4, +9.5] & (+0.4 [$-$0.3, +1.0]) & +28.5 [+25.0, +32.1] & +3.8 [+1.8, +5.6] \\
\mfa{} & ($-$0.5 [$-$2.8, +2.1]) & +30.4 [+27.1, +33.9] & +3.6 [+2.0, +5.5] & (+0.8 [$-$1.3, +2.6]) \\
\mft{} & ($-$0.5 [$-$2.8, +2.1]) & (+0.4 [$-$0.3, +1.0]) & +3.6 [+2.0, +5.5] & (+0.8 [$-$1.3, +2.6]) \\
\mfb{} & (+1.0 [$-$0.9, +2.9]) & (+0.4 [+0.0, +0.9]) & +4.0 [+2.3, +5.9] & (+1.4 [$-$0.1, +3.0]) \\
\bft{} (our ablation) & $-$2.1 [$-$3.8, $-$0.5] & (+0.4 [$-$0.3, +1.0]) & ($-$0.3 [$-$0.8, +0.3]) & (+1.0 [$-$0.5, +2.4]) \\
\bfa{} (our ablation) & $-$2.1 [$-$3.8, $-$0.5] & +26.9 [+23.6, +30.5] & ($-$0.3 [$-$0.8, +0.3]) & (+1.0 [$-$0.5, +2.4]) \\
\bottomrule
\end{tabular}}

\caption{\textbf{Over the cost window, no gain of \method{} has an interval below zero.} Gain of ours over each
design in accept points, with its 95\% paired bootstrap interval over requests (1,000 draws), in parentheses where the
interval includes zero. Top budget: the cost of Qwen3-32B with thinking on.}\label{tab:budget_gains}
\end{table*}

\paragraph{The registered predictions.} The first prediction depends on which two-step designs enter it. The
text of the registration lists \mfb{}, \mfn{}, \mfa{}, and the \mname{BF} designs. On these designs, the shortfall predicted on the training folds ranks the measured gains at the top
budget with a Spearman correlation of 0.68 to 0.73, above the registered bar of 0.6. The two ends take \bft{} or \bfa{}, over 16 pairs of a setting and a design each, and both together give 0.73
over 20 pairs. Our analysis code, written before the run, used the four two-step designs of the main table instead. On
these designs, the correlation is 0.55 over 16 pairs, below the bar. Over the window means, the correlations are 0.82 to 0.87
and 0.59. We read the prediction on the designs that the text of the registration lists, and so the result enters
RQ5, as the registration states for a pass. We chose this reading after we had seen both, so we report the other
reading here beside it. On the main table's designs, the prediction misses most, in points, for \mft{}, on
MedCalc-Bench (6.8 points predicted, $-$0.5 measured) and on PopQA (5.0 against 0.8). The prediction that no two-step
design is reliably ahead in any setting holds for all six two-step designs over the cost window, i.e., the reading of the main table. However, at the top budget, this prediction fails on MedCalc-Bench. The prediction that \mfb{} falls reliably behind in at least one setting holds, on MedCalc-Bench, FinChain and LegalBench.

\paragraph{The grading on FinChain.} FinChain's rule reads the value on the last line that contains ``Final answer:'',
as the prompt asks. However, some replies give the value only in a box. For Qwen3-8B with thinking on, 339 replies end
their thinking, and 204 of them give a correct value only in a box. If a box also counted, this model's accept rate with
thinking would
be 37.9\% instead of 12.4\%, still below 81.6\% without thinking under the same reading. We did not register this
reading, and the tables keep the setting's own rule.

\section{Other routers, retrievers and library sizes (RQ6)}\label{app:wrapper}

This appendix gives the router and retriever comparisons behind RQ6, showing that \method{}'s gain does not depend on one particular router, retriever, backbone generation, or library size.

\begin{figure*}[tb]\centering
\includegraphics[width=\textwidth]{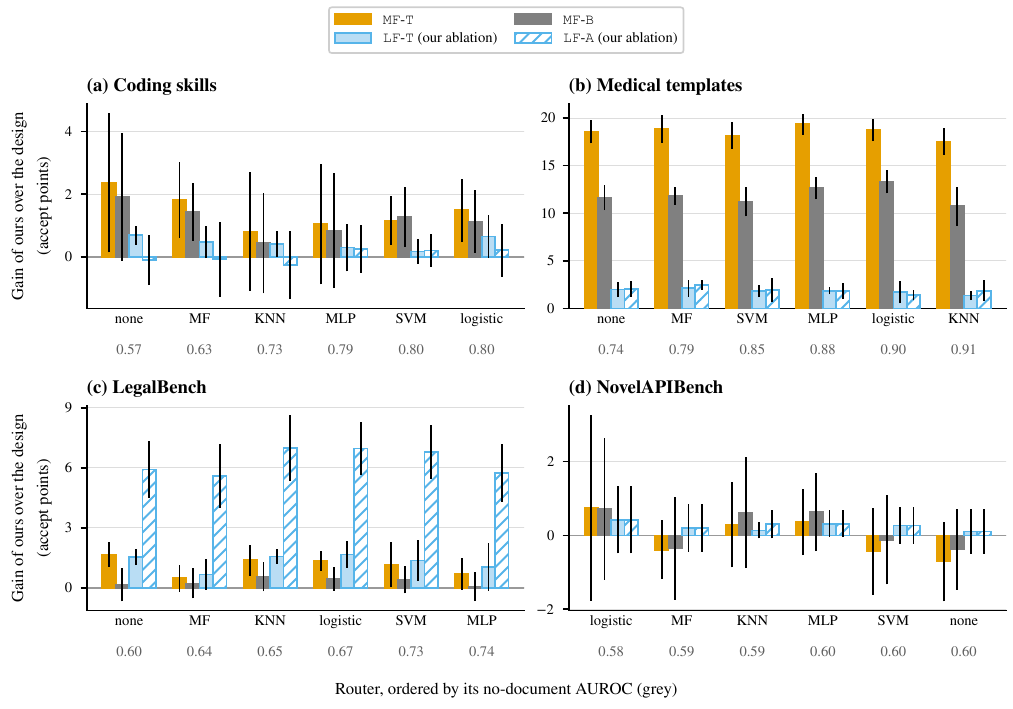}
\caption{\textbf{With every router, model first has no reliable lead over \method{}. The gains are largest where
the document reorders the models.} Gain of ours over each design built from the same router, in accept points, the mean
over the cost window. Whiskers: one standard deviation over five test folds. Routers are ordered by their no-document
AUROC (grey). Each router is trained inside every fold and shared by all designs. Blue bars: our load-first
ablations.}\label{fig:router_grid}
\end{figure*}

\paragraph{The residual and the routers.} On the templates, we lead \mft{} by 17.5 to 19.4 points
with every router of Figure~\ref{fig:router_grid}. The first version of the estimate has no per-document residual and no probe check. With it, this lead is 5.4 to 9.0 points. With the MLP router, the per-document residual alone takes it from 6.1 to 19.4 points. Thus, the per-document residual supplies what each calculator does to each model, which the published routers do not see.

\paragraph{MedCalc-Bench with newer Qwen3 models.} Five Qwen3 models (1.7B, 4B, 8B, 14B and 32B, with thinking off) answered all
2,357 notes of MedCalc-Bench under the same three arms. Over the cost window, our
gain is $+$11.6 [10.4, 12.9] over \mft{}, $+$8.1 [7.1, 9.1] over \mfb{}, and $+$1.0 [0.3, 1.6] over \lft{}, while \lfa{} sits 0.5 [0.1, 1.0]
points ahead on the mean. The training folds predict a shortfall of 10.3 points for \mft{} (compared with 13.0, 6.7, 2.6, and 1.5 with the five primary open models). The document raises every model's accept rate, from 7.1\% to 34.7\% for Qwen3-1.7B and from 41.8\% to 69.1\% for Qwen3-32B, yet on Fridericia's QTc formula it lifts Qwen3-8B from 0\% to 100\% while lowering Qwen3-32B from 98\% to 54\%, reversing which model is cost-optimal.

\subsection{Other retrievers}\label{app:grids}

With dense, SkillReason and hybrid retrieval, \method{} is never reliably below a design built from the same parts. This result holds in coding skills with the four open models and any of three routers. We lead \lfa{} in 6 of the 9 combinations of these three retrievers and the routers, by 0.6 to 1.3 points. In contrast, with BM25, we fall 0.8 to 1.4 points behind a model-first design in five of its six combinations with one, and 0.5 points behind \lft{} with no router. We tie \mft{} with the logistic router ($-$0.4 [$-$1.3, +0.4]).

The losses against model first sit below the top budget of the window. At the top budget, we lead by 0.7 to 1.7 points in all five cases. Below the top budget, a budget often falls between two of our operating points, and the nested reading takes the cheaper one. With BM25, our cost can grow by a factor of 1.5 to 1.6 from one operating point to the next, depending on the router. For the model-first designs that lead, the factor is at most 1.2. In addition, the BM25 score ranks a load that helps above a load that harms in 73\% to 76\% of pairs, against 85\% to 88\% for the score of the hybrid. In a randomised reading, every design mixes its two operating points around each budget. Then no model-first design is reliably ahead with BM25, SkillReason or the hybrid. \lft{} is reliably ahead once, by 0.6 points, with BM25 and the MLP router.

We compare four retrievers by replacing the main table's hybrid with BM25, bge-base dense retrieval and the SkillReason embedding retriever. The hybrid fuses BM25 and bge-base and uses SkillReason's reranker score. Each retriever gives its own top document and score. The decision reads each raw score mapped into $(0,1)$: a BM25
score $s$ as $s/(s+m)$, with $m$ the median top BM25 score over the requests, which reads no grade, and a cosine
similarity $s$ of the dense or SkillReason retriever as $(s+1)/2$.
For each retriever, we answer and grade every new top document that it returns. In
Table~\ref{tab:retriever_grid}, we compare designs that all use the same retriever and router.

\begin{table*}[tb]\centering
{\footnotesize\setlength{\tabcolsep}{3pt}
\begin{tabular}{@{}lrrrrr@{}}
\toprule
Retriever & \multicolumn{1}{c}{\scriptsize Hit@1} & \multicolumn{1}{c}{\begin{tabular}[b]{@{}c@{}}\mft{}\\{\scriptsize one threshold}\end{tabular}} & \multicolumn{1}{c}{\begin{tabular}[b]{@{}c@{}}\mfb{}\\{\scriptsize best load}\end{tabular}} & \multicolumn{1}{c}{\begin{tabular}[b]{@{}c@{}}\lft{}\\{\scriptsize one threshold}\end{tabular}} & \multicolumn{1}{c}{\begin{tabular}[b]{@{}c@{}}\lfa{}\\{\scriptsize always loads}\end{tabular}} \\
\midrule
BM25 & 0.78 & $-$1.2$^\ast${\scriptsize$\pm$1.3} & $-$1.4$^\ast${\scriptsize$\pm$1.2} & $-$0.3{\scriptsize$\pm$0.6} & 0.5{\scriptsize$\pm$1.0} \\
bge dense & 0.74 & 0.4{\scriptsize$\pm$1.2} & 0.2{\scriptsize$\pm$1.0} & $-$0.1{\scriptsize$\pm$0.4} & 0.8$^\dagger${\scriptsize$\pm$0.5} \\
SkillReason & 0.85 & 0.7{\scriptsize$\pm$0.5} & 0.3{\scriptsize$\pm$0.6} & 0.1{\scriptsize$\pm$0.8} & 0.7$^\dagger${\scriptsize$\pm$0.6} \\
Hybrid (main table) & 0.79 & 0.7{\scriptsize$\pm$1.0} & 0.4{\scriptsize$\pm$1.1} & $-$0.3{\scriptsize$\pm$0.5} & 0.4{\scriptsize$\pm$0.7} \\
\bottomrule
\end{tabular}}

\caption{\textbf{With dense, SkillReason and hybrid retrieval, \method{} is never reliably below a design built
from the same parts. With BM25, model first is ahead.} Coding skills, four open models, the MLP router. Gain of ours
in accept points, the mean over the cost window with its standard deviation over five test folds.
Hit@1: the share of requests whose top document is the target skill. $^\dagger$ and $^\ast$: the 95\% paired interval
lies above or below zero. With the logistic router or none, the only intervals below zero are also with BM25.}\label{tab:retriever_grid}
\end{table*}

\subsection{The library-size sweep}\label{app:libscale}

On the larger libraries, our rule stays close to the same rule refitted at each size. However, our prediction of a gain over model first at every size fails. We describe the libraries and grading first, then the per-document \hmrouter{} fits and the comparisons with designs that share our retriever.

\paragraph{Libraries, requests and grading.}
We use four nested libraries with 343, 1,000, 3,000 and 10,000 skills, and the smallest one is the stars catalog. The added skills come from the same public skill corpus and pass the stars catalog's filters. These filters require valid front matter, a body of 1,500 to 20,000 characters, at least two commits, at least ten stars and a permissive licence. In addition, we allow at most two skills per repository and exclude near-duplicates. However, these filters leave too few skills for the largest library. Thus, it adds 4,330 skills from repositories with one to nine stars.

We use the 1,777 stars requests, whose skills appear in every library, and 1,452 new requests written by Opus~5.5 for 600 added skills. Of these skills, 300 enter at 3,000 skills and 300 at 10,000. Of the new requests, 511 name the procedure, 373 only describe the situation and 568 are look-alikes. A new request enters only the libraries that contain its skill.

We use the hybrid retriever of the main tables to rank each library and its reranker to score the top document. Then, the four open models answer every request with no document and with the library's top document. We grade every answer with the judge of the open-model matrix. The comparisons require both answers to be graded for all four models. This requirement leaves 1,744, 1,950, 2,485 and 3,185 requests at the four sizes, respectively. We group the five folds by the skill from which each request was written. Thus, all requests from a test skill stay in the test fold. We measure cost in GPU time and use the 343-skill library's cost window at every size.

\paragraph{HM-Router per document.}
Even with the mean cold start, \hmrouter{} underestimates acceptance for documents with no training cell. In
Table~\ref{tab:libscale_hm}, both of its variants stay 3.6 to 6.9 points below \lfa{} at every size.

We run \hmrouter{} as in Appendix~\ref{app:protocol}, with each skill file as its own harness and its description taken from the catalog. This router has the same eight candidate cells as \method{}: each model with no document or with the library's top document. In addition, its route table contains every document in the library, as a deployed router must. At each size, we retrain \hmrouter{} on every graded answer in the training folds. Thus, at larger sizes, it receives more graded answers than \method{}, which we fit only on the 343-skill library. \hmrouter{} uses its own rule to choose the cell with the highest predicted acceptance times the value minus the cost. We choose the value on the training folds, as for every design.

After the first reading, we added the mean cold start. This cold start gives a document with no training cell the mean features and identity of documents with training cells. Thus, only its description sets such a document apart.

\hmrouter{} predicts a mean acceptance of 1.5\% to 9.1\% with such a document, compared with the measured 16\% to 24\%. On one H100, the median fit takes 5.5 seconds at 343 skills, compared with 26 seconds at 10,000.

\paragraph{Designs with the same retriever.}
With the four open models, unlike the commercial endpoints of Table~\ref{tab:headline}, a skill seldom changes the best model in coding skills. Thus, a per-model load decision has little to add.

We compare designs that read the document through the same retriever with \method{}, whose coefficients we fit only on the 343-skill library. Its correction for each document uses the graded answers of the training folds at each size, as it would in use. In contrast, we refit each compared design at every size. For these designs, a larger library changes only the test traffic. Specifically, the top document becomes another skill for 21\% to 43\% of requests. Our rule stays within one point of itself refitted at every size, and \fixed{} is 3.1 to 3.6 points below our rule.

\mft{} and \mfb{} lead \method{} by at most 0.3 points, and neither lead is reliable. \lft{} leads reliably by 0.7 points at 10,000 skills, and \lfa{} refitted at the size leads by 0.8 points at 3,000. In Table~\ref{tab:libscale}, we report the comparisons, with \lfa{} on the 343-skill fit. At 1,000 skills and more, we are 0.2 to 0.3 points below \mft{}, so our prediction of a gain over model first at every size failed (Appendix~\ref{app:ledger}). As with BM25 (Appendix~\ref{app:grids}), the leads of the \mname{MF} designs are largest below the top budget. At the top budget, we lead \mft{} at every size, by 1.6 to 2.0 points. Our cost can grow by a factor of 1.5 to 2.0 from one operating point to the next, against at most 1.3 for the \mname{MF} designs. In the randomised reading, the \mname{MF} designs and the refitted \lfa{} do not lead at any size. There, we are reliably ahead of \mft{} at 343 and 3,000 skills, by 1.1 and 1.2 points. We are also reliably ahead of \mfb{} at three of the four sizes, by 1.2 to 1.6 points. \lft{} stays ahead by 0.1 to 0.6 points at 1,000 skills and more, reliably at 10,000.

\begin{table*}[tb]\centering
\resizebox{\textwidth}{!}{{\footnotesize\setlength{\tabcolsep}{3pt}
\begin{tabular}{@{}rrrrrrrrr@{}}
\toprule
 & & & & \multicolumn{5}{c}{\scriptsize Gain of \method{} over} \\
\cmidrule(l){5-9}
\multicolumn{1}{c}{\scriptsize\begin{tabular}[b]{@{}c@{}}Skills in\\the library\end{tabular}} & \multicolumn{1}{c}{\scriptsize\begin{tabular}[b]{@{}c@{}}Requests\end{tabular}} & \multicolumn{1}{c}{\scriptsize\begin{tabular}[b]{@{}c@{}}Top-1\\hit\end{tabular}} & \multicolumn{1}{c}{\scriptsize\begin{tabular}[b]{@{}c@{}}Top document is\\another skill\end{tabular}} & \multicolumn{1}{c}{\begin{tabular}[b]{@{}c@{}}\mft{}\\{\scriptsize one threshold}\end{tabular}} & \multicolumn{1}{c}{\begin{tabular}[b]{@{}c@{}}\mfb{}\\{\scriptsize best load}\end{tabular}} & \multicolumn{1}{c}{\begin{tabular}[b]{@{}c@{}}\lft{}\\{\scriptsize one threshold}\end{tabular}} & \multicolumn{1}{c}{\begin{tabular}[b]{@{}c@{}}\lfa{}\\{\scriptsize always loads}\end{tabular}} & \multicolumn{1}{c}{\begin{tabular}[b]{@{}c@{}}\method{}\\{\scriptsize refitted at the size}\end{tabular}} \\
\midrule
343 & 1,744 & 0.79 & 21\% & 0.9{\scriptsize$\pm$1.1} & 0.8{\scriptsize$\pm$1.1} & $-$0.3{\scriptsize$\pm$0.8} & 0.6{\scriptsize$\pm$0.7} & (same fit) \\
1,000 & 1,950 & 0.74 & 26\% & $-$0.3{\scriptsize$\pm$0.5} & $-$0.3{\scriptsize$\pm$0.4} & 0.1{\scriptsize$\pm$0.4} & 0.4{\scriptsize$\pm$0.7} & 0.0{\scriptsize$\pm$0.3} \\
3,000 & 2,485 & 0.67 & 33\% & $-$0.2{\scriptsize$\pm$1.0} & $-$0.1{\scriptsize$\pm$0.8} & $-$0.4{\scriptsize$\pm$1.1} & $-$0.2{\scriptsize$\pm$0.9} & $-$0.1{\scriptsize$\pm$1.0} \\
10,000 & 3,185 & 0.57 & 43\% & $-$0.2{\scriptsize$\pm$1.0} & 0.2{\scriptsize$\pm$0.8} & $-$0.7$^\ast${\scriptsize$\pm$1.0} & 0.3{\scriptsize$\pm$0.6} & $-$0.3{\scriptsize$\pm$1.0} \\
\bottomrule
\end{tabular}}
}
\caption{\textbf{Fitted on 343 skills, \method{} is never more than 0.7 points behind a design built from the same
retriever at any library size, and within one point of itself refitted.} Coding skills, four open models. Gain of
\method{} in accept points, the mean over the cost window with its standard deviation over five test folds. We refit
every design at each size, except \lfa{}, which uses the 343-skill fit, as ours does. The \mname{LF} columns are our
ablations. $^\ast$: the 95\% paired interval lies below zero.}\label{tab:libscale}
\end{table*}

\begin{table}[t]\centering
{\footnotesize\setlength{\tabcolsep}{5pt}
\begin{tabular}{@{}rrrr@{}}
\toprule
 & \multicolumn{3}{c}{\scriptsize Gain over \lfa{} (accept points)} \\
\cmidrule(l){2-4}
\multicolumn{1}{c}{\scriptsize\begin{tabular}[b]{@{}c@{}}Skills\end{tabular}} & \multicolumn{1}{c}{\begin{tabular}[b]{@{}c@{}}\hmrouter{}\\{\scriptsize \phantom{x}}\end{tabular}} & \multicolumn{1}{c}{\begin{tabular}[b]{@{}c@{}}\hmrouter{}\\{\scriptsize mean cold start}\end{tabular}} & \multicolumn{1}{c}{\begin{tabular}[b]{@{}c@{}}\method{}\\{\scriptsize \phantom{x}}\end{tabular}} \\
\midrule
343 & $-$6.9{\scriptsize$\pm$2.6} & $-$4.5{\scriptsize$\pm$1.9} & \cellcolor{oursrow}\textbf{0.6}{\scriptsize$\pm$0.7} \\
1,000 & $-$6.7{\scriptsize$\pm$1.9} & $-$3.6{\scriptsize$\pm$0.8} & \cellcolor{oursrow}0.4{\scriptsize$\pm$0.7} \\
3,000 & $-$6.6{\scriptsize$\pm$1.3} & $-$4.5{\scriptsize$\pm$1.8} & \cellcolor{oursrow}$-$0.2{\scriptsize$\pm$0.9} \\
10,000 & $-$4.4{\scriptsize$\pm$1.7} & $-$4.0{\scriptsize$\pm$2.1} & \cellcolor{oursrow}0.3{\scriptsize$\pm$0.6} \\
\bottomrule
\end{tabular}}

\caption{\textbf{Fitted on 343 skills, \method{} stays within half a point of \lfa{}, on the same fit, on a library
30 times larger. Retrained at each size, both \hmrouter{} variants fall 3.6 to 6.9 points below \lfa{}.} Coding skills,
four open models. Gain over \lfa{} in accept points, the mean over the cost window with its standard deviation over five
test folds. The mean cold start gives an unseen document the mean of the vectors that \hmrouter{} learned for the seen
documents. Every \hmrouter{} cell has its 95\% paired interval below zero. Bold: the 95\% paired interval lies above zero.}\label{tab:libscale_hm}
\end{table}

\section{A pretrained \method{} (RQ6)}\label{app:pretrained}

This appendix gives the evidence behind RQ6. We fit one head on some settings and use it on another, where it has the
router and the probes but no graded answer with the document. We first define the head and its evaluation. We then
compare it with the same head trained in place and with \mft{}, on the nine settings with the five open models and on
six readings with other models or retrievers. Finally, we compare it with \method{} trained in place, and we give the
cost of training in place. We registered each comparison before we computed its outcome.

\subsection{The head and its evaluation}

\pretrained{} estimates the chance of an accepted answer with the document loaded. It is one logistic regression with
the same weights for every model, document and setting, on eight inputs. The first three are a constant, the logit of
the router's chance for the model, and the logit of the retrieval score. We standardise the retrieval score by its
median and interquartile range over the setting's requests, which needs no grade. The other five inputs come from the
probe: whether the document has probe rates, the probe gain $\mathrm{logit}\,\tilde p_m(s,\text{load})-\mathrm{logit}\,\tilde p_m(s,\text{none})$,
$\mathrm{logit}\,\tilde p_m(s,\text{none})$, the similarity $\rho(q,s)$ of the request to the closest probe question,
and $\rho(q,s)$ times the probe gain. A document with no probe rates has 0 in these inputs. The chance without the
document is the router's chance.

In every design, the router is one logistic per model on 32 principal components of the request embedding. We fit it
out of fold on the setting's graded answers without the document, as a model-first system also needs. We fit the head
on the rows of the other settings, with the document loaded, and use it on the held-out setting. Each setting is held
out once.

The evaluation is simpler than that of Section~\ref{sec:settings}. Each design takes, among the options that it can
return, the one with the highest $v\,\hat p-\widehat{\text{cost}}$. The estimated cost of an option is its mean
recorded cost over the setting's requests. For each of nine budgets, from the cheapest to the most expensive loaded option,
the price $v$ is the largest of 121 log-spaced values whose mean estimated cost fits the budget. This rule needs no
graded answer, and every design uses it. We report the mean accept rate over the nine budgets. \mft{} tuned in place
chooses its threshold on the other four folds. The shared head trained in place is the head of \pretrained{}, fitted
out of fold on the setting itself. \method{} trained in place is the method of Section~\ref{sec:estimate}. We read its
out-of-fold acceptance probabilities from the runs of Section~\ref{sec:results} and use the same rule for the price. Intervals are 95\%
paired bootstrap intervals, with groups of requests drawn as in Section~\ref{sec:settings} and 1,000 draws. A pooled
difference is the mean of the differences per setting.

\begin{table*}[tb]\centering
\resizebox{\textwidth}{!}{{\footnotesize\setlength{\tabcolsep}{4pt}
\begin{tabular}{@{}lrrrr}
\toprule
Setting & \multicolumn{1}{c}{\begin{tabular}[b]{@{}c@{}}\mft{}\\{\scriptsize tuned in place}\end{tabular}} & \multicolumn{1}{c}{\begin{tabular}[b]{@{}c@{}}Shared head\\{\scriptsize trained in place}\end{tabular}} & \multicolumn{1}{c}{\begin{tabular}[b]{@{}c@{}}\pretrained{}\\{\scriptsize no graded answers}\end{tabular}} & \multicolumn{1}{c}{\begin{tabular}[b]{@{}c@{}}\method{}\\{\scriptsize trained in place}\end{tabular}} \\
\midrule
\multicolumn{5}{@{}l}{\textit{Five open models, one retriever}} \\
Medical templates & 54.6 & \cellcolor{oursabl}69.8 & \cellcolor{oursrow}69.8$^\dagger$ & \textbf{78.0} \\
MedCalc-Bench & 45.5 & \cellcolor{oursabl}52.3 & \cellcolor{oursrow}51.2$^\dagger$ & \textbf{58.3} \\
FinChain & 86.3 & \cellcolor{oursabl}87.4 & \cellcolor{oursrow}86.9 & \textbf{89.0} \\
Exercism & 22.7 & \cellcolor{oursabl}25.4 & \cellcolor{oursrow}22.2 & \textbf{29.5} \\
LegalBench & 76.2 & \cellcolor{oursabl}75.8 & \cellcolor{oursrow}74.5$^\ast$ & \textbf{77.6} \\
NovelAPIBench & 44.1 & \cellcolor{oursabl}43.3 & \cellcolor{oursrow}43.5$^\ast$ & \textbf{44.4} \\
TriviaQA & 69.3 & \cellcolor{oursabl}70.1 & \cellcolor{oursrow}69.4 & \textbf{71.0} \\
NQ & 43.6 & \cellcolor{oursabl}42.6 & \cellcolor{oursrow}\textbf{44.2} & 43.1 \\
Open-domain QA & 50.9 & \cellcolor{oursabl}51.0 & \cellcolor{oursrow}\textbf{51.3} & 51.2 \\
\midrule
\multicolumn{5}{@{}l}{\textit{Other models or retrievers}} \\
MedCalc-Bench, Qwen3 & 49.1 & \cellcolor{oursabl}56.0 & \cellcolor{oursrow}55.1$^\dagger$ & \textbf{59.9} \\
SciFact, classifiers and Qwen3 & \textbf{69.5} & \cellcolor{oursabl}68.5 & \cellcolor{oursrow}68.2 & -- \\
Coding skills, BM25 & 20.2 & \cellcolor{oursabl}\textbf{20.6} & \cellcolor{oursrow}20.5 & -- \\
Coding skills, dense & 19.8 & \cellcolor{oursabl}\textbf{20.2} & \cellcolor{oursrow}19.4 & -- \\
Coding skills, skill reasoning & 20.9 & \cellcolor{oursabl}\textbf{21.0} & \cellcolor{oursrow}20.2$^\ast$ & -- \\
Coding skills, hybrid & 21.4 & \cellcolor{oursabl}\textbf{21.7} & \cellcolor{oursrow}20.9 & -- \\
\bottomrule
\end{tabular}}
}
\caption{\textbf{With no graded answer with the document, \pretrained{} is, pooled over the nine settings, 0.51 points
below the same head trained in place (and 3.22 points below full \method{} trained in place). It is ahead of \mft{} tuned in place on the templates and MedCalc-Bench.} Accept
rate (\%), the mean over nine budgets, with a rule for the price that needs no graded answer. Dark shading: \pretrained{}. Light shading: its head
trained in place. $^\dagger$: reliably above \mft{}. $^\ast$: reliably below it. Bold: best. --: not
run.}\label{tab:pretrained}
\end{table*}

\subsection{Nine settings and six other readings}

In Table~\ref{tab:pretrained}, pooled over the nine settings with the five open models, \pretrained{} is 0.51 points
below the same head trained in place, with the interval [$-0.79$, $-0.22$]. It is 2.22 points above \mft{} tuned in
place [$+1.86$, $+2.58$]. Its largest gains over \mft{} are on the templates ($+15.2$) and MedCalc-Bench ($+5.8$). It is
reliably below \mft{} on LegalBench ($-1.7$) and NovelAPIBench ($-0.6$). A fallback to \mft{} wherever the head's
estimated advantage is below a margin, chosen on the other settings, does not remove these losses ($-1.6$ and $-0.4$):
the head's errors there are confident. Trained in place, \method{} is 1.3 points above \mft{} on LegalBench and ties it
on NovelAPIBench. For a new model, we fit the head without that
model's rows and use it for all five models as before. The accept rate of \pretrained{} then changes by at most 0.8
points in each setting, and by up to 1.6 points on LegalBench.

The six other readings use eleven models that the head never saw, and some also change the retriever. They are MedCalc-Bench with five Qwen3 models (1.7B
to 32B), SciFact with two claim classifiers and three Qwen3 models, and coding skills with four other open models under
BM25, dense, skill-reasoning and hybrid retrieval. We pool them over the three domains with equal weights, and the four
readings of coding skills enter as their mean. \pretrained{} is then 0.61 points below the same head trained in place
[$-0.99$, $-0.20$], and 1.46 points above \mft{} tuned in place [$+0.87$, $+2.05$]. Most of the gain over \mft{} is on
MedCalc-Bench with Qwen3 ($+6.1$). There, a head refitted without the five probe inputs gains less than half as much.
On SciFact and on coding skills, the interval against \mft{} includes zero, except with skill-reasoning retrieval,
where \pretrained{} is reliably 0.8 points below.

\begin{table*}[tb]\centering
\resizebox{\textwidth}{!}{{\footnotesize\setlength{\tabcolsep}{4pt}
\begin{tabular}{@{}lrrrrrrrr}
\toprule
 & \multicolumn{4}{c}{\pretrained{}, refitted on $n$ graded requests} & \multicolumn{4}{c}{\mft{}, tuned on $n$} \\
\cmidrule(lr){2-5}\cmidrule(l){6-9}
Setting & $n=0$ & 25 & 100 & 400 & 25 & 100 & 400 & all \\
\midrule
Medical templates & \cellcolor{oursrow}69.8 & \cellcolor{oursrow}69.3 & \cellcolor{oursrow}69.3 & \cellcolor{oursrow}69.2 & 53.9 & 54.9 & 54.8 & 54.6 \\
MedCalc-Bench & \cellcolor{oursrow}51.2 & \cellcolor{oursrow}52.2 & \cellcolor{oursrow}52.4 & \cellcolor{oursrow}52.5 & 43.9 & 44.9 & 45.5 & 45.5 \\
FinChain & \cellcolor{oursrow}86.9 & \cellcolor{oursrow}86.7 & \cellcolor{oursrow}86.8 & \cellcolor{oursrow}86.7 & 84.9 & 86.1 & 86.4 & 86.3 \\
Exercism & \cellcolor{oursrow}22.2 & \cellcolor{oursrow}25.1 & \cellcolor{oursrow}25.4 & \cellcolor{oursrow}25.4 & 21.4 & 22.4 & 22.9 & 22.7 \\
LegalBench & \cellcolor{oursrow}74.5 & \cellcolor{oursrow}75.0 & \cellcolor{oursrow}75.1 & \cellcolor{oursrow}75.1 & 74.5 & 75.4 & 76.1 & 76.2 \\
NovelAPIBench & \cellcolor{oursrow}43.5 & \cellcolor{oursrow}43.3 & \cellcolor{oursrow}43.5 & \cellcolor{oursrow}43.3 & 43.4 & 43.8 & 44.0 & 44.1 \\
TriviaQA & \cellcolor{oursrow}69.4 & \cellcolor{oursrow}69.4 & \cellcolor{oursrow}69.8 & \cellcolor{oursrow}70.1 & 68.2 & 68.2 & 68.3 & 69.3 \\
NQ & \cellcolor{oursrow}44.2 & \cellcolor{oursrow}41.3 & \cellcolor{oursrow}42.5 & \cellcolor{oursrow}42.4 & 43.1 & 43.4 & 43.9 & 43.6 \\
Open-domain QA & \cellcolor{oursrow}51.3 & \cellcolor{oursrow}50.8 & \cellcolor{oursrow}50.8 & \cellcolor{oursrow}51.0 & 48.7 & 49.4 & 50.6 & 50.9 \\
\midrule
MedCalc-Bench, Qwen3 & \cellcolor{oursrow}55.1 & \cellcolor{oursrow}55.7 & \cellcolor{oursrow}55.8 & \cellcolor{oursrow}55.7 & 48.1 & 48.8 & 49.1 & 49.1 \\
SciFact, classifiers and Qwen3 & \cellcolor{oursrow}68.2 & \cellcolor{oursrow}68.0 & \cellcolor{oursrow}68.5 & \cellcolor{oursrow}68.4 & 68.9 & 69.3 & 69.5 & 69.5 \\
Coding skills, BM25 & \cellcolor{oursrow}20.5 & \cellcolor{oursrow}19.6 & \cellcolor{oursrow}20.4 & \cellcolor{oursrow}20.5 & 19.7 & 19.9 & 20.2 & 20.2 \\
Coding skills, dense & \cellcolor{oursrow}19.4 & \cellcolor{oursrow}19.5 & \cellcolor{oursrow}20.0 & \cellcolor{oursrow}20.0 & 19.0 & 19.5 & 19.9 & 19.8 \\
Coding skills, skill reasoning & \cellcolor{oursrow}20.2 & \cellcolor{oursrow}19.9 & \cellcolor{oursrow}20.8 & \cellcolor{oursrow}20.9 & 20.3 & 20.3 & 20.7 & 20.9 \\
Coding skills, hybrid & \cellcolor{oursrow}20.9 & \cellcolor{oursrow}21.1 & \cellcolor{oursrow}21.7 & \cellcolor{oursrow}21.6 & 21.0 & 21.2 & 21.1 & 21.4 \\
\bottomrule
\end{tabular}}
}
\caption{\textbf{Refitted on 25 graded requests, \pretrained{} reaches 90\% of the gain of its head trained in place
in four of nine settings. Of the seven settings where \mft{} gains, it needs 100 to 400 requests for 90\% of its gain in
four, and more than 400 in two.} Accept rate (\%), the mean over nine budgets and five draws of the requests. $n=0$ is \pretrained{} with no graded answer with the document, and
all is \mft{} tuned on every training request. Dark shading: \pretrained{}.}\label{tab:pretrained_learning}
\end{table*}

\subsection{\method{} trained in place, and the cost of training}

Trained in place, \method{} is 3.22 points above \pretrained{} [$+2.81$, $+3.66$] and 5.44 points above \mft{} tuned in
place [$+5.01$, $+5.91$], pooled over the nine settings. \method{} has weights for each model and the correction for
each document, and both need graded answers. Its lead over \pretrained{} is largest on the formula and code tasks: 8.2 points
on the templates, 7.1 on MedCalc-Bench and 7.3 on Exercism. On MedCalc-Bench with Qwen3, it leads by 4.8 points. On
TriviaQA, NQ and open-domain QA, the two are within 1.6 points.

In Table~\ref{tab:pretrained_learning}, we refit \pretrained{} on $n$ graded requests of the setting. The pretrained
head stays fixed, and a second logistic takes its log-odds and the router's log-odds as inputs. We measure each gain
against a reference that needs no graded answer with the document: the best of three model-first designs (never load,
always load, and a threshold carried over from the other settings), chosen on the other settings. With $n = 25$ (250
graded answers: five models and two loads), the refit reaches 90\% of the gain of the head trained in place in four of
the nine settings. \mft{} gains over this reference in seven settings. It reaches 90\% of that gain after 25
requests on the templates, after 100 to 400 in four settings, and not within 400 on NovelAPIBench and TriviaQA. One fit of the head on eight settings takes 0.05 seconds on a laptop CPU,
and the routers of all nine settings take 4.8 seconds. GPU time goes only to answers, probes and request embeddings.

\section{Variants of the estimate and loading rules for one model}\label{app:ablations}\label{app:fits}

This appendix compares the direct estimate of \method{} with a structured variant, and it gives the loading threshold of one model.
It explains why \method{} uses the direct estimate of Section~\ref{sec:direct}. The ablations of the correction for
each document and of the probe are in Appendices~\ref{app:docterm} and~\ref{app:transfer}. First, we define the
structured estimate and compare the two estimates. Then, we write the loading threshold of one model and extend the structured estimate
to several documents.

\subsection{The structured estimate}\label{app:structured}\label{sec:structured}\label{sec:fitting}

The direct estimate predicts acceptance probability, but it does not separate the effect of the document into help and
harm. Therefore, we also build a structured estimate, a variant that makes this split explicit. With this variant, we
give each model its own loading threshold and extend the decision to several documents. However, the direct estimate
stays our primary estimate in the experiments. In addition, the structured estimate models the first challenge of
Section~\ref{sec:intro}, that a good match can be a weak guide to usefulness. We say that the document $s$ is
\emph{useful} to model $m$ for request $q$ when it gives $m$ what it needs to answer $q$. We never observe whether a
document is useful, and usefulness can differ between models. A hidden variable $z\in\{0,1\}$, one for each request and
model, marks usefulness, with $z=1$ when the document is useful. To model this hidden variable, the structured estimate
makes two assumptions. First, the probability that the document is useful grows with the retrieval score, at a rate that
differs by
model. We call this function the \emph{usefulness curve} of model $m$:
\begin{equation}
\begin{aligned}
P(z=1\mid q,m)&=\pi_m\bigl(c(q,s)\bigr)\\
&=\sigma\bigl(t_{0m}+t_{1m}\,\mathrm{logit}\,c(q,s)\bigr),
\end{aligned}\label{eq:calibration}
\end{equation}
with an intercept $t_{0m}$ and a slope $t_{1m}$ for each model. Second, a useful document moves the no-document
log-odds $h_m(q)$ up by the \emph{help} $u_m$, and a document that is not useful moves them down by the \emph{harm}
$d_m$, by the same amount for every request:
\begin{equation}
\mathrm{logit}\,P(A\mid q,m,\text{load},z)=\begin{cases}h_m(q)+u_m & \text{if } z=1,\\ h_m(q)-d_m & \text{if } z=0.\end{cases}\label{eq:branches}
\end{equation}
Since we do not know $z$, the acceptance probability with the document is the average of the two cases, weighted by the
usefulness curve:
\begin{equation}
\begin{aligned}
P(A\mid q,m,\text{load})={}&\pi_m\,\sigma(h_m+u_m)\\
&+(1-\pi_m)\,\sigma(h_m-d_m),
\end{aligned}\label{eq:mixture}
\end{equation}
with $\pi_m=\pi_m(c(q,s))$ and $h_m=h_m(q)$. With the fitted numbers in place, Eq.~\eqref{eq:mixture} gives the
estimate $\hat p(m,\text{load})$, and $\hat p(m,\text{none})=\sigma\bigl(h_m(q)\bigr)$. Only $h_m(q)$ and $c(q,s)$
change with the request. Each model has four numbers that stay the same across requests: $t_{0m}$, $t_{1m}$, $u_m$ and
$d_m$. Its help and harm are deviations from a help $\bar u$ and a harm $\bar d$ shared by all models, so that a model
with few graded answers stays near the shared values.

We fit these numbers by expectation-maximization (EM) on the graded answers with the document, and we keep $h_m(q)$
fixed. EM runs only during this fit. At serving time, Eq.~\eqref{eq:mixture} gives the chances in one pass. Let $y_{qm}\in\{0,1\}$ say whether the answer of $m$ to $q$ was
accepted. For each graded answer, the E-step computes the posterior chance that the document was useful,
\begin{equation}
r_{qm}=\frac{\pi_m\,L^{+}}{\pi_m\,L^{+}+(1-\pi_m)\,L^{-}},\label{eq:estep}
\end{equation}
where $L^{\pm}=p_{\pm}^{\,y_{qm}}(1-p_{\pm})^{1-y_{qm}}$, $p_{+}=\sigma(h_m+u_m)$ and $p_{-}=\sigma(h_m-d_m)$.

\paragraph{The EM M-step.}
We start EM from $\pi_m(c)=c$ ($t_{0m}=0$, $t_{1m}=1$), $\bar u=1$, $\bar d=0.3$, and zero deviations, stopping when posteriors change by less than $10^{-4}$ on average or after 100 iterations. The M-step refits each model's usefulness curve $(t_{0m},t_{1m})$ by ridge-regularized logistic regression (penalty 1) of $r_{qm}$ on $\mathrm{logit}\,c(q,s)$. Writing $u_m=\bar u+u^{\text{dev}}_m$ and $d_m=\bar d+d^{\text{dev}}_m$, it refits the shared help $\bar u$ (penalty 0.01) by logistic regression of $y_{qm}$ over all models with weights $r_{qm}$ and fixed offset $h_m+u^{\text{dev}}_m$, and the shared harm $\bar d$ with weights $1-r_{qm}$, offset $h_m-d^{\text{dev}}_m$, and term $-\bar d$. Finally, it refits each model's deviations $(u^{\text{dev}}_m,d^{\text{dev}}_m)$ with ridge 10 on its own answers, keeping fitted terms within $\pm 12$ in log-odds.

Both estimates read a new document only through its retrieval score. The direct estimate adds the correction of
Appendix~\ref{app:docterm} only once the document has graded answers. With the structured variant, a new model takes its own no-document log-odds and usefulness curve while starting help and harm near the shared values.
In the first version of the estimate, with no correction and no probe check, we compared the held-out log-loss of the
two estimates over five folds. On the medical templates and MedCalc-Bench, the direct estimate had a log-loss of 0.35 to
0.46, against 0.59 to 0.60 for the structured estimate, since it lets the effect of the document depend on the request.

We can write the comparison of one model's two loads as a threshold. With
$p_0=\sigma(h_m)$, $p_\pm$ as in Eq.~\eqref{eq:estep} and $\widehat{\Delta C}_m$ the cost that loading adds, loading is
worth its cost for model $m$ when $u_m+d_m>0$ and
\begin{equation}
\pi_m\bigl(c(q,s)\bigr)\;>\;\frac{p_0-p_-+\widehat{\Delta C}_m/v}{p_+-p_-}.\label{eq:threshold}
\end{equation}
The right-hand side follows from the fitted numbers with no separate tuning, and both sides differ by model and by
request. Other things being equal, a strong model that already answers the request has little to gain, so its threshold
is high. A model that the document helps much has a low threshold. Therefore, one retrieval score can lead one model to
load and another not to. The joint decision applies these thresholds inside the comparison of all pairs. In contrast,
\mfb{} applies only the threshold of the model that its router already chose.

\paragraph{Several documents.} The structured estimate extends to the top $k$ retrieved documents. Each document is
useful with the chance that its own retrieval score gives. When at least one document is useful, we add the help once,
and each document that is not useful adds a share $\zeta$ of the harm. When none is useful, the first document costs the
full harm, and each other document adds the share $\zeta$. For $k=1$, this is Eq.~\eqref{eq:branches}. We fit $\zeta$ as
one number for all models on the other models' graded answers with $k$ documents, so the target model needs no answers
with $k$ documents. We use $k=5$, because every coding request is also answered with its top five documents.

\section{Further analyses of the documents}\label{app:docs}

This appendix describes what a loaded document does to each model. It supports the premise of the main text that
models gain differently from the same document. First, we report the document's effect on each model. Then, we examine natural requests and repository context from the skills' own repositories.

\subsection{The document's effect on each model}\label{app:uptake}

The retrieved document raises acceptance on explicit requests for every model, but its effect on look-alike requests differs by model. On these explicit requests, the gain over no document ranges from 12 points for Devstral to 44 for Opus. In addition, the exact skill raises acceptance by 15 to 51 points over no document. Over the retrieved skill, the exact skill's gain ranges from 0.4 points for Luna to 6 for Opus. We expect a stronger model to gain more from a document it is given. Table~\ref{tab:uptake} reports these accept rates and the product prices per answer.

Look-alike requests show why the loading threshold differs by model. On these requests, Devstral gains four points, while Luna and Sonnet are flat. In contrast, the other commercial models lose two to four points. Similarly, the open Qwen models and gpt-oss lose four points. Thus, the look-alike column measures the effect that the harm term of the structured estimate (Appendix~\ref{app:structured}) summarises.

On the 248 requests that no skill covers, the retrieved document changes acceptance by a point or less for the commercial models and Devstral. In contrast, the other three open models lose four to seven points. The document adds under a tenth of a cent per answer on Haiku and Luna. For Sonnet and Opus, the document adds 20 to 25\% to the price without a document.

\begin{table*}[tbp]\centering\small
\begin{tabular}{@{}lrrrrrr@{}}
\toprule
Model & none & top skill & exact & look-alike change & \$ none & \$ exact \\
\midrule
Opus & 12.2 & \textbf{56.6} & \textbf{62.7} & $-4.2$ & 0.087 & 0.107 \\
Sonnet & 9.0 & 51.6 & 55.6 & $+0.6$ & 0.030 & 0.038 \\
Composer & \textbf{19.1} & 44.3 & 46.7 & $-2.6$ & 0.023 & 0.023 \\
Haiku & 7.2 & 32.9 & 35.8 & $-2.4$ & 0.002 & 0.003 \\
Luna & 5.2 & 28.2 & 28.6 & $+0.6$ & 0.004 & 0.005 \\
Qwen3.5-27B & 1.7 & 29.8 & 33.5 & $-3.9$ & -- & -- \\
gpt-oss-120b & 2.0 & 25.2 & 26.7 & $-3.6$ & -- & -- \\
Qwen3.5-9B & 0.4 & 16.9 & 19.1 & $-4.1$ & -- & -- \\
Devstral 24B & 0.9 & 13.4 & 15.5 & $\mathbf{+3.9}$ & -- & -- \\
\bottomrule
\end{tabular}
\caption{\textbf{The document is worth more than the model upgrade, and the harm of a wrong document depends on the model.} Accept rate (\%) on the 910 explicit requests with no document, the retrieved top document and the exact skill. The look-alike column gives the change in points from loading the retrieved look-alike on the 332 look-alike requests. It ranges from $+3.9$ to $-4.2$ across models. Prices are product prices per answer in dollars. Bold marks the best per column. No row is ours. Every fit uses these measurements.}\label{tab:uptake}
\end{table*}

\subsection{Natural requests and repository context}\label{app:natural}

\paragraph{Inside the skill's own repository.} Loading a skill still helps when the model can read its repository; the skill's effect is not solely missing repository context. Across 197 requests and five commercial models (967 pairs graded in both workspaces), loading the exact skill raises acceptance by 32.9 points over no loading in an empty workspace and 21.7 points inside a checkout of the skill's repository; loading the top retrieved skill raises acceptance by 32.0 points in the empty workspace and 20.8 points inside the repository.

We collected natural repository requests (unseen during training and not written from a skill) to check whether catalog-generated requests match deployed repository traffic and to measure document effects across models under the repository checkout. The transfer test below compares two estimates of the first version, with no correction for each document and no probe check: the structured estimate of Appendix~\ref{app:structured}, which also composes five documents, and a direct logistic for each model on the retrieval features. First, we give the collection funnel and then examine skill coverage, answer keys, repository context, and transfer.

\subsubsection{Source and selection}

We collected requests that nobody wrote from a skill, from the population that the skills serve.
Our problem setting concerns requests that a skill catalog is built to serve.
Every covered request in the matrix was written by a model that read its target skill.
We committed the collection protocol before collecting any item and amended the protocol only with recorded reasons.

The public skills are SKILL.md files that open-source projects committed for their contributors' agents.
The same repositories hold issues and discussions that users filed and maintainers answered.
We take requests from the repository named in each catalog skill's source path.
Each request must be filed after the commit that added the skill.
In addition, the request must have an answer from a maintainer other than the author and be of moderate length.
Finally, a fixed classifier prompt must judge that the request asks how to do something in or with the project.
We draw up to two requests per repository, uniformly at random, in a fixed order.
We do not add, edit or choose any skill for this set.
Table~\ref{tab:natural_funnel} gives the collection funnel.

\begin{table*}[tbp]\centering\small
\begin{tabular}{@{}lr@{}}
\toprule
Stage & count \\
\midrule
Repositories named by catalog skills / reached & 417 / 411 \\
Issues and discussions filed after the skill was added & 23,981 \\
With a reply from a maintainer other than the author, after the form filter & 14,339 \\
Classified in a random order per repository / judged a how-to request & 917 / 432 \\
Sampled, up to two per repository & 432 \\
With reference facts in the maintainers' replies & 350 \\
With at least two facts knowable when the request was filed (answerable) & 132 \\
\bottomrule
\end{tabular}
\caption{\textbf{Only a subset of the natural requests has enough reference facts knowable when the request was filed.}
Selection from the catalog's repositories to the answerable natural requests.}\label{tab:natural_funnel}
\end{table*}

\subsubsection{Skill coverage}

Public skills rarely meet these natural requests, as the reranker's top retrieval score over the union catalog shows.
On these requests, the median of this score is 0.04, against 0.99 on the generated covered requests.
In addition, two model labelers, Claude Fable 5.1 and GPT-6 Astra, call 31 to 103 of the 432 requests covered.
Their kappa is 0.50 on the first round's pairs and 0.36 on the second round's pairs.
We keep the requests on which the two labelers disagree as a separate, disputed group.
A project's skills encode contributor procedures, such as releasing, reviewing or testing.
In contrast, its issues mostly ask how to use or configure the project.

\subsubsection{Answer keys}

Maintainer replies rarely make answer keys for the request as filed.
To build answer keys, a fixed prompt extracts from the replies the statements that a correct answer must contain.
Then, a second fixed prompt that never sees an answer asks whether each statement was knowable when the request was filed.
Of 1,179 statements, 703 report what happened afterwards: a fix, a release, a merged pull request or a plan.

When we grade empty-workspace answers against all statements, every model passes at the floor.
Composer passes 19\%, compared with 4 to 9\% for the other commercial models, and every design ties.
Thus, we keep the 132 requests with at least two knowable statements and grade against those alone.

\subsubsection{Answers inside the repository}

On answerable requests, repository access raises accept rates for most models.
However, the effect of loading documents differs by model.
Because the requests concern specific repositories, we rerun the answers inside a checkout of the request's repository,
at the last commit before the request was filed.
We remove every skill document so that \emph{no document} holds none.

Claude Opus 5.5, Claude Sonnet 5.5, GPT-5.6 Luna, and Claude Haiku 5.5 gain 7 to 18 points against the empty workspace, while Composer 2.5 gains none.
Inside the repository, five documents cost Claude Opus 5.5, Claude Sonnet 5.5, and GPT-5.6 Luna four to six points against no document.
Against one document, five documents cost Claude Opus 5.5 7.6 points and Claude Sonnet 5.5 4.5 points, while GPT-5.6 Luna gains 0.8 points (Table~\ref{tab:natural_grounded}).
Table~\ref{tab:natural_grounded} also gives the rates in the empty workspace and the two estimates of the transfer test below.

\begin{table*}[tbp]\centering\small
{\footnotesize\setlength{\tabcolsep}{3.5pt}
\resizebox{\ifdim\width>\textwidth\textwidth\else\width\fi}{!}{%
\begin{tabular}{@{}lrrrrrrrrrr@{}}
\toprule
 & \multicolumn{5}{c}{Inside the repository (128--132 requests)} & \multicolumn{5}{c}{Empty workspace (121--132 requests)} \\
\cmidrule(lr){2-6}\cmidrule(l){7-11}
Model & \multicolumn{1}{c}{none} & \multicolumn{1}{c}{top 1} & \multicolumn{1}{c}{top 5} & \multicolumn{1}{c}{1 vs.\ 0} & \multicolumn{1}{c}{5 vs.\ 1} & \multicolumn{1}{c}{none} & \multicolumn{1}{c}{top 1} & \multicolumn{1}{c}{top 5} & \multicolumn{1}{c}{1 vs.\ 0} & \multicolumn{1}{c}{5 vs.\ 1} \\
\midrule
Claude Opus 5.5 & 45.0 & 46.6 & 38.9 & +1.5 & $-$7.6 & 26.9 & 30.0 & 28.5 & +3.1 & $-$1.5 \\
Claude Sonnet 5.5 & 33.3 & 34.1 & 29.5 & +0.8 & $-$4.5 & 17.7 & 17.7 & 23.1 & +0.0 & +5.4 \\
Composer 2.5 & 43.2 & 44.7 & 43.9 & +1.5 & $-$0.8 & 43.2 & 42.4 & 41.7 & $-$0.8 & $-$0.8 \\
GPT-5.6 Luna & 30.3 & 25.8 & 26.5 & $-$4.5 & +0.8 & 15.2 & 16.7 & 15.9 & +1.5 & $-$0.8 \\
Claude Haiku 5.5 & 25.4 & 23.8 & 23.4 & $-$1.5 & +0.0 & 18.0 & 15.6 & 18.2 & $-$2.5 & +2.5 \\
\midrule
\multicolumn{11}{@{}l}{\itshape First version, 127 requests: direct logistic / structured estimate} \\
Candidates & \multicolumn{3}{c}{Haiku none} & \multicolumn{3}{c}{Sonnet top 1} & \multicolumn{4}{c}{Opus top 1 or 5} \\
None/top 1, $n=0$ & \multicolumn{3}{c}{25.2 / 25.2} & \multicolumn{3}{c}{33.9 / 31.5} & \multicolumn{4}{c}{46.5 / 44.1} \\
None/top 1, $n=40$ & \multicolumn{3}{c}{27.7 / 26.9} & \multicolumn{3}{c}{35.9 / 35.9} & \multicolumn{4}{c}{44.8 / 44.3} \\
None/top 1/top 5, $n=40$ & \multicolumn{3}{c}{27.5 / 26.1} & \multicolumn{3}{c}{37.8 / 33.8} & \multicolumn{4}{c}{42.9 / 40.2} \\
\bottomrule
\end{tabular}}
}

\caption{\textbf{On answerable natural requests, answers inside the repository pass far more often, while loading five
documents hurts Claude Opus 5.5 and Claude Sonnet 5.5.} Accept rate (\%) of the five commercial
models on the 132 answerable requests, graded against knowable statements. The last rows compare the two first-version
estimates of the transfer test, direct / structured, on the 127 requests with every answer graded. Each estimate is
adapted on $n$ target requests. Each budget is the cost of the named pair, with the top five documents for Opus when
they are a candidate.}\label{tab:natural_grounded}
\end{table*}

\subsubsection{Transfer from the stars matrix}

In the first version of the estimate, the structured estimate with five documents, fitted on the stars matrix, does not
transfer to these requests without target adaptation. Five documents helped the commercial models in the stars matrix,
but they hurt inside a repository checkout (Claude Opus 5.5 falls to 38.9\% with five documents, against 45.0\% with
none). In the registered transfer test, the direct logistic is also fitted on the stars matrix, and both estimates are
adapted in the same way on 0 to 100 target requests. At about 6 cents per answer, the direct logistic leads the
structured estimate by 2.0 to 4.0 points. At that budget, the structured estimate is 0.1 to 3.9 points below \fixed{},
and no interval of this gap excludes zero. Making the structured cost of a long context adapt to natural traffic remains
future work.

\section{Worked examples of the decision}\label{app:examples}

To support Figure~\ref{fig:overview} and the shortfall condition of Section~\ref{sec:shortfall}, we work through two
examples of the joint decision in this appendix. First, we follow the joint decision step by step on the Bazett
requests of the figure. Second, we show why equal gains in acceptance can still give unequal net gains.

\subsection{The requests of Figure~\ref{fig:overview}, step by step}

In Figure~\ref{fig:overview}, we use the 200 requests of the Bazett calculator in the medical templates
(Section~\ref{sec:settings}), with two of the five models. For Llama-3.1-8B, the accept rate is 8.5\% without the
document and 94.5\% with it. For Gemma-2-27B, the corresponding accept rates are 100\% and 1\%. The mean cost per answer
of Llama-3.1-8B is $1.26\times10^{-5}$ dollars without the document and $1.43\times10^{-5}$ dollars with it. For
Gemma-2-27B, these costs are $5.86\times10^{-5}$ and $5.89\times10^{-5}$ dollars. Thus, Gemma-2-27B without the document
costs 4.1 times as much as Llama-3.1-8B with it, and we show this comparison as four coins against one. Since the
document adds at most 14\% to the cost of either model here, we give each model one cost in the figure.

To follow the joint decision, we take these accept rates as exact acceptance probabilities, as in
Section~\ref{sec:shortfall}. Over all five models, the router ranks Gemma-2-27B first for every value $v$ from
$5.7\times10^{-5}$ to $8.0\times10^{-4}$ dollars per accepted answer. For every value in this range, the joint decision
takes Llama-3.1-8B with the document. Thus, model first starts from Gemma-2-27B. With one threshold, model first loads
the document when $c(q,s)>\tau$, and its accept rate falls to 1\%. Otherwise, it reaches 100\% at 4.1 times the cost of
Llama-3.1-8B with the document. With the best load for the model, model first keeps Gemma-2-27B without the document. In
contrast, the joint decision gives up 5.5 points of accept rate for about a quarter of the cost. Above
$8.1\times10^{-4}$ dollars, Gemma-2-27B without the document is the best pair, the case of Section~\ref{sec:shortfall}.

\subsection{Equal gains, unequal costs}

Equal gains in acceptance can still make model first fall short, because the condition of Section~\ref{sec:shortfall}
concerns net gain. Let $v$ be one dollar, and let models 1 and 2 pass 60 and 59 percent of requests, respectively, at 10
cents per answer without the document. Although the document raises each accept rate by 20 points, loading adds 30 cents
to the answer of model 1, against 1 cent for model 2.

Model first ranks model 1 first, with expected value 0.50 against 0.49 for model 2. To find the best load for model 1, model first compares this
value with 0.40 for loading the document. Thus, model 1 answers alone. In contrast, the joint decision takes model 2 with
the document at 0.68. The gains in acceptance are equal, but model first still falls short.

\section{Proofs of the regret results}\label{app:theory}\label{app:proofs}

In this appendix, we prove Theorem~\ref{thm:consistency} and give the rate in Theorem~\ref{thm:rates}. These results
support the claim of Section~\ref{sec:guarantee} that, under the stated assumptions, the joint decision has vanishing
regret, while two-step designs retain their shortfall. First, we give the setting and assumptions, then state the rate
and the supporting lemmas. Lemma~\ref{lem:uniform} bounds the value estimation error for every request.
Lemma~\ref{lem:plugin} turns this error into a regret bound for requests near a tie. Next, we prove the lemmas, the rate
and the consistency result. Finally, the remarks discuss misspecification, new documents and the scope of the
implementation.

\subsection{Setting}

We compare rules by their loss in expected realized value on requests $q$ from the traffic distribution $\mathcal{D}$.
We write a pair as $a=(m,\ell)\in\mathcal{A}=\mathcal{M}\times\{\text{none},\text{load}\}$, so that $|\mathcal{A}|=2|\mathcal{M}|$.
With the request $q$ shown explicitly, $p(q,a)=P(A\mid q,m,\ell)$ is the exact acceptance probability in Eq.~\eqref{eq:value}, and $\text{cost}(q,a)$ is the expected price.
The value $U(q,a)=v\,p(q,a)-\text{cost}(q,a)$ is $U(m,\ell)$ for the request $q$.
With the best value $U^\star(q)=\max_aU(q,a)$, the regret of Eq.~\eqref{eq:regret} is
$R(\psi)=\mathbb{E}_q[U^\star(q)-U(q,\psi(q))]$.
Given $q$ and $a$, the acceptance indicator multiplied by $v$, less the answer's price, has expected value $U(q,a)$.
Thus, a difference of regrets is a difference of expected realized values.

Let $\mathcal{A}^\star(q)=\arg\max_aU(q,a)$. The gap of a request is the distance from the best value to the
best value that is strictly worse,
\begin{equation}
\mathrm{gap}(q)=U^\star(q)-\max_{a\notin\mathcal{A}^\star(q)}U(q,a),\label{eq:gap}
\end{equation}
with $\mathrm{gap}(q)=+\infty$ if $\mathcal{A}^\star(q)=\mathcal{A}$.

For each pair $a=(m,\ell)$, we train on $n$ graded answers with requests $q_i$, grades $y_i=y_{q_ia}\in\{0,1\}$ of pair $a$ and recorded prices,
$i=1,\dots,n$. A test request $q\sim\mathcal{D}$ is independent of the training data.
The direct estimate $\hat{\mathbf{w}}_a$, written $\hat{\mathbf{w}}_{m\ell}$ in Eq.~\eqref{eq:direct}, is the logistic maximum-likelihood estimate on $\boldsymbol{\phi}_m(q)\in\mathbb{R}^F$.
We use the mean recorded price of the pair as $\widehat{\text{cost}}(a)$.
Thus, $\hat U(q,a)=v\,\sigma(\hat{\mathbf{w}}_a^\top\boldsymbol{\phi}_m(q))-
\widehat{\text{cost}}(a)$.
The joint rule takes $\hat\psi_n(q)\in\arg\max_a\hat U(q,a)$, and if a maximum-likelihood estimate does not exist, $\hat\psi_n$ returns any pair.

A two-step design $\hat\psi^D_n$ makes the choices of
Eqs.~\eqref{eq:modelfirst}--\eqref{eq:loadfirst} with $\hat U$ in place of $U$.
A design with one threshold loads exactly when $c(q,s)>\tau$, with a threshold $\hat\tau_n$ that may come from the training data in any way.
We use $\Pi_D(q)$, $S_D(q)$ and $\Gamma_D$ as in Definition~\ref{def:shortfall}, with
$\Pi_{D,\tau}(q)$ and $S_{D,\tau}(q)$ at threshold $\tau$.

\subsection{Assumptions}

We use the data, specification, feature and price assumptions for consistency.
The margin assumption controls how often a request lies near a tie and gives the regret rate.

\begin{assumption}[Data]\label{as:data}
For each pair $a$, the $n$ training triples of request, grade and price are independent, and their requests are
draws from a distribution $\mathcal{D}_a$. Given $q_i$, the grade and the price follow the true distribution of pair
$a$. The $\mathcal{D}_a$ may differ between pairs and from $\mathcal{D}$, by any rule that does not look at the
grade.
\end{assumption}

\begin{assumption}[Well-specified estimate]\label{as:spec}
For each pair $a=(m,\ell)$ there is $\mathbf{w}^\star_a$ with $p(q,a)=\sigma(\mathbf{w}_a^{\star\top}\boldsymbol{\phi}_m(q))$
for every request $q$.
\end{assumption}

\begin{assumption}[Bounded features, enough spread]\label{as:design}
$\|\boldsymbol{\phi}_m(q)\|_2\le B$ for all $q$ and $m$. For each pair, the smallest eigenvalue of
$\mathbb{E}_{q\sim\mathcal{D}_a}[\boldsymbol{\phi}_m(q)\boldsymbol{\phi}_m(q)^\top]$ is at least $\lambda_0>0$.
Our features clip $c(q,s)$ to $[10^{-4},1-10^{-4}]$ before the logit, so $B$ is finite.
\end{assumption}

\begin{assumption}[Price]\label{as:price}
The expected price depends only on the pair $a=(m,\ell)$, with pair-only expected prices $\text{cost}(q,a)=\text{cost}(a)\in[0,C_{\max}]$ across all requests.
\end{assumption}

\begin{assumption}[Margin]\label{as:margin}
There are $K_0>0$ and $\alpha\ge0$ with $P_{q\sim\mathcal{D}}(\mathrm{gap}(q)\le t)\le K_0t^\alpha$ for all $t>0$.
\end{assumption}

Assumption~\ref{as:margin} always holds with $\alpha=0$ and $K_0=1$, while with $\alpha=1$, few requests lie near a tie between their best pair and the next one.
For example, the margin assumption holds in this form when $\mathrm{gap}(q)$ has a bounded density near zero.
Let $\zeta_\sigma=\min_a\sigma'(B\|\mathbf{w}^\star_a\|_2+1)>0$ be the least slope of the sigmoid near the true
parameters, and let $K_\sigma=B^2/(\zeta_\sigma^4\lambda_0)$.

\subsection{Regret rate}

\begin{theorem}[Rate]\label{thm:rates}
For the unpenalized maximum-likelihood direct estimate ($\tilde n_s=0$, $\delta_{ms\ell}=0$, as in Section~\ref{sec:guarantee}; Remark~\ref{rem:impl} lists how our fit differs) under Assumptions~\ref{as:data}--\ref{as:margin}, for all $n\ge N_1$,
\begin{gather*}
\mathbb{E}\bigl[R(\hat\psi_n)\bigr]\le2^{1+\alpha}K_0\,\varepsilon_n^{1+\alpha}+\frac{v+C_{\max}}{n},\\
\varepsilon_n=K_1\sqrt{\frac{F\log(16|\mathcal{M}|Fn)}{n}},\\
K_1=\frac{3\sqrt2\,vB}{8\zeta_\sigma\sqrt{\lambda_0}}+\frac{C_{\max}}{\sqrt2},
\end{gather*}
where $N_1$ is the least $n_1$ with $n\ge N(1/n)$ for all $n\ge n_1$, for the $N(\beta)$ of
Lemma~\ref{lem:uniform}, so $N_1=O\bigl(K_\sigma(F^2+\log |\mathcal{M}|F+\log K_\sigma)\bigr)$. With $\alpha=1$,
$\mathbb{E}[R(\hat\psi_n)]=O(F\log(|\mathcal{M}|Fn)/n)$. With $\alpha=1$ and $\Gamma_D>0$,
$\mathbb{E}[R(\hat\psi_n)]\le\Gamma_D/2$ for all $n\ge\max(N_1,n_0)$, with
$n_0=O\bigl((F/\Gamma_D)\log(|\mathcal{M}|F(1+1/\Gamma_D))\bigr)$; the constants depend on $v$, $B$, $\zeta_\sigma$,
$\lambda_0$, $K_0$ and $C_{\max}$.
\end{theorem}

However, Theorem~\ref{thm:rates} does not say when the joint decision overtakes $D$.
The rate at which the regret of a well-tuned $D$ can approach $\Gamma_D$ needs a margin condition on the comparisons of $D$ itself.
When two models nearly tie at the first step, a fitted $D$ can choose a better pair than its exact version.

\subsection{Supporting lemmas}

The rate follows from a bound on estimation error and a bound on the loss caused by that error.
In this subsection, we state both bounds as lemmas before giving their proofs.

\begin{lemma}[Uniform error of the estimate]\label{lem:uniform}
Under Assumptions~\ref{as:data}--\ref{as:price}, for $\beta\in(0,1)$ and
$n\ge N(\beta)=16K_\sigma\bigl(F^2+\log(12|\mathcal{M}|F/\beta)\bigr)$, with probability at least $1-\beta$,
$\sup_q\max_a|\hat U(q,a)-U(q,a)|\le K_1\sqrt{F\log(16|\mathcal{M}|F/\beta)/n}$.
\end{lemma}

\begin{lemma}[Plug-in]\label{lem:plugin}
If $\max_a|\hat U(q,a)-U(q,a)|\le\varepsilon$ and $\hat a\in\arg\max_a\hat U(q,a)$, then
$U^\star(q)-U(q,\hat a)\le2\varepsilon\,\mathbf{1}\{\mathrm{gap}(q)\le2\varepsilon\}$.
\end{lemma}

\subsection{Proofs}

First, we prove the two lemmas and then combine them with the margin condition to prove the rate.
For Theorem~\ref{thm:rates}, we use the plug-in argument of \citet{audibert2007fast} under the margin condition of
\citet{tsybakov2004optimal}. We use the form for a finite set of actions given by \citet{hu2022fast}.
Finally, the consistency proof treats the joint decision and the two-step designs separately.

\begin{proof}[Proof of Lemma~\ref{lem:uniform}]
Fix a pair $a=(m,\ell)$. We rescale the features to the unit ball,
$\boldsymbol{\xi}=\boldsymbol{\phi}_m(q)/B$ and $\boldsymbol{\theta}=B\mathbf{w}$.
This leaves $\boldsymbol{\xi}^\top\boldsymbol{\theta}$ unchanged.
Thus, $\boldsymbol{\theta}^\star=B\mathbf{w}^\star_a$ and $\hat{\boldsymbol{\theta}}=B\hat{\mathbf{w}}_a$.
Let $V=\sum_{i\le n}\boldsymbol{\xi}_i\boldsymbol{\xi}_i^\top$ and $\|\boldsymbol{\xi}\|_{V^{-1}}=
(\boldsymbol{\xi}^\top V^{-1}\boldsymbol{\xi})^{1/2}$.
The noise $y_i-\sigma(\boldsymbol{\xi}_i^\top
\boldsymbol{\theta}^\star)$ is sub-Gaussian with parameter $\nu=1/2$.
Both $\sigma'$ and $|\sigma''|$ are at most $1/4$.
We condition on the requests. By Assumption~\ref{as:data}, the grades are then independent.
The event on $V$ below concerns the requests only.

\emph{Feature spread.} The rescaled second moment has smallest eigenvalue at least $\lambda_0/B^2$.
Each $\boldsymbol{\xi}_i\boldsymbol{\xi}_i^\top$ is positive semi-definite with largest eigenvalue at most $1$.
The matrix Chernoff bound \citep[Theorem~1.1]{tropp2012user} with deviation $1/2$ gives
$P\bigl(\lambda_{\min}(V)\le n\lambda_0/(2B^2)\bigr)\le F\,\bigl(e^{-1/2}/(1/2)^{1/2}\bigr)^{n\lambda_0/B^2}\le
F\,e^{-0.15\,n\lambda_0/B^2}$.
This is at most $\beta_1$ once $n\ge7B^2\log(F/\beta_1)/\lambda_0$.

\emph{Each direction.} We apply Theorem~1 of \citet{li2017glm} with the sigmoid as the link function.
We write $M_\sigma$ for their bound on $|\sigma''|$ and $\nu$ for their sub-Gaussian parameter.
Their Theorem~1 assumes
$\lambda_{\min}(V)\ge(512M_\sigma^2\nu^2/\zeta^4)(F^2+\log(1/\beta_2))$.
Then, with probability at least $1-3\beta_2$, the maximum-likelihood estimate satisfies, for a given $\boldsymbol{\xi}$,
$|\boldsymbol{\xi}^\top(\hat{\boldsymbol{\theta}}-\boldsymbol{\theta}^\star)|\le(3\nu/\zeta)
\sqrt{\log(1/\beta_2)}\,\|\boldsymbol{\xi}\|_{V^{-1}}$, where $\zeta=\inf\{\sigma'(\boldsymbol{\xi}^\top
\boldsymbol{\theta}):\|\boldsymbol{\xi}\|\le1,\ \|\boldsymbol{\theta}-\boldsymbol{\theta}^\star\|\le1\}$.
For the sigmoid, $M_\sigma=1/4$, $\nu=1/2$ and $\zeta\ge\zeta_\sigma$.
Thus, the condition holds on the spread event once $n\ge16K_\sigma(F^2+\log(1/\beta_2))$.
We apply the theorem to the $F$ unit vectors $\mathbf{e}_f$, with $\beta_2$ each.
With probability at least $1-3F\beta_2$, for all $f$,
$|\mathbf{e}_f^\top(\hat{\boldsymbol{\theta}}-\boldsymbol{\theta}^\star)|\le(3/(2\zeta_\sigma))
\sqrt{\log(1/\beta_2)}\,B\sqrt{2/(n\lambda_0)}$.
Here we use $\|\mathbf{e}_f\|_{V^{-1}}\le\lambda_{\min}(V)^{-1/2}$.

\emph{Every request.} For any $q$, $\|\boldsymbol{\xi}\|_1\le\sqrt F$.
Thus,
$|\boldsymbol{\phi}_m(q)^\top(\hat{\mathbf{w}}_a-\mathbf{w}^\star_a)|\le\sqrt F\max_f|\mathbf{e}_f^\top
(\hat{\boldsymbol{\theta}}-\boldsymbol{\theta}^\star)|$.
The sigmoid has slope at most $1/4$. Therefore, for all $q$,
$v\,|\sigma(\hat{\mathbf{w}}_a^\top\boldsymbol{\phi}_m(q))-p(q,a)|\le\frac{3\sqrt2\,vB}{8\zeta_\sigma\sqrt{\lambda_0}}
\sqrt{F\log(1/\beta_2)/n}$.

\emph{Price.} By Assumptions~\ref{as:data} and~\ref{as:price} and Hoeffding's inequality,
$|\widehat{\text{cost}}(a)-\text{cost}(a)|\le C_{\max}\sqrt{\log(2/\beta_3)/(2n)}$ with probability at least
$1-\beta_3$.

\emph{All pairs.} Take $\beta_1=\beta_3=\beta/(8|\mathcal{M}|)$ and $\beta_2=\beta/(12|\mathcal{M}|F)$.
Over the $2|\mathcal{M}|$ pairs, the failure probability is at most
$2|\mathcal{M}|(\beta/(8|\mathcal{M}|)+\beta/(4|\mathcal{M}|)+\beta/(8|\mathcal{M}|))=\beta$.
Both logarithms in the error are at most $\log(16|\mathcal{M}|F/\beta)$.
Since $F\ge1$, this gives $K_1$.
The sample-size conditions are
$n\ge7B^2\log(8|\mathcal{M}|F/\beta)/\lambda_0$ and $n\ge N(\beta)$.
Since $\zeta_\sigma\le1/4$, the second implies the first.
\end{proof}

\begin{proof}[Proof of Lemma~\ref{lem:plugin}]
Take $a^\star\in\mathcal{A}^\star(q)$. Then $U(q,a^\star)-U(q,\hat a)=[U(q,a^\star)-\hat U(q,a^\star)]+[\hat
U(q,a^\star)-\hat U(q,\hat a)]+[\hat U(q,\hat a)-U(q,\hat a)]\le\varepsilon+0+\varepsilon$.
If $\hat a\in\mathcal{A}^\star(q)$, the loss is zero.
Otherwise, the loss is at least $\mathrm{gap}(q)$ by Eq.~\eqref{eq:gap}.
Thus, $\mathrm{gap}(q)\le2\varepsilon$.
\end{proof}

\begin{proof}[Proof of Theorem~\ref{thm:rates}]
Take $\beta=1/n$ in Lemma~\ref{lem:uniform}.
For $n\ge N_1$, $n\ge N(1/n)$ by the definition of $N_1$.
On the event of Lemma~\ref{lem:uniform}, Lemma~\ref{lem:plugin} holds with $\varepsilon=\varepsilon_n$ for every request.
The test request is independent of the training data. Thus,
$R(\hat\psi_n)\le2\varepsilon_n\,P_q(\mathrm{gap}(q)\le2\varepsilon_n)\le2\varepsilon_n\,K_0(2\varepsilon_n)^\alpha$.
The event fails with probability at most $1/n$.
In that case, $R(\hat\psi_n)\le v+C_{\max}$, because every value lies in $[-C_{\max},v]$.
Adding the two parts gives the bound.
With $\alpha=1$, it becomes
$4K_0K_1^2\,F\log(16|\mathcal{M}|Fn)/n+(v+C_{\max})/n$.
For $n\ge N_1$, this is at most $\Gamma_D/2$ once
$n\ge(2/\Gamma_D)\bigl(4K_0K_1^2\,F\log(16|\mathcal{M}|Fn)+v+C_{\max}\bigr)$.
The last condition holds for all $n\ge n_0$.
\end{proof}

\begin{proof}[Proof of Theorem~\ref{thm:consistency}]
\emph{(i) Vanishing regret of the joint decision.}
Assumption~\ref{as:margin} holds with $\alpha=0$ and $K_0=1$.
Thus, Theorem~\ref{thm:rates} gives
$\mathbb{E}[R(\hat\psi_n)]\le2\varepsilon_n+(v+C_{\max})/n\to0$.

\emph{(ii) Shortfall of a two-step design.}
Let $\eta(q)>0$ be the smallest nonzero difference $|U(q,a)-U(q,a')|$ over pairs $a,a'$
(with $\eta(q)=+\infty$ if all values are equal).
Let $\varepsilon^{\mathrm{obs}}_n=\sup_q\max_a|\hat U(q,a)-U(q,a)|$ be a random number.
If $\varepsilon^{\mathrm{obs}}_n<\eta(q)/2$, then for every set $\mathcal{A}'\subseteq\mathcal{A}$,
$\arg\max_{a\in\mathcal{A}'}\hat U(q,a)\subseteq\arg\max_{a\in\mathcal{A}'}U(q,a)$.
Indeed, a pair that is not best in $\mathcal{A}'$ has $U\le\max_{\mathcal{A}'}U-\eta(q)$.
Thus, its $\hat U$ falls below the $\hat U$ of a best pair.
Each step of $D$ is such a maximization over a set fixed by the earlier steps.
A threshold sets the load by $\hat\tau_n$ directly.
Hence, $\hat\psi^D_n(q)\in\Pi_{D,\hat\tau_n}(q)$.
Since $0\le S_{D,\tau}(q)\le v+C_{\max}$,
\begin{multline*}
U^\star(q)-U(q,\hat\psi^D_n(q))\\
\ge S_{D,\hat\tau_n}(q)-(v+C_{\max})\,\mathbf{1}\{\varepsilon^{\mathrm{obs}}_n\ge\eta(q)/2\}.
\end{multline*}
The test request is independent of the training data.
Taking the expectation over $q$ and the data gives
$\mathbb{E}[R(\hat\psi^D_n)]\ge\inf_\tau\mathbb{E}_q[S_{D,\tau}(q)]-(v+C_{\max})\,\mathbb{E}_q[P(\varepsilon^{\mathrm{obs}}_n
\ge\eta(q)/2)]$.
For a design without a threshold, the infimum is $\mathbb{E}_q[S_D(q)]$.
By Lemma~\ref{lem:uniform}, $\varepsilon^{\mathrm{obs}}_n\to0$ in probability.
Thus, $P(\varepsilon^{\mathrm{obs}}_n\ge\eta(q)/2)\to0$ for every $q$.
The last expectation tends to zero by dominated convergence.
Therefore, $\liminf_n\mathbb{E}[R(\hat\psi^D_n)]\ge\Gamma_D$.
If $\Gamma_D>0$, (i) and (ii) give an $n$ beyond which
$\mathbb{E}[R(\hat\psi_n)]<\Gamma_D/2<3\Gamma_D/4<\mathbb{E}[R(\hat\psi^D_n)]$.
\end{proof}

\subsection{Remarks}

\begin{remark}[The blend with the document's probe]\label{rem:blend}
Let the library $\mathcal{S}$ be finite, and assume that: (a) the log-odds of the direct estimate and of the probe-level
estimate of Eq.~\eqref{eq:testlevel} are bounded by $\Lambda$ for all requests and all $n$; (b) every document that is
the top document with positive probability under $\mathcal{D}$ is the top document with probability at least
$p_{\min}>0$ under $\mathcal{D}_{(m,\text{load})}$; and (c) $\tilde n_s\le\tilde n_{\max}$. For the direct estimate,
(a) holds with $\Lambda=B\max_a\|\mathbf{w}^\star_a\|_2+1$ on the event of Lemma~\ref{lem:uniform}, because the proof of Theorem~1 of \citet{li2017glm} places the rescaled estimate within distance 1 of $\boldsymbol{\theta}^\star$, the ball over which $\zeta$ is taken. Off that event, the extra loss is already in the $(v+C_{\max})/n$ term. For the probe-level estimate, (a) is an assumption. The blend of
Eq.~\eqref{eq:blend} then differs from the direct estimate by at most $2\Lambda\tilde n_s/(n_{ms}+\tilde n_s)$ in
log-odds. The sigmoid has slope at most one quarter, so the values differ by at most
$v\Lambda\tilde n_s/\bigl(2(n_{ms}+\tilde n_s)\bigr)$. By a Chernoff bound, $n_{ms}\ge np_{\min}/2$ for all such $s$
with probability at least $1-|\mathcal{S}|e^{-np_{\min}/8}$. Thus, Theorem~\ref{thm:rates} holds for the blend with
$\varepsilon_n'=\varepsilon_n+v\Lambda\tilde n_{\max}/(np_{\min})$ in place of $\varepsilon_n$, and with
$(v+C_{\max})(1/n+|\mathcal{S}|e^{-np_{\min}/8})$ in place of $(v+C_{\max})/n$. Since $\varepsilon_n'/\varepsilon_n\to1$,
part~(i) of Theorem~\ref{thm:consistency} and the order of the rate are unchanged. Without (b), for example on a
document that no training request retrieves, the blend is the probe-level estimate, and the theorem does not cover
those requests.
\end{remark}

\begin{remark}[The correction for each document]\label{rem:residual}
Keep (b) of the previous remark and Assumptions~\ref{as:data}--\ref{as:design}. For a document $s$, write the term inside the first log-odds of
Eq.~\eqref{eq:docterm} as $\mu_{ms\ell}+\frac{n_{ms}}{n_{ms}+\kappa}\bigl(n^{+}_{ms\ell}/n_{ms}-\mu_{ms\ell}\bigr)$. The
difference $n^{+}_{ms\ell}/n_{ms}-\mu_{ms\ell}$ is the mean over the same $n_{ms}$ training requests of $y-p$ plus the mean
of $p-\hat p$, where $p$ is the true chance. The first mean goes to zero by the law of large numbers, since by Assumption~\ref{as:data} the
grades are independent given the requests. The second goes to zero because the direct estimate is consistent under
Assumptions~\ref{as:spec} and~\ref{as:design}. On $[0.005,0.995]$, the log-odds has slope at most $1/(0.005\cdot0.995)<202$. Hence $\delta_{ms\ell}\to0$ in
probability, and $|\delta_{ms\ell}|$ stays below $2\,\mathrm{logit}\,0.995$. The values then move by at most
$v|\delta_{ms\ell}|/4$, so bounded convergence keeps part~(i) of Theorem~\ref{thm:consistency}. We do not claim the
rate of Theorem~\ref{thm:rates} for the correction.
\end{remark}

\begin{proposition}[The probe's error]\label{prop:test}
Fix a document $s$ with probe rates of its own and $n_{ms}=0$ for every model, so that
$\hat p(m,\text{load})=\hat p^{\,\text{probe}}(m,\text{load})$. Treat the kept probe questions of $s$ as $\tilde n_s\ge1$
independent draws from a fixed distribution of probe questions for $s$, each graded independently given its text, and let
$\tilde p^{\,\star}_m(s,\ell)$ be the chance that model $m$ accepts a draw with load $\ell$. Let
$\tilde{\boldsymbol\phi}^{\star}_m(q,s)$ be the features of Eq.~\eqref{eq:testlevel} with $\tilde p^{\,\star}_m$ in
place of $\tilde p_m$, also in $\gamma_m(s)$, and with $\hat p(m,\text{none})$ and $\rho(q,s)$ as computed. Assume that,
for every draw: (T1) there are weights $\mathbf w^{\star\,\text{probe}}_m$ with $\|\mathbf w^{\star\,\text{probe}}_m\|_\infty\le W$
and $|\mathrm{logit}\,p(q,(m,\text{load}))-\mathbf w^{\star\,\text{probe}\top}_m\tilde{\boldsymbol\phi}^{\star}_m(q,s)|\le
\varepsilon_{\text{transfer}}$ for every request $q$ whose top document is $s$; (T2) $\tilde p^{\,\star}_m(s,\ell)\in
[\underline p,1-\underline p]$ for every $m$ and $\ell$, with $\underline p>0$; and (T3)
$\|\hat{\mathbf w}^{\,\text{probe}}_m-\mathbf w^{\star\,\text{probe}}_m\|_1\le\varepsilon_{\text{fit}}$ and
$\|\tilde{\boldsymbol\phi}_m(q,s)\|_\infty\le\tilde B$ for every such $q$. For $\beta'\in(0,1)$, let
$\varepsilon_{\text{rate}}=\sqrt{\log(4|\mathcal M|/\beta')/(2\tilde n_s)}+1/(\tilde n_s+2)$, and assume
$\varepsilon_{\text{rate}}\le\underline p/2$. Then, with probability at least $1-\beta'$ over the draw of the probe questions
and their grades, for every model $m$ and every request $q$ whose top document is $s$,
\begin{equation*}
\begin{aligned}
&\bigl|\hat p^{\,\text{probe}}(m,\text{load})-p(q,(m,\text{load}))\bigr|\\
&\qquad\le\tfrac14\bigl(\varepsilon_{\text{transfer}}+16W\varepsilon_{\text{rate}}/\underline p+\tilde B\,\varepsilon_{\text{fit}}\bigr).
\end{aligned}
\end{equation*}
\end{proposition}

\begin{proof}
Each of the $2|\mathcal M|$ probe rates is a mean of $\tilde n_s$ independent grades. By Hoeffding's inequality and a
union bound, with probability at least $1-\beta'$, every raw rate is within $\sqrt{\log(4|\mathcal M|/\beta')/(2\tilde n_s)}$
of its $\tilde p^{\,\star}_m(s,\ell)$. The added success and failure move a rate by at most $1/(\tilde n_s+2)$, so
$|\tilde p_m(s,\ell)-\tilde p^{\,\star}_m(s,\ell)|\le\varepsilon_{\text{rate}}\le\underline p/2$. Both rates then lie in
$[\underline p/2,1-\underline p/2]$, where $p(1-p)\ge\underline p/4$, so the derivative of $\mathrm{logit}$ is at most
$4/\underline p$. Thus, each log-odds of a probe rate moves by at most $4\varepsilon_{\text{rate}}/\underline p$, and
$\gamma_m(s)$ by at most $8\varepsilon_{\text{rate}}/\underline p$. With $|\rho|\le1$, the features of
Eq.~\eqref{eq:testlevel} satisfy $\|\tilde{\boldsymbol\phi}_m-\tilde{\boldsymbol\phi}^\star_m\|_1\le16\varepsilon_{\text{rate}}/\underline p$,
and no other feature depends on the rates. Hence
$|\mathbf w^{\star\,\text{probe}\top}_m(\tilde{\boldsymbol\phi}_m-\tilde{\boldsymbol\phi}^\star_m)|\le16W\varepsilon_{\text{rate}}/\underline p$
and $|(\hat{\mathbf w}^{\,\text{probe}}_m-\mathbf w^{\star\,\text{probe}}_m)^\top\tilde{\boldsymbol\phi}_m|\le\tilde B\varepsilon_{\text{fit}}$.
With (T1), the triangle inequality bounds the error in log-odds by
$\varepsilon_{\text{transfer}}+16W\varepsilon_{\text{rate}}/\underline p+\tilde B\varepsilon_{\text{fit}}$, and the
sigmoid has slope at most one quarter.
\end{proof}

The independence models the probe writer and is not a property of the writer. The fit of Appendix~\ref{app:transfer} adds the
margin column and standardizes the columns from $\rho$ on. The margin does not depend on the probe rates, and
standardizing is an affine change of the features, so the bound holds for the fitted regression with $W$,
$\varepsilon_{\text{fit}}$ and $\tilde B$ taken on the unstandardized columns.

The three terms of the bound say what a probe can and cannot do. Specifically, more kept probe questions shrink the second
term as $1/\sqrt{\tilde n_s}$. In contrast, the first term is the probe's transfer error, which does not depend on $\tilde n_s$ in the bound. A probe that measures the wrong thing does not improve with more probe questions. Finally, the third term is the
fit error of the shared weights, and the proposition takes this error as given. With Lemma~\ref{lem:plugin}, on the
events of this proposition and of Lemma~\ref{lem:uniform}, which hold together with probability at least
$1-\beta-\beta'$, the joint decision on these requests loses at most twice the largest error in value over the pairs.
For a pair with the document, this error is $v$ times the bound above plus the error of its price for this document. For
a pair without the document, this error is the error of Lemma~\ref{lem:uniform}. In our data, the probe's gain ranks the
real gain better for documents with at least the median number of kept probe questions, 29 (Spearman 0.69 against 0.57).
However, the absolute error of the probe's raw gain, which uses no fitted weights and so only stands in for the bound, does not fall reliably with more probe questions (Spearman $-$0.06 [$-$0.19, 0.08] over 78
documents). This is consistent with, but does not show, a level set by the terms that do not depend on the number of probe questions. At a similar number of kept cases, the label family LegalBench has no larger error than the
calculations (15.7 against 17.1 points). LegalBench's low correlation comes from real gains that vary little between
rules. With 7.5 kept cases at the median, CodeUpdateArena has a larger error (25.0 against 19.7 points).

\begin{remark}[When the estimate is wrong]
Without Assumption~\ref{as:spec}, we expect $\hat{\mathbf{w}}_a$ to tend to the best logistic fit
$\mathbf{w}^\dagger_a$.
The error $\varepsilon^\dagger(q)=v\max_a|\sigma(\mathbf{w}_a^{\dagger\top}\boldsymbol{\phi}_m(q))-p(q,a)|$ does not vanish.
We sketch the argument of Theorem~\ref{thm:rates} with a uniform law of large numbers for
$\hat{\mathbf{w}}_a\to\mathbf{w}^\dagger_a$ in place of Lemma~\ref{lem:uniform}.
This gives
$\limsup_n\mathbb{E}[R(\hat\psi_n)]\le\mathbb{E}_q[2\varepsilon^\dagger(q)\mathbf{1}\{\mathrm{gap}(q)\le2\varepsilon^\dagger(q)\}]$.
Part (ii) of Theorem~\ref{thm:consistency} no longer applies as stated.
The design $D$ then uses the same biased estimate.
Its limit is the value of the choices it makes under $\mathbf{w}^\dagger$.
\end{remark}

\begin{remark}[Training requests and new documents]
Assumption~\ref{as:data} lets each pair have its own training requests, as Section~\ref{sec:direct} allows.
In our experiments, the two pairs of one model share their requests.
Because Lemma~\ref{lem:uniform} is uniform in $q$, a shift between $\mathcal{D}_a$ and $\mathcal{D}$ costs nothing
in the bound under Assumption~\ref{as:spec}.

Assumption~\ref{as:spec} requires the document to enter the acceptance probability only through $c(q,s)$.
One weight vector per pair applies to every document.
The bound then depends on the library only through $B$ and $\lambda_0$, that is, through the distribution of the
retrieval score. It does not depend on which documents have graded answers.
The correction of Eq.~\eqref{eq:docterm} uses a document's own graded answers, but it is zero for a document without
them, so a new document does not wait for it.
We expect a router that learns each document only from its own graded answers to need more graded answers as the library grows.
It spreads a fixed number of answers over more documents.
This expectation is a heuristic. We test it in the library-size sweep.
\end{remark}

\begin{remark}[The structured estimate and the implementation]\label{rem:impl}
The proofs need only a uniform error of order $\sqrt{\log n/n}$.
We expect the same bounds for the structured estimate when its mixture is identifiable and the fit returns the
maximum-likelihood estimate. However, we do not prove this extension.
EM does not guarantee the global maximum. Thus, we state the results for the direct estimate.

In our experiments, model first uses the same fit of the pair $(m,\text{none})$ as the direct estimate in its model step.
Thus, the headline rows of Table~\ref{tab:headline} have the structure that the theorems analyse. Their guarantee
also needs the assumptions of the theorems, and the implementation differs from the analysed estimate as follows.
We add a ridge of $1$ (of $0.01$ when the features are only $[1,\mathrm{logit}\,c]$).
The ridge also shrinks the intercept.
We project the Newton steps onto the box that bounds every coordinate of $\hat{\mathbf{w}}_a$ to $[-12,12]$.
With $\mathbf{w}^\star$ in the interior of the box, we expect the projection to be inactive with probability tending to one.
We also expect the fixed ridge to move the estimate by $O(1/n)$, because on the event of Lemma~\ref{lem:uniform} the curvature of the log-likelihood near $\mathbf{w}^\star_a$ grows in proportion to $n$ while the ridge does not. This is below the error of Lemma~\ref{lem:uniform}, of order $\sqrt{\log n/n}$, but we do not prove it.
The analysed rule also fixes $v$ and takes independent training triples, while our fit chooses $v$ on the training folds, groups related requests into folds and keeps a document's probe only when the probe check passes. The residual of Eq.~\eqref{eq:docterm} puts weight $\kappa/(n_{ms}+\kappa)$ on its prior. Remark~\ref{rem:residual} shows that it keeps part~(i) of Theorem~\ref{thm:consistency}, while the rate of Theorem~\ref{thm:rates} covers the direct estimate alone.

Where the features include principal components of a request embedding, we fit the projection on the training requests
of each fold. The theorems treat this projection as fixed, as when it is fitted on separate requests.

Assumption~\ref{as:price} holds only approximately on the coding-skills matrix.
The lengths of the request and document explain at most 18\% of the variance of the price of a pair.
They explain at most 5\% of the variance of the extra price of loading.

Where the price depends on the request, one could replace the mean with a regression of the price on the same features.
We do not, and we expect Lemma~\ref{lem:uniform} to keep its form only when that regression is well specified.
\end{remark}

\section{Related work in detail}\label{app:related}

In this appendix, we give the related work behind Section~\ref{sec:related} in more detail.

\paragraph{Model routers and decision layers.} Model routers choose a model for each request from a fixed set. They
include a preference-trained strong--weak pair \citep{routellm,hybridllm}, graph-based routers over many models
\citep{graphrouter}, the router library of LLMRouter \citep{llmrouter}, and step-level and multi-turn routers
\citep{agenticrouting,mtrouter,dialrouter}. None of them sees the document, and any of them that scores each model can
serve as the router of \method{}. Like CARGO~\citep{cargo}, \method{} is a small decision layer around frozen
components, and it also decides whether to load the document.

\paragraph{Adaptive retrieval and RAG routing.} For one fixed model, adaptive-retrieval gates decide whether to
retrieve. To decide, these gates use the model's uncertainty, a question classifier, a retrieve token or the popularity
of the entity in the question \citep{targ,eiarag,whentoretrieve,adaptiverag,selfrag,mallen2023}. CA-RAG \citep{carag},
Pre-Route \citep{preroute} and \citet{selfroute} choose a retrieval depth, or retrieval against long context, for one
model. For one agent, RADEG \citep{radeg} gates a retrieved skill bundle on a predicted verifier reward. In contrast,
\ragrouter{} \citep{ragrouter} routes among retrieval-augmented models with retrieval always on, so it is the always-load
design.
RAGRouter-Bench \citep{ragrouterbench} names the joint policy as an open problem.

\paragraph{Joint routing and skill retrieval.} \hmrouter{} \citep{hmrouter} chooses a model and a harness together, over
a closed set of harnesses, and it learns each harness from graded answers that use it. RSI-Router \citep{rsirouter}
assigns each subtask of an agent run to a large or a small model and evolves skill files written for that model.
Neither decides the load for each model before graded answers on a new document arrive. In multi-step agent execution, \citet{masa2026} (MASA) align skill selection to a fixed target model and \citet{skilltransfer2026} adapt skills from strong to weak agents; both rewrite or select skills for a fixed model rather than deciding the joint $(m,\ell)$ pair across an unmodified retriever and router without per-document history. Skill retrievers rank a catalog
by relevance \citep{skillrouter,skillreason}, and SkillReason's reranker gives our retrieval score. GAVEL \citep{gavel},
\citet{skillscaling} and later work \citep{skillfeed,skillnotdoc,diverseskills,skilltrace,imagineretrieval} ask which
skill to use, but not whether to load it, or for which model. Retrievers trained on the reader's utility \citep{replug,atlas,radit} could give \method{} a better retrieval score
(e.g.\ training a utility-conditioned retriever).

\paragraph{Testing a document before it is graded.} Questions written from a document can measure what it adds to a
model. Such exams choose one retrieval setup for a whole task \citep{guinet2024exam}, rank text collections
\citep{karch2025potential}, or evaluate agent skills for each model \citep{shaposhnikov2026skills}. In addition,
generated tests can check generated code by agreement \citep{codet}. UniRoute \citep{uniroute} describes a new model by
its results on a fixed set of prompts, with weights shared across models. In contrast, we use such questions inside a
decision, as a feature of the per-request choice. Each document gets its own probe for every model, with and without
the document.

\section{Registration ledger and limits}\label{app:ledger}

This appendix records our registered predictions and their outcomes.
By stating which predictions passed and where the evidence stops, this appendix supports the main text's experimental
comparison of the joint decision with two-step designs.
First, we give the consolidated registration summary and terms, then explain the failed registrations, summarize the cost-optimal rule, and state the
limits and scope.

\subsection{The ledger and its terms}

We keep each test's status under its registered rule in Table~\ref{tab:reg_summary}, with full protocol details and raw diagnostics archived in the repository (\texttt{docs/*\_PROTOCOL.md}).
We pre-registered every single-step setting outside the matrix, and we also committed the cost-optimal rule and its predictions before
we scored any new traffic.
Each protocol fixed its tests, pass criteria, and budgets before any model answered, and we recorded each amendment with
its date. Because the coding-skills matrix was the development set, it has no pre-registration row in Table~\ref{tab:reg_summary}.

The protocols before the full runs registered the \emph{envelope reading}, which sets each design's price on the test
folds. The full runs and the later protocols registered readings that set it on the training folds. In
Table~\ref{tab:reg_summary}, the registered status keeps each registered reading, and the current status reads each test
with the adopted estimate at the batch price of Section~\ref{sec:setup}. The reading of the cost at the accept rate of
the largest model registered only the 100\% level, and we added the 95\%, 98\% and 99\% levels after that reading.

\begin{table*}[tbp]\centering
{\scriptsize\setlength{\tabcolsep}{3.5pt}
\resizebox{\textwidth}{!}{%
\begin{tabular}{@{}P{2.5cm}P{4.8cm}P{3.8cm}P{4.4cm}@{}}
\toprule
Protocol \& Date & Primary Registered Predictions / Bar & Registered Status & Current (\method{}) Status \\
\midrule
PopQA pilot (26 Oct) & Oracle minus best fixed $\ge 5$ pts & Pass: +11.7 [8.0, 15.0] & Pilot kept as App.~Table~\ref{tab:headline_facts} \\
Open-domain QA (26 Oct) & Joint vs.\ \mft{} $\ge 3$ pts; unequal pairs $>0$ & Fail (+0.8 max); pair diff.\ pass & Ties \mft{} (+0.8); beats \ragrouter{} \\
SciFact (25 Oct) & Gate passes; $\ge 3$ pts over \mft{} & Gate pass; +3 pt bar fail (+0.4..+1.1) & Ties \mft{} (+0.8), gate fails (no pair where model first loses), 771$\times$ vs.\ Qwen3-32B \\
MedCalc-Bench (27 Oct) & Size $\ge 5$; natural win $>0$; sign-type dose & Grader amended: natural +2.5, dose fail & Exploratory; +13.0 [11.3, 14.7] vs.\ \mft{} \\
TriviaQA \& NQ (27 Oct) & TriviaQA $>0$; differs dose $>0$; NQ tie $|\Delta|<1$ & Pass: +2.2 (nested +0.6); NQ $-$0.1 & TriviaQA +0.9 and NQ tie (+0.9) hold, dose fails ($-$0.4 [$-$0.7, $-$0.04]) \\
Medical templates (28 Oct) & Nat.\ win $>0$; QTc size $\ge 5$; win on QTc & Pass 1 (+11.7) \& 3 (+4.9); fail 2 ($-$6.5) & +19.6 [18.3, 20.8]; QTc +22.3 \\
Cost-optimal rule (29 Oct) & Replay regret ($\ge 1$ pt): spec.\ $\ge 0.8$, sens.\ $\ge 0.6$ & Envelope fail (sens.\ 0.50); nested pass & Replaced by continuous shortfall $\Gamma_D$ \\
Procedure screen (31 Oct) & Within-type crossing $\ge 2.0$ pts & Fail across 5 candidates (2/5 signs) & Screen superseded by full batch runs \\
Full runs (1 Nov) & NovelAPI $\ge 3$; LegalBench $>1$, ties \lft{}; FinChain & R3 LegalBench +7.3 and R5 FinChain +2.1 pass, R2 tie holds, R1 NovelAPI $-$0.6 and R4 tie (+5.4) fail & FinChain +2.0, LegalBench +1.4 (R3 passes), \lft{} +1.5 (R4 fails), Novel $-$0.5 \\
Log-loss check E (1 Nov) & Gap $\ge 0.05$ names the better estimate (E1), smaller gap a tie (E2) & E1 pass (3 of 3, +9.4 to +12.7), E2 fail (1 of 3) & Direct estimate in every setting \\
Library sweep (2 Nov) & Leads \mft{} at all sizes; \hmrouter{} trend & \mft{} fail ($-$1.2 at 1k); \hmrouter{} below \lfa{} & Ties \mft{} ($-$0.3 to +0.9), +3.9 to +7.5 vs.\ \hmrouter{} \\
Held-out calcs (4 Nov) & Direct $> \mft{}$ ($\ge 1$) on unseen templates & Fail: $-$10.5 (motivates probes) & Superseded by probed \method{} (+6.6) \\
\midrule
Zero-shot probes (6 Nov) & Blend vs.\ structured probe; LegalBench App.; S1 & Blend pass; LegalBench +0.5 fail; S1 fail & Blend + similarity columns kept \\
Confirm 27 calcs (7 Nov) & Blend $>0$, cols $>0$, structured not below blend & Blend +2.7 pass; cols +2.2; struct.\ $-$7.2 & Blend +1.2 [$-$0.6, 3.1] fails, case reports +9.5, own notes +3.6 \\
CodeUpdateArena (7 Nov) & Not below \mft{}; probe Spearman $\ge 0.4$ & Mean +0.3 pass; Spearman 0.23 fail & +0.4 [$-$2.2, 3.1] vs.\ \mft{} \\
Confirm batch 1 (7 Nov) & FinChain (+1.9, F1--F4); Exercism (screen + E1--E2); O2/O3 & Pass all primary bars (+2.3 Exercism) & FinChain +2.0; Exercism +3.5 \\
Confirm batch 2 (7 Nov) & Bound (B2 $>0$, B1 $<0$); O6 thinking ($\rho>0.6$, $\le \mft{}$) & B2 pass, B1 fail, O6 pass at the top budget ($\rho=0.70$ to 0.75, but 0.59 on the analysis code's list, list chosen after both) & $\rho=0.68$ to 0.73 (code's list 0.55), \bft{} +2.1 at top budget \\
Confirm batch 3 (7 Nov) & Held-back last: Exercism + FinChain 32 topics ($k=0$) & Probe share $-$0.7 fail; FinChain +0.7 pass & Exercism $-$1.1; FinChain +0.6; $k=10$ +3.0/+3.7 \\
Confirm batch 4 (6--7 Nov) & S1 (types), S2 (Qwen3), S3 (ODQA), S4 (\hmrouter{}), S5/S6 (extracted) & All 6 primary checks pass (+7.7 S6) & Under $\kappa=10$, S1, S3, S4 and S6 hold, S2 \lfa{} +0.5, S5 +2.5 [$-$0.4, 5.2] fails \\
Method rounds 5--7 (7 Nov) & C1/P1--P3; R6 A1 (0 below 64), A2 ($\pm 0.5$); R7 T1 (EB), T2 (check) & C1 fail ($-$1.9), P1 (+2.7), round 5 not adopted, A1/A2 pass, T1 fail ($-$1.0), T2 pass & Adopted Section~\ref{sec:estimate} estimator ($\kappa=10$, S) \\
Load-first fixes (9 Nov) & Restriction, dial, load-effect model: P1 no load-first ablation reliably ahead, P2 no cost in the main table & P1 and P2 fail for all three & None adopted \\
Averaged ablations (13 Nov) & Leads \mfm{}, \lfm{} (Holm); max loss $\le 1.0$ pt & All A1--A4 pass (\lfm{} Exercism $-$0.8) & Same in Tables~\ref{tab:headline_gains}--\ref{tab:ties_gains} \\
Cost at accept (19 Nov) & K1--K6 ($R$ vs.\ \mft{}, \lft{}, \lfa{}, router grid) & K1 (9/12), K3, K4, K6 hold; K2/K5 fail & Omitted from main text per K1/K2 rule \\
Largest LLM \& Sol (4--13 Dec) & L1--L8 vs.\ open largest; Sol frontier + FinChain/LegalBench & 6/8 L-preds hold; 8/12 100\%, 11/12 98\% & Table~\ref{tab:cost_largest} \& App.~Table~\ref{tab:sol_frontier} \\
Multi-agent workflows (11--13 Dec) & None (100 coding and 120 clinical workflows) & No protocol before the runs & Unseen 98\% Sol+doc at training-fold budgets (1.26$\times$/2.79$\times$), Section~\ref{sec:results_multiagent} \& App.~\ref{app:multiagent} \\
\bottomrule
\end{tabular}}
}
\caption{\textbf{Pre-registration and estimator-update summary.} Every single-step public setting outside the development coding-skills matrix ran under a committed protocol with pre-specified pass bars. The multi-agent workflows had no such protocol (Table~\ref{tab:evals}). Method round 6 adopted the per-document residual ($\kappa=10$) under a rule that needed four tests to pass. \texttt{A1} and \texttt{A2} check on public data that the residual costs no accept rate. The other two tests use data that are not public, so their rows are omitted: \texttt{B1} asks for a gain and \texttt{B2} for no loss, and both passed. The public gain of the residual in Method round 5 (+2.7 points with 10 graded requests of each new type) was read before this rule was registered, so it did not count toward adoption.}\label{tab:reg_summary}

\end{table*}

\subsection{Failed registrations and their causes}

Table~\ref{tab:reg_summary} records each registered test that missed its criteria, except the predictions of the failure audit, which Appendix~\ref{app:failure} reports.
In particular, both best-buy rules failed a criterion, and no setting passed the procedure screen.
We retain each failure's status and give its causes below as explanations after the fact, not as predictions.

The natural-traffic tests on open-domain QA and SciFact failed because we predicted a gain where the document left little for the decision to change.
If the document reorders no models and every model has the same best load, a per-model decision adds nothing (Section~\ref{sec:decision}).
On open-domain QA, always loading the retrieved passage came within 1.1 points of the best loading rule for every model.
On SciFact's covered claims, always loading the cited abstract led the joint decision.
Thus, the registered advantage over model first could not hold on that traffic.
Both results were ties below the registered size criteria (Table~\ref{tab:reg_summary}).

On the 27 held-back calculators with case reports, the gain over \lft{} missed its criterion with
10 graded notes, as we had predicted. With the notes that we wrote for these calculators, this gain was not reliable
either (Appendix~\ref{app:transfer}).

With 10 graded requests of each new type, the earlier estimate trailed a rule that uses each model's observed accept
rate per type (\texttt{C1} in Table~\ref{tab:reg_summary}). We had predicted no gap, because \method{} chooses per request and the
rule only per type. The cause was that a new type's graded answers reached the estimate only through regressions that
all documents share. The correction for each document closes this gap, whereas a version whose strength was set by the data
corrected too little (\texttt{T1}). Every reading of the main text uses the adopted estimate. Under it, four earlier
confirmations read differently from their registered status. On MedCalc-Bench's case reports, the gain over \mft{}
is +2.5 [$-$0.4, +5.2] (\texttt{S5}).
On the 27 held-out calculators, the gain of the blend over \mft{} is 1.2 [$-$0.6, 3.1] points. Neither interval
excludes zero. With Qwen3 models, \lfa{} leads by 0.5 [0.1, 1.0] points (\texttt{S2b}). Across five public families at
$k=10$ (\texttt{S1}), FinChain, Exercism and FinChain's new topics pass, and no family passes at $k=0$.

The procedure screen did not establish the predicted crossing in any setting.
FinChain and LingGym were predicted to pass, but their measured crossings failed the criterion, while Gorilla failed as
predicted.
For LegalBench and NovelAPIBench, we assigned the reordering type from the loss over the whole traffic, although both
intervals included zero.
On NovelAPIBench's 360 screen tasks, Gemma-2-27B ranked first without the document by one task, with 16 passes against 15.
On the 1,107 new tasks, the registered test R1 on NovelAPIBench failed.

On LegalBench, the registered win came from tuning the threshold for accept rate.
This tuning loaded the rule for every model, although it was right for only a quarter of the instances.
With the better of the two tunings, chosen on the training folds, model first mostly does not load.
Even so, under the adopted estimate the joint decision leads model first by 1.4 [0.2, 2.4] points, so R3 passes there too.
It also leads \lft{} by 1.5 [0.3, 2.5] points, so the tie that R4 predicted holds in neither reading
(Table~\ref{tab:headline_gains}).
A later screen should assign the reordering type only when its interval excludes zero.

The library-size registration failed because the joint decision did not gain over model first across the cost window.
With the four open models, the joint decision has little to gain, because the skill seldom changes which model is best
in coding skills.
Model first leads in the middle of the window.
At the smallest library, the training folds predicted a shortfall of model first of 1.8 points at the largest value $v$ of the grid, and \method{} gained 2.5 points at the most expensive budget.
At the largest library, the predicted shortfall was about 3 points, yet model first led by 1.7 points at the most expensive budget.
The registered reading was the window mean, and it failed (Table~\ref{tab:reg_summary}).

The \hmrouter{} registration failed because its loss had no steady trend as the library grew.
Both variants fell below \lfa{} at every size.
The loss did not wait for a large library because the folds held out whole skills.
Even at the smallest library, 35\% of the test requests retrieved a document with no graded answer in training.
\hmrouter{} predicted that such a document would not help.

The test of the probe's own share on the two families held back last failed because the probe overstated what the
document adds.
On Exercism, only seven exercises kept enough probe questions, and the probe overstated the description's help for the two models that made it.
The other exercises took the mean of these rates.
On FinChain's new topics, the probe overstated the sheet's help for every model, and it showed only part of the harm to Mistral-7B.
With no graded answers, the blend gives the probe-level estimate all the weight, and that estimate reads these rates.
Thus, \noprobe{} did better in both families in the registered reading. With the probe check, the probe drops out of
every fold on Exercism, so there the two tie (Appendix~\ref{app:heldlast}).

The medical sign and size tests failed as proxies for whether the document changes the cost-optimal pair.
The sign rule asks whether the models' gains differ in sign.
The size rule asks whether the strong models gain more.
On the QTc formulas, every model gains, but the strong models gain less.
Nevertheless, the joint decision wins there relative to the other six calculators.
Thus, a proxy can fail even where the condition holds.
The sign test on MedCalc-Bench and the size test on the templates remain failed registrations (Table~\ref{tab:reg_summary}).
We wrote the cost-optimal rule to replace these proxies, but it also failed its registered test on new traffic.

The grader amendment changed which failures we counted, because the first parser read the first number of the answer field.
In contrast, the benchmark's grader reads the last number.
Under the first parser, the MedCalc-Bench win failed and the templates' QTc contrast had an interval crossing zero.
Under the benchmark's rule, both of these tests passed, and the templates' primary win passed under both graders.
Because we amended the MedCalc-Bench grader after its result, we treat that run as exploratory.
We amended the templates' grader after inspecting generations and per-model, per-arm accepts, but before computing any reading.
Table~\ref{tab:reg_summary} records the amendment status.

In the reading of the cost at a matched accept rate, two of the six predictions failed, K2 and K5
(Table~\ref{tab:reg_summary}). For K2, we predicted that \method{} would cost more than \mft{} in at most one setting,
and it does in two. For K5, we predicted ties in cost with our ablations, and most cells differ in one direction or
the other. We have not tested a cause for either result. Appendix~\ref{app:costaccept} gives every ratio, including
the cells where \method{} costs more.

The best-buy rules also missed small wins because they read whole-set accept tables.
When every model gains on that table, the model-first rule predicts a tie, but the joint decision can still win.
Our explanation is request-level disagreement that the whole-set table cannot show.
The rule for always loading misses small wins in the same places.

\subsection{The cost-optimal rule}

The cost-optimal rule failed its registered criteria under the envelope reading.
Unequal gains from the document are not enough for a measured gain, since eight of the ten open-domain QA pairs gain
unequally and still tie.
Instead, the condition of Section~\ref{sec:shortfall} asks more, because the document must reorder the models by net gain.

We wrote a cost-optimal rule and committed its predictions before scoring any new traffic.
The rule replays the training folds' accept rates and makes two predictions from this replay: predicting a win over model first when choosing the model first costs at least one point in the replay, and predicting a win over always loading when a model without the document is the cost-optimal pair at some budget.
We developed on 47 test sets and tested on 22 mixtures of look-alike and answer-bearing passages in coding skills and SciFact.

The model-first rule found all six predicted wins in coding skills (+2.1 to +3.0 points), yet missed three small wins (+1.8 to +2.9) in coding skills and three on SciFact, so pooled sensitivity (0.50, 6 of 12) fell below the 0.6 bar under the envelope reading (whereas under the nested reading sensitivity 0.63 and contrast +1.4 [+0.1, +2.7] pass).
The rule for always loading passed on SciFact (+9.0 [5.5, 12.0]; contrast +8.5 [5.2, 11.5]) but raised a false alarm and missed two small wins in coding skills (pooled sensitivity 0.33). For \lft{}, 21 of 22 mixtures tied as expected, with SciFact at share 0.8 at +1.7 [0.9, 3.0].

\subsection{Limits and scope}

The fitted joint decision can lose even when it includes the best pair.
On SciFact's covered claims, \lfa{} leads it by 2.2 [1.2, 3.4] points because always loading already maximizes accept rate there.
In the first version of the estimate, a question classifier and other single-model rules for adaptive retrieval led our
loading rule for one model by up to 1.6 points, on weak and strong models alike.

On traffic where a skill covers almost every request, the joint decision gains little over fixed choices.
In coding skills, it leads \fixed{} by 1.9 [1.0, 2.8] points (Table~\ref{tab:headline_gains}).
In the first version of the estimate, the structured estimate fell 39.9 points below \mft{} on the Hodges formula of the
medical templates, where the direct estimate was 12.6 points above \mft{}.
This loss is one reason why the direct estimate is our primary estimate (Section~\ref{sec:estimate}).
We use the structured estimate only in Appendix~\ref{app:structured} and in the transfer test of Appendix~\ref{app:natural}.

The best-buy rule predicts the sign of the gap, not its size.
We first read the log-loss comparison of the two estimates on data whose accept rates we knew. In the first version of the
estimate, on a fresh batch of template notes, a large log-loss gap named the better estimate in three of three cases, by
9.4 to 12.7 points. However, equal log-loss did not promise equal accept rates, and the structured estimate won two of
the three such cases, by 1.7 and 2.3 points.
Finally, the covered matrix requests were written from catalog skills.
On natural requests from the skills' repositories, the first-version structured estimate with five documents does not
transfer without target adaptation, and a direct logistic leads it by 2.0 to 4.0 points (Appendix~\ref{app:natural}).
The grader agreement checks cover a sample of the answers, not every answer.

\end{document}